\documentclass[11pt]{article}

\usepackage[margin=1in]{geometry}
\usepackage[utf8]{inputenc}
\usepackage[T1]{fontenc}
\usepackage[numbers]{natbib}
\usepackage{hyperref}
\usepackage{url}
\usepackage{array}
\usepackage{booktabs}
\usepackage{multirow}
\usepackage{amsfonts}
\usepackage{amsmath}
\usepackage{amssymb}
\usepackage{amsthm}

\usepackage{nicefrac}
\usepackage{microtype}
\usepackage{hyphenat}

\usepackage{etoolbox}
\apptocmd{\thebibliography}{\hyphenpenalty=10000 \exhyphenpenalty=10000 \emergencystretch=3em
}{}{}
\usepackage{xcolor}
\usepackage{colortbl}
\definecolor{leak}{HTML}{FBE4E2}
\usepackage{graphicx}
\usepackage[export]{adjustbox}

\usepackage{placeins}
\usepackage{float}
\makeatletter
\let\CB@table\table          \let\endCB@table\endtable
\newcommand{\PinFloatsHere}{\renewenvironment{table}[1][]{\CB@table[H]}{\endCB@table}}
\makeatother
\let\oldsection\section

\usepackage{pgfplots}
\pgfplotsset{compat=1.18}
\usepgfplotslibrary{groupplots}
\usepackage{tikz}
\usetikzlibrary{positioning, shapes, arrows.meta}
\usepackage{authblk}

\hypersetup{colorlinks=true, linkcolor=blue!50!black,
            citecolor=blue!50!black, urlcolor=blue!50!black,
            pdftitle={Benchmarking Language Models on Registered
Clinical Trial Analyses},
            pdfauthor={Denis Sidorenko and Vladimir Naumov and Maksim Kuznetsov and
Stefan Pushkov and Diana Zagirova and Jianjiu Chen and Chengchen Duan and
Vladimir Aladinskiy and Alex Aliper and Frank W. Pun and Alex Zhavoronkov}}

\newcommand{\NProspTrials}{3{,}235}

\title{\bfseries Benchmarking Language Models\\
       on Registered Clinical Trial Analyses}

\author[1]{Denis Sidorenko}
\author[1]{Vladimir Naumov}
\author[2]{Maksim Kuznetsov}
\author[1]{Stefan Pushkov}
\author[1]{Diana Zagirova}
\author[3]{Jianjiu Chen}
\author[3]{Chengchen Duan}
\author[1]{Vladimir Aladinskiy}
\author[1]{Alex Aliper}
\author[3]{Frank W. Pun}
\author[1,3,4]{Alex Zhavoronkov}
\affil[1]{Insilico Medicine AI Ltd, Abu Dhabi, United Arab Emirates}
\affil[2]{Insilico Medicine Canada Inc., Montreal, Quebec, Canada}
\affil[3]{Insilico Medicine Hong Kong Ltd, Hong Kong SAR, China}
\affil[4]{Insilico Medicine Shanghai Ltd, Shanghai, China}
\newcommand{\PropPiOne}{0.222}

\newcommand{\PropMajOne}{majority-negative}
\newcommand{\PropAccOne}{0.778}
\newcommand{\PropPiTwo}{0.964}

\newcommand{\PropMajTwo}{majority-positive}
\newcommand{\PropAccTwo}{0.964}
\newcommand{\PropPiThree}{0.230}

\newcommand{\PropAccThree}{0.770}
\newcommand{\PropPool}{0.600}
\newcommand{\PropStrat}{0.821}

\newcommand{\ClusterRatioMedian}{1.9}

\newcommand{\NTest}{1{,}147}
\newcommand{\NTrials}{383}
\newcommand{\NTestFull}{2{,}085}

\newcommand{\NApi}{19}
\newcommand{\NSft}{6}
\newcommand{\NModels}{25}
\newcommand{\TestPositive}{0.400}
\newcommand{\NUnphased}{938}
\newcommand{\SThreeScoredShare}{10\%}
\newcommand{\NLabelled}{65{,}834}
\newcommand{\NComparisons}{78{,}777}
\newcommand{\NTripleDistinct}{812}

\newcommand{\NNoResults}{376{,}344}
\newcommand{\NWithEndpoint}{451{,}662}

\newcommand{\StrataCorr}{\ensuremath{-0.997}}
\newcommand{\StrataMaxRes}{0.018}
\newcommand{\StrataCount}{9}

\newcommand{\StrataSpanMedian}{43}

\newcommand{\AgeLagMedian}{3.9}
\newcommand{\AgeLagMin}{0.3}
\newcommand{\AgeLagMax}{17.4}
\newcommand{\AgeMarginOld}{\ensuremath{-0.019}}
\newcommand{\AgeMarginNew}{\ensuremath{-0.076}}
\newcommand{\AgeDelta}{\ensuremath{+0.057}}

\newcommand{\AgeNOld}{574}
\newcommand{\AgeNNew}{573}

\newcommand{\BaselineFOne}{0.750}
\newcommand{\BestFOne}{0.844}
\newcommand{\MedianFOne}{0.753}
\newcommand{\MedianApiFOne}{0.754}

\newcommand{\MedianLead}{\ensuremath{+0.004}}

\newcommand{\NAboveBaseline}{14}
\newcommand{\NBelowBaseline}{11}
\newcommand{\NSftBelowBaseline}{three}
\newcommand{\NApiBelowBaseline}{eight}

\newcommand{\NSftAboveBaselineCap}{Three}
\newcommand{\SftFOneLo}{0.649}
\newcommand{\SftFOneHi}{0.761}
\newcommand{\ApiAccLo}{0.658}

\newcommand{\MaxRankGapMcc}{three}
\newcommand{\MaxRankGapAcc}{three}
\newcommand{\AccGapModel}{Gemini 3.1 Pro}
\newcommand{\AccGapByFOne}{sixteenth}
\newcommand{\AccGapByAcc}{nineteenth}

\newcommand{\Leader}{Claude Opus 5}

\newcommand{\NTiedWithLeaderWord}{three}

\newcommand{\NPairedWin}{6}
\newcommand{\NPairedWinHolm}{3}
\newcommand{\NPairedWinHolmWord}{three}
\newcommand{\NPairedWinHolmWordCap}{Three}
\newcommand{\NPairedWinDrop}{10}

\newcommand{\NPairedWinWord}{Six}

\newcommand{\NPairedLose}{1}
\newcommand{\NPairedLoseWord}{One}
\newcommand{\BestPairedDelta}{0.095}
\newcommand{\BestPairedLo}{0.058}
\newcommand{\BestPairedHi}{0.139}

\newcommand{\BiggestTrialRows}{138}
\newcommand{\BiggestTrialShare}{12.0}
\newcommand{\BiggestTrialId}{NCT05750459}
\newcommand{\TrialWeightShiftDrop}{11}
\newcommand{\TrialWeightShiftEqual}{10}
\newcommand{\TrialWeightSpearDrop}{0.799}
\newcommand{\TrialWeightSpearEqual}{0.746}
\newcommand{\TrialWeightUp}{5}
\newcommand{\TrialWeightDown}{20}
\newcommand{\TrialWeightMaxRise}{0.034}
\newcommand{\TrialWeightMaxFall}{0.056}

\newcommand{\VbtRows}{56{,}707}

\newcommand{\VbtNoLabelPct}{49}
\newcommand{\VbtBinaryTrials}{29{,}100}
\newcommand{\VbtUnknownRows}{7{,}492}
\newcommand{\VbtEmptyRows}{20{,}115}
\newcommand{\VbtOverlapRows}{17{,}619}
\newcommand{\VbtOverlapTrials}{6{,}531}
\newcommand{\VbtAnalysisAgree}{0.729}
\newcommand{\VbtAnalysisKappa}{0.448}
\newcommand{\VbtTrialAgree}{0.883}
\newcommand{\VbtTrialKappa}{0.747}

\newcommand{\VbtOurPos}{0.519}
\newcommand{\VbtTheirPos}{0.727}

\newcommand{\VbtMultiTrials}{3{,}237}

\newcommand{\VbtMultiSplitPct}{32}
\newcommand{\VbtBroadcastPos}{0.742}
\newcommand{\VbtRawGap}{0.208}
\newcommand{\VbtBroadcastGap}{0.015}

\newcommand{\VbtPhaseHalfRows}{723}
\newcommand{\VbtShareOfAnalyses}{27}

\newcommand{\VbtTrainTrials}{6{,}169}
\newcommand{\VbtPhaseTwoKappa}{0.695}
\newcommand{\VbtPhaseThreeKappa}{0.772}
\newcommand{\VbtPhaseKappaDelta}{0.076}
\newcommand{\VbtPhaseKappaLo}{0.041}
\newcommand{\VbtPhaseKappaHi}{0.111}
\newcommand{\VbtOneAnalysisKappa}{0.782}
\newcommand{\VbtFourPlusKappa}{0.581}
\newcommand{\VbtResidualTheirs}{465}
\newcommand{\VbtResidualOurs}{300}
\newcommand{\VbtStratumTwoKappa}{0.362}
\newcommand{\VbtStratumTwoAgree}{0.959}
\newcommand{\VbtStratumTwoConst}{0.953}
\newcommand{\VbtStratumThreeKappa}{0.403}
\newcommand{\VbtStratumThreeAgree}{0.690}
\newcommand{\VbtStratumGapDelta}{0.041}
\newcommand{\VbtStratumGapLo}{-0.072}
\newcommand{\VbtStratumGapHi}{0.157}
\newcommand{\VbtTrialIntersect}{7{,}867}
\newcommand{\VbtDroppedEmpty}{1{,}208}
\newcommand{\VbtDroppedUnknownTrials}{128}
\newcommand{\VbtPhaseOneRows}{14{,}237}
\newcommand{\VbtPhaseFourRows}{4{,}672}
\newcommand{\VbtResidualTotal}{765}
\newcommand{\VbtResidualPct}{11.7}
\newcommand{\VbtResidualMinP}{0.26}
\newcommand{\VbtResidualNear}{99}
\newcommand{\VbtResidualNoP}{93}
\newcommand{\VbtResidualWithP}{372}

\newcommand{\VbtRegistryPct}{82}
\newcommand{\VbtSourceDelta}{-0.030}
\newcommand{\VbtSourceLo}{-0.081}
\newcommand{\VbtSourceHi}{0.022}
\newcommand{\VbtTestSeen}{32}
\newcommand{\VbtTestUsable}{27}
\newcommand{\VbtTestRows}{67}
\newcommand{\VbtStratumOverlapTrials}{842}
\newcommand{\VbtPhaseUnassigned}{215}

\newcommand{\BoundedN}{274}
\newcommand{\BoundedNeg}{10}
\newcommand{\BoundedLT}{264}
\newcommand{\BoundedGT}{10}
\newcommand{\BoundedPos}{96.4}
\newcommand{\BoundedNAllFound}{3}
\newcommand{\BoundedSweeper}{Qwen3-0.6B}
\newcommand{\BoundedSweeperNo}{38}
\newcommand{\BoundedSweeperWrong}{28}
\newcommand{\BoundedBest}{GPT-5.5}
\newcommand{\BoundedBestFound}{8}
\newcommand{\BoundedBestNo}{18}

\newcommand{\TopAgreement}{0.843}
\newcommand{\TopKappa}{0.635}

\newcommand{\TruncOpusCapped}{0.862}
\newcommand{\TruncOpusFull}{0.860}
\newcommand{\TruncOpusDelta}{\ensuremath{-0.002}}
\newcommand{\TruncOpusCI}{$[-0.018, +0.015]$}
\newcommand{\TruncOpusFlip}{21}
\newcommand{\TruncGeminiCapped}{0.862}
\newcommand{\TruncGeminiFull}{0.855}
\newcommand{\TruncGeminiDelta}{\ensuremath{-0.007}}
\newcommand{\TruncGeminiCI}{$[-0.025, +0.011]$}
\newcommand{\TruncGeminiFlip}{26}
\newcommand{\TruncN}{550}
\newcommand{\TruncBound}{0.025}
\newcommand{\TruncGrowth}{1.34}

\newcommand{\DiDValue}{-0.008}
\newcommand{\DiDCILo}{-0.054}
\newcommand{\DiDCIHi}{+0.042}

\newcommand{\DiDExposedN}{6}
\newcommand{\DiDPlaceboN}{10}
\newcommand{\CensShareEarly}{21.4}
\newcommand{\CensShareLate}{24.1}

\newcommand{\LeakCorr}{\ensuremath{-0.962}}
\newcommand{\LeakMaxRes}{0.036}
\newcommand{\LeakSingleRes}{0.028}
\newcommand{\LeakMedianAnalyses}{4}
\newcommand{\PromptCeiling}{0.971}
\newcommand{\PromptConflicts}{26}
\newcommand{\PromptConflictRows}{107}

\newcommand{\NHard}{89}
\newcommand{\HardShare}{7.8}
\newcommand{\HardThresh}{19}
\newcommand{\HardPositive}{0.764}
\newcommand{\NUnanimous}{22}
\newcommand{\UnanimousPositive}{0.955}
\newcommand{\NUnanimousConflicted}{14}
\newcommand{\NHardConflicted}{20}
\newcommand{\NConflicted}{107}
\newcommand{\MedianMissedShare}{0.512}
\newcommand{\MinMissedShare}{0.194}
\newcommand{\MaxMissedShare}{0.784}
\newcommand{\NFalseAlarmLean}{10}
\newcommand{\MissedShareCorr}{\ensuremath{+0.622}}
\newcommand{\SayYesCorr}{\ensuremath{-0.617}}
\newcommand{\BaseMiss}{14.8}
\newcommand{\NPositives}{459}
\newcommand{\NPositiveTrials}{215}
\newcommand{\MaxPosPerTrial}{23}
\newcommand{\NPermDraws}{100{,}000}
\newcommand{\WorstStratum}{Psychiatry}
\newcommand{\WorstStratumMiss}{55}
\newcommand{\WorstStratumN}{29}
\newcommand{\WorstStratumTrials}{12}
\newcommand{\WorstStratumRest}{12.1}
\newcommand{\WorstStratumHolm}{0.056}
\newcommand{\WorstStratumFisherHolm}{\ensuremath{4\times 10^{-6}}}
\newcommand{\WorstStratumAdjHolm}{0.307}
\newcommand{\WorstStratumRaw}{16.5}
\newcommand{\BestStratum}{Steroid}
\newcommand{\BestStratumMiss}{0}
\newcommand{\BestStratumN}{23}

\newcommand{\BestStratumRaw}{14.8}
\newcommand{\BestStratumNeg}{31}
\newcommand{\BestStratumHardNeg}{8}
\newcommand{\NStrataTested}{32}
\newcommand{\MinStratumN}{40}
\newcommand{\MinStratumPos}{20}
\newcommand{\NStrataSig}{7}
\newcommand{\NStrataSigAbove}{4}
\newcommand{\NStrataSigBelow}{3}

\newcommand{\NStrataSigRaw}{0}
\newcommand{\NStrataUntested}{5}
\newcommand{\NExactPos}{169}
\newcommand{\NExactPosTrials}{103}
\newcommand{\NBoundedPos}{264}
\newcommand{\ExactMiss}{32.5}
\newcommand{\BoundedMiss}{2.7}
\newcommand{\BoundedShareOfPos}{58}
\newcommand{\NStrataTestedExact}{20}
\newcommand{\NStrataSigExact}{0}
\newcommand{\NStrataSigExactNominal}{3}

\newcommand{\WorstStratumExactMiss}{67}
\newcommand{\WorstStratumExactN}{21}

\newcommand{\ExactRankCorr}{\ensuremath{+0.79}}
\newcommand{\TopSigStratum}{Placebo comparator}
\newcommand{\TopSigStratumMiss}{35}
\newcommand{\TopSigStratumN}{80}
\newcommand{\TopSigStratumTrials}{55}
\newcommand{\TopSigStratumRest}{11}

\newcommand{\TopSigStratumAdjHolm}{0.012}

\newcommand{\TopSigStratumExactHolm}{0.267}
\newcommand{\PlaceboNarrowN}{206}
\newcommand{\PlaceboBroadN}{476}
\newcommand{\PlaceboBothN}{198}
\newcommand{\PlaceboBroadOnlyN}{278}
\newcommand{\PlaceboBroadOnlyExp}{168}
\newcommand{\PlaceboMixedTrials}{5}
\newcommand{\TierMixedTrials}{24}
\newcommand{\NStrataSigTier}{2}
\newcommand{\NStrataTestedAdj}{29}
\newcommand{\NStrataSigAdj}{1}
\newcommand{\TopAdjStratum}{Placebo comparator}
\newcommand{\HardMissedMin}{71}
\newcommand{\HardMissedMax}{88}

\newcommand{\NExplanations}{186}

\newcommand{\NLeadersRead}{3}

\newcommand{\NCorrectCalls}{1{,}890}

\newcommand{\NCorrectCallsHard}{17}

\newcommand{\TopReasonShare}{33}
\newcommand{\TopReasonCorrectShare}{26}

\newcommand{\SecondReasonShare}{26}
\newcommand{\SecondReasonCorrectShare}{22}

\newcommand{\InverseReason}{design or population issue}
\newcommand{\InverseReasonShare}{6}
\newcommand{\InverseReasonCorrectShare}{21}

\newcommand{\UncategorisedShare}{30}
\newcommand{\UncategorisedCorrectShare}{28}

\newcommand{\ExampleTrial}{\texttt{NCT01917331}}
\newcommand{\ExampleRows}{3}

\newcommand{\ExamplePos}{2}

\newcommand{\ErrCaseOneStat}{p=0.001}

\newcommand{\ErrCaseTwoPhase}{Phase 3}
\newcommand{\ErrCaseTwoStat}{p=0.004}

\newcommand{\ErrCaseTwoLeadConf}{0.85}

\newcommand{\NSizePairs}{six}
\newcommand{\NSizeSeparated}{two}
\newcommand{\NSizeSeparatedCap}{Two}
\newcommand{\SizeSeparatedFrom}{4\,B and 8\,B}
\newcommand{\SizeSmallest}{Qwen3-0.6B}
\newcommand{\SizeBiggestDiff}{0.110}

\newcommand{\SizeSayYesHi}{0.507}
\newcommand{\SizeSayYesLo}{0.371}

\newcommand{\UnphasedSpearman}{0.485}
\newcommand{\UnphasedConstant}{0.535}

\newcommand{\UnphasedClimber}{Claude Opus 4.6}
\newcommand{\UnphasedClimberPhased}{twenty-first}
\newcommand{\UnphasedClimberHere}{third}
\newcommand{\UnphasedClimberMove}{18}
\newcommand{\UnphasedClimberMoveArt}{an}
\newcommand{\UnphasedFaller}{GPT-5.2}
\newcommand{\UnphasedFallerPhased}{fifth}
\newcommand{\UnphasedFallerHere}{eighteenth}
\newcommand{\UnphasedFallerMove}{13}
\newcommand{\UnphasedLeader}{Claude Opus 4.8}
\newcommand{\PhasedLeader}{Claude Opus 5}

\begin{document}

\maketitle

\begin{abstract}
Most benchmarks for trial outcome prediction label whole trials, which needs a curator to decide whether a program succeeded.  This one labels something narrower that the registry already answers: one registered statistical analysis, positive when the p-value the sponsor posted to ClinicalTrials.gov falls below 0.05, or, where no posted p-value settles it, when the reported confidence interval excludes the null.  An analysis the registry does not decide stays unlabeled.  The test set holds the analyses whose results were submitted in 2026, and on them we score frontier models reading the registry text alone, fine-tuned open checkpoints of several sizes, and a TF-IDF gradient-boosting baseline fitted on the same prompt.  \NPairedWinHolmWordCap\ of the \NModels\ beat that baseline under a paired trial-clustered bootstrap with a Holm correction, all three with reported knowledge cutoffs extending into the test window, though a difference-in-differences on that exposure finds no advantage from it, and the median model is level with it.  The errors the field shares are mostly significant results called non-significant, and where they fall depends on how the label was read off the record.  Accuracy pooled over the three label strata describes their mixture as much as the predictions, and the models were queried after the results had been posted, so these are retrospective scores and not forecasts.  A companion study forecasts trial-level outcomes on a separate cohort of ongoing trials, committing its predictions before they read out.
\end{abstract}

\section{Introduction}

Clinical trials are the costliest and longest stage of drug development.  A single Phase~3 trial cost between \$11.5M and \$52.9M depending on therapeutic area, averaging \$19.9M, in the 2013--2014 dollars of the study that measured it \citep{sertkaya2014examination}. Most drugs that enter Phase~1 never reach approval.  Published approval rates are 10.4\% over 4{,}451 drugs \citep{hay2014clinical} and 13.8\% over 406{,}000 registry records \citep{wong2019estimation}. A forecast that is right often enough would move money away from trials that are going to fail.

A sponsor deciding what to fund next wants to know which programs will read out, which is why it matters what a general-purpose language model can get from a registry record and what it cannot.

Large language models train on corpora that include the biomedical literature, so they carry knowledge of drug mechanisms, disease biology and trial methodology.  There is no standard benchmark for testing them on trial outcomes.  Published work uses different datasets, different definitions of the outcome, and few models in common.

\textbf{The unit of prediction.} A trial-level benchmark predicts whether a program advanced, which is the question a developer acts on and which a curator has to judge. We ask a narrower one the registry answers by itself. \emph{Will the analysis the sponsor registered for this endpoint report a result below its nominal significance threshold?} The target records statistical rejection.  A significant result can record harm as readily as benefit, and trial success turns on information the registry does not hold, so the label records neither.

\textbf{What the test window settles.} Nearly all test trials here \emph{started} before the evaluated models' cutoffs, and all of them \emph{posted results} in 2026. These accuracies measure a trial already under way, not a design judged before it starts. Section~\ref{sec:discussion} gives the reason a cohort of the second kind is small for any model deployed today.

This paper makes five contributions:

\begin{enumerate}
    \item \textbf{Comparison-level benchmark}: \NComparisons\ comparisons across 24{,}201 trials from the AACT database, of which \NLabelled\ carry a label read off the posted p-value, its directional modifier or the confidence interval.  The label manifest and the per-comparison model predictions are released with this preprint.

    \item \textbf{Temporally held-out test set}: the cohort is held out by results-submission date rather than trial-registration date, which ensures posted statistical outcomes post-date the split while leaving pre-submission public disclosures and multi-year in-flight signals uncontrolled (Table~\ref{tab:leakage}).  Section~\ref{sec:dataset} gives the sizes and Section~\ref{sec:knowledge_cutoff} measures how far each model's cutoff date proxy reaches into the 2026 window.

    \item \textbf{Evaluation against a trained baseline}: \NApi\ frontier LLMs, \NSft\ fine-tuned checkpoints from 0.6B to 8B, and two classical models fitted on the same rows and the same prompt text. Every model is compared with the baseline under a paired trial-clustered bootstrap rather than against its point estimate, with a Holm correction over the family (Section~\ref{sec:rankings}).

    \item \textbf{Stratum-aware evaluation}: the three label strata do not share one majority class, so a single pooled accuracy describes the mixture of reporting formats as much as the predictions and is not comparable across benchmarks built from a different one (Section~\ref{sec:stratum_failure}).

    \item \textbf{Shared failure modes}: where most models are wrong together, the comparison is usually one that did reach significance and was called non-significant. Section~\ref{sec:failure_modes} reports which kinds of comparison carry these shared errors, and reads the leading models' stated reasoning on them against their reasoning when they answer correctly.
\end{enumerate}

\section{Related Work}
\label{sec:related}

\paragraph{Trial outcome prediction and its benchmarks.} Most work on trial outcome prediction uses the TOP target and varies the model.  TOP, introduced with HINT \citep{fu2022hint}, labels roughly 17{,}000 trials as successes or failures using outcome annotations licensed from IQVIA and models them with a hierarchical graph over drug, disease and eligibility criteria.  The work that follows keeps that label and changes the predictor instead, through per-topic meta-learning \citep{wang2023spot}, modality-specific expert encoders \citep{zhang2025mexactp}, pre-training on successful trials \citep{zhang2025cladmop} and converting every modality to natural language before a mixture of experts \citep{zheng2024multimodal}.  The industrial version of the same target is inClinico \citep{aliper2023prediction}, which ensembles target-choice and trial-design models and posts date-stamped forecasts.  

Its current form, inClinico Agent, embeds endpoint-specific tree-ensemble models, trained separately for efficacy and safety/toxicity on strictly registration-time biological, design, and operational features, within a multi-agent retrieval and verification architecture \citep{chen2026inclinicoagent}.  That study evaluates its models on time-split test sets of trials initiated in 2021 or later, 2{,}347 for efficacy and 1{,}485 for safety/toxicity and introduces ClinicoBench, a prospective benchmark comparing inClinico Agent against five web-enabled frontier LLMs on \NProspTrials\ ongoing trials with forecasts frozen before readout.  Whereas that work forecasts trial-level primary-endpoint attainment prospectively from curated registration-time features, we conduct a retrospective diagnostic benchmark at the level of individual registered statistical analyses that already carry posted results, using raw ClinicalTrials.gov registry text alone.

A second line enlarges the data.  The difference that matters here is where each resource reads its label from.  TrialBench \citep{chen2025trialbench} publishes 23 AI-ready datasets over eight design tasks and TrialPanorama \citep{wang2025trialpanorama} assembles 1.66M records across fifteen registries, and in both the outcome is a field carried along in the record, not a label read off the posted statistics.  CTO \citep{gao2024automatically} is the one that removes the licensing dependency, labeling roughly 125{,}000 trials by weak supervision that combines about fifteen labeling functions by data programming, among them posted p-values, trial status, amendments, an LLM reading linked PubMed abstracts, news sentiment and the sponsor's share price.  Only the first of those signals is the posted statistic itself.  Neighboring targets have their own literature, including trial duration \citep{yue2024trialdura}, enrollment success \citep{yue2024trialenroll} and trial-document similarity \citep{wang2022trial2vec}.

\paragraph{What is different here.} All of that work labels a whole trial or a phase transition.  The benchmark here labels a single registered analysis, one primary endpoint on the arm groups that analysis names (Section~\ref{sec:formal}), and reads the label off the statistical analysis the sponsor posted.  The closest overlap is CTO, which applies explicit rules to the posted primary-endpoint p-value of completed trials before its weak labels are combined.  The difference is one of level and provenance.  CTO resolves its signals into one verdict for the trial.  Any such verdict is the output of an aggregation rule that the benchmark designer has to choose and the registry does not supply.  Here a single posted analysis is the sole source and the comparison is never aggregated (Section~\ref{sec:granularity}).  Section~\ref{sec:top_agreement} compares the two kinds of label.

\paragraph{Language models on trial text.} Language models perform well on trial-adjacent tasks and less well on outcome prediction.  They match patients to trials zero-shot \citep{jin2024matching}, carry instruction-tuned search, summarization and design \citep{lin2024panacea}, generate eligibility criteria \citep{wang2023autotrial} and split outcome reasoning across specialized agents \citep{yue2024clinicalagent}.  On the prediction side \citet{jin2024can} compare several LLMs against HINT and find them biased toward predicting success and largely unable to identify failures. Two systems change the target or the role instead.  CTP-LLM \citep{reinisch2024ctpllm} fine-tunes on protocol text for phase transitions and AutoCT \citep{liu2025autoct} uses LLM agents as feature engineers for a classical model, not as predictors.  Benchmarks for medical language models ask a different question.  MedQA \citep{jin2021disease} set the exam-question format and Med-PaLM \citep{singhal2023large} first passed it, MedHELM \citep{bedi2025medhelm} moves the question to tasks clinicians actually perform, and ClinBench \citep{villanueva2025clinbench} scores the extraction of structured fields from clinical notes. None of those benchmarks scores the prediction of a trial outcome.

Closest in spirit, ClinicalBench \citep{chen2024clinicalbench} asks whether LLMs beat traditional machine learning on clinical prediction and finds that they do not, at any scale or under any prompting strategy it tried.  The prediction there is made from patient records, so the unit, the input and the label all differ from ours.  Section~\ref{sec:rankings} puts the same question to trial outcomes.

\paragraph{Evaluation methodology.} Accuracy and $F_1$ reward a model that is right on the majority class, while Matthews' correlation asks all four confusion-matrix cells to be good in proportion to both class sizes \citep{chicco2020advantages}, so we report macro-$F_1$ and MCC together.  Our comparisons are grouped within trials, and \citet{cameron2008bootstrap} show that ignoring such clustering understates the variance, which is why every interval here is clustered on the trial (Section~\ref{sec:scoring}).  On the split, \citet{gorman2019standard} and \citet{sogaard2021random} show that rankings from one random split overstate performance and fail to replicate when the split is redrawn, which is why the test set here is separated by submission date.  We bound contamination \citep{sainz2023contamination, wang2026beyond}: Section~\ref{sec:knowledge_cutoff} quantifies the temporal overlap between registry submission and each model's reported cutoff, which does not establish what a model read.

\section{The Benchmark}
\label{sec:approach}

\begin{figure}[t]
\centering
\adjustbox{max width=\linewidth}{\input{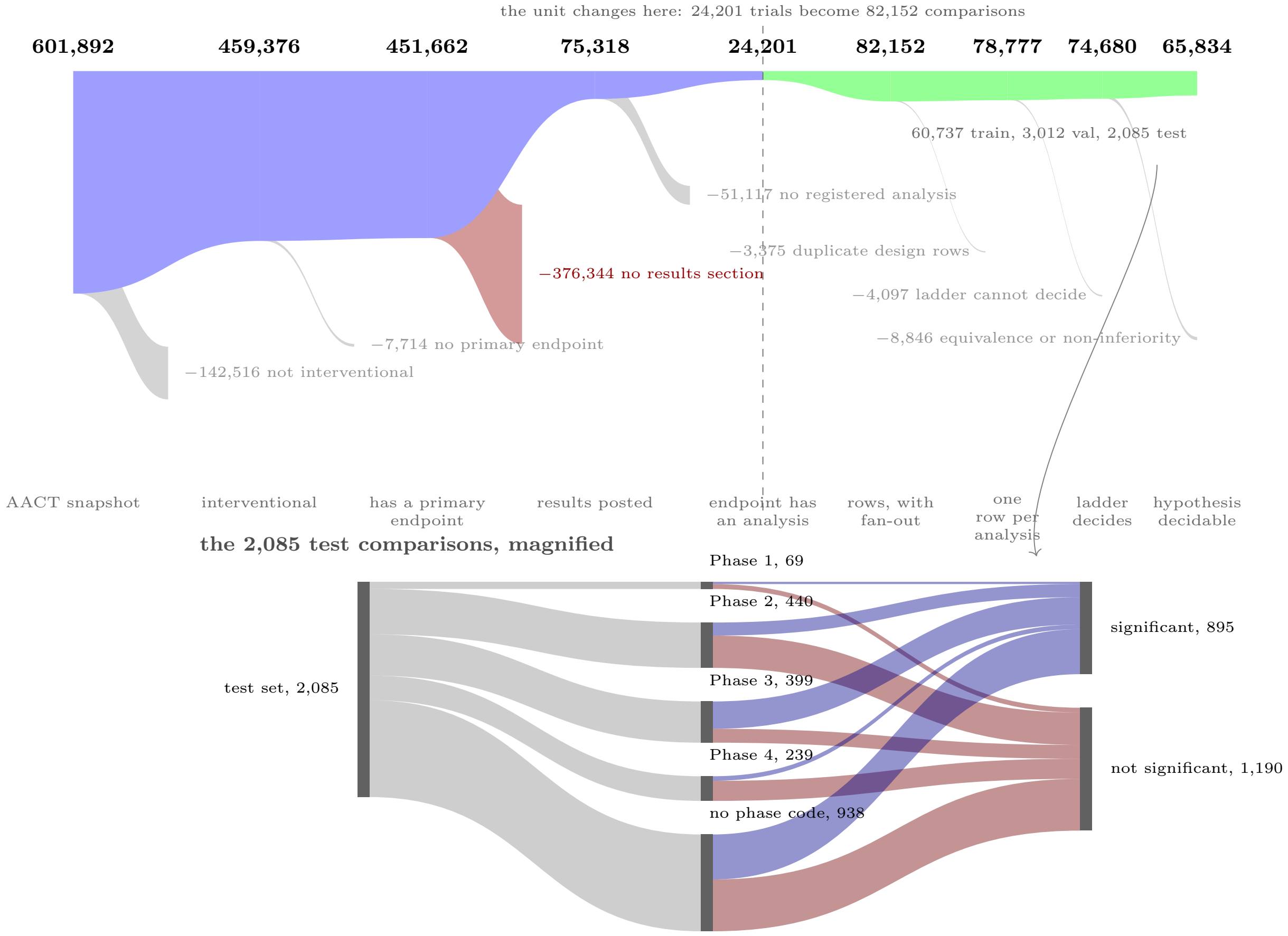}}
\caption{\textbf{Where the registry goes.} Every filter in the build.  The unit changes at the marked step from the trial to the registered analysis, and the largest loss is drawn in red.  The test set is redrawn below, magnified on its own scale, by phase and then by outcome.}
\label{fig:benchmark_overview}
\end{figure}

From the AACT snapshot of 7~September~2026, a three-tier label ladder and strict quality filters yield \NLabelled\ labeled comparisons (60{,}737 train, 3{,}012 validation, \NTestFull\ test), each carrying the tier that produced it. Figure~\ref{fig:benchmark_overview} gives the loss at every step of the build and Appendix~\ref{app:construction} the rule behind each step.  The largest single loss is the requirement that a results section exists, which removes \NNoResults\ of the \NWithEndpoint\ trials that reach it, since a trial that never posted results cannot be labeled by any method.

That filter buys a scorable benchmark at a price.  A trial that has posted its statistics can be scored today, but it has been public long enough for a model to have met it, and the trials that post are not a random sample of those that finish.  A trial still running leaks nothing and can be measured on nothing until it reads out.  The companion ClinicoBench benchmark takes that second side \citep{chen2026inclinicoagent}, forecasting \NProspTrials\ ongoing trials at the trial level with predictions frozen before readout.  Its cohort is drawn from a curated, target-resolved database rather than from the build described here, so the two share the registry but not a corpus, a unit or a regime, and no number from one bounds a number from the other.  Of the \NTestFull\ labeled test comparisons, we score the \NTest\ whose trial records a development phase (Section~\ref{sec:dataset}), and every per-model number in this paper is computed on them unless stated otherwise.

\subsection{Unit and Target}
\label{sec:formal}

The observation is one registered statistical analysis, identified by its \texttt{outcome\_analysis\_id} in the \texttt{outcome\_analyses} table of AACT \citep{tasneem2012aact}, the relational mirror of the ClinicalTrials.gov results database \citep{zarin2011results}.  The row names a trial $t$, one registered primary endpoint $e$ and one set $G$ of the trial's arm groups, which Appendix~\ref{app:table_chain} resolves to the arms themselves so that every prompt names the groups being compared.  That triple does not identify the row, since a sponsor may register several analyses of the same endpoint on the same arms, so a row is $c = (t, e, G, a)$, with $a$ numbering those.  We call such a row a \emph{comparison}, a name for the registered analysis and not for a pair of arms, and write $\mathcal{C}$ for the set of them. Table~\ref{tab:worked_example} shows one trial as the benchmark sees it. \ExampleTrial\ registers \ExampleRows\ primary analyses of the same two arm groups on \ExampleRows\ endpoints, so it contributes \ExampleRows\ rows. \ExamplePos\ of them clear $\alpha$ and the third does not, and two rungs of the ladder decide them, so a single label for the trial would have to be chosen by some rule the registry never states.

\begin{table}[htbp]
\caption{\textbf{One trial, every comparison it contributes.}  The 3 registered analyses of NCT01917331 (Phase 3), which share one pair of arm groups and differ in endpoint.  \emph{Stratum} is the rung of Section~\ref{sec:formal} that decided the row.  The labels differ within the trial, which is why the benchmark scores the analysis.}
\label{tab:worked_example}
\centering\small
\setlength{\tabcolsep}{4pt}
\begin{tabular}{@{}lp{0.42\linewidth}rcc@{}}
\toprule
\texttt{outcome\_analysis\_id} & Primary endpoint & Reported & Stratum & $y$ \\
\midrule
130830189 & 1\_Change From Baseline in Pre-dose Morning Forced Expiratory Volume in the 1st Second (FEV1) -- at Week 26 & p $<$ 0.001 & $S_{2}$ & 1 \\
130830190 & 2\_Change From Baseline in 2-hour Post-dose FEV1 -- at Week 26 & p $<$ 0.001 & $S_{2}$ & 1 \\
130830191 & 3\_Transition Dyspnoea Index (TDI) Focal Score -- at Week 26 & p=0.16 & $S_{1}$ & 0 \\
\bottomrule
\end{tabular}

\smallskip
{\footnotesize All three rows compare \emph{CHF 5993 pMDI} against \emph{CHF 1535 pMDI Foster\textregistered{}}.}
\end{table}

In 77.0\% of the \NTest\ scored rows the analysis contrasts a treatment arm with a control, and in the rest $G$ holds a single group, a within-arm or pre--post test.  We report the single-group share wherever it could change a reading.

The model is given the trial's registered design and protocol text and the primary outcome specification, listed field by field in Section~\ref{sec:prompt}.  It predicts whether that analysis \emph{will reach statistical significance}: a p-value below the threshold $\alpha$, which is $0.05$ throughout.  We write $y(c) = 1$ where it does and $y(c) = 0$ where it does not.  For brevity, some error tables refer to a $y = 1$ row as a statistical ``success'' and a $y = 0$ row as a ``failure,'' meaning strictly whether the registered test cleared $\alpha = 0.05$.  These labels are not equivalent to the clinical trial-level outcomes modeled in curated benchmarks such as ClinicoBench \citep{chen2026inclinicoagent}: a single trial routinely carries rows of both kinds (Table~\ref{tab:worked_example}), 23.0\% of scored rows are single-arm or pre--post tests with no comparator arm, Phase~1 pharmacokinetic tests are retained alongside efficacy endpoints, and a statistically significant result can reflect treatment harm as readily as benefit (Section~\ref{sec:label_meaning}).

\paragraph{Why the analysis and not the trial.}
\label{sec:granularity}
Sponsors act on arm-endpoint pairs, not on whole trials, and a Phase~2 dose-ranging trial comparing three doses against placebo on five endpoints runs fifteen statistical tests whose outcomes routinely disagree.  A trial-level label $Y(t)$ is recoverable from the analysis-level labels $y(c)$ only through an aggregation rule $g$ that the benchmark designer must choose and the registry does not supply, and that choice is not cosmetic.  The 157 labeled trials declaring 11 or more co-primary endpoints are 86.6\% positive under a disjunctive $g$ and 8.3\% under a conjunctive one, the same trials and the same posted statistics 78 points apart.  Working at the level of the registered analysis removes $g$ from the benchmark.

\paragraph{The label ladder.} Write $\rho(c)$ for the exact p-value the registry reports for a comparison $c$ and $\mathrm{CI}(c)$ for the confidence interval it reports for the effect, where either exists.  Write $\nu$ for that interval's null value, which the interval has to exclude before the effect counts as real; Appendix~\ref{app:construction} gives $\nu$ for each form of effect.

A registry entry often gives a bound in place of an exact p-value.  Such a bound names a set of possible values, so write $I(c)$ for that set: $(0, v)$ for a reported $p < v$ and $(v, 1)$ for $p > v$, with $v$ the number the sponsor printed.  The statistic decides the row when every value consistent with it falls on one side of $\alpha$, and a bound that straddles $\alpha$ decides nothing, so the row drops to the next rung, and it goes unlabeled only if no rung below the p-value decides it either.

In the ladder below, $\mathbf{1}[\,\cdot\,]$ is one when the statement inside it holds and zero when it does not, and $\varnothing$ marks a row left unlabeled.  The rung that decides a row names its stratum, $S_{1}$ to $S_{3}$, which the rest of the paper calls the exact p-value, censored and CI-derived strata; $S_{\varnothing}$ holds the rows none of them decides. \[ y(c) \;=\;
  \begin{cases}
    \mathbf{1}[\rho(c) < \alpha]        & \text{if } \rho(c) \text{ exists}
      \quad (\text{stratum } S_{1}),\\[2pt]
    1 & \text{else if } I(c) \subseteq (0, \alpha)
      \quad (\text{stratum } S_{2}),\\[2pt]
    0 & \text{else if } I(c) \subseteq [\alpha, 1)
      \quad (\text{stratum } S_{2}),\\[2pt]
    \mathbf{1}[\nu \notin \mathrm{CI}(c)] & \text{else if } \mathrm{CI}(c)
      \text{ exists and } E(c)
      \quad (\text{stratum } S_{3}),\\[2pt]
    \varnothing                         & \text{otherwise.}
  \end{cases}
\] Here $E(c)$ is the eligibility condition for reading an interval.  It is a heuristic, not a definition: the registry must record a superiority design, or record \texttt{OTHER} without the bioequivalence signature of a geometric mean ratio reported with a 90\% interval.  An \texttt{OTHER} row is not thereby established to be a superiority test. Appendix~\ref{app:construction} gives the condition in full.

The threshold $\alpha = 0.05$ is a benchmark convention and a contested one \citep{wasserstein2016asa}.  We adopt it because it is the criterion the registry's reported statistics can be read against, and not because the registry records whether a given sponsor fixed it in advance.  The strata partition $\mathcal{C}$, and we keep the residual $S_{\varnothing}$ with \texttt{label = NULL} instead of discarding it, so its 12{,}943 outcomes stay unknown rather than being counted as negative. Appendix~\ref{app:construction} records which rung each of them failed at.

\subsection{Scoring}
\label{sec:scoring}

We rank by macro-$F_{1}$, the unweighted mean of the positive-class and negative-class $F_{1}$ scores, so that a model cannot hide a poor rare-class score behind a good common-class one.  Accuracy can, because it is invariant to which class an error falls on, which is where the models of Section~\ref{sec:rankings} differ.

Comparisons are not independent, since a trial contributes every endpoint and every arm grouping it registers, and the \NTest\ scored comparisons come from \NTrials\ trials.  All intervals therefore come from a bootstrap \citep{efron1979bootstrap} that resamples \emph{trials} with replacement and keeps each drawn trial's comparisons whole.  Resampling rows instead treats correlated comparisons as independent evidence and returns intervals narrower by a median factor of \ClusterRatioMedian{} across the \NModels\ models.

A constant predictor is scored two ways, because the label strata differ in which answer is safer.  Write $w_{k}$ for the share of the scored comparisons that fall in stratum $S_{k}$ and $\pi_{k}$ for the fraction of those that are positive, with $k$ running over the three labeled strata.  The \emph{pooled} constant answers the global majority class everywhere; the \emph{stratified} one answers each stratum's own majority.  Writing $A_{\mathrm{pool}}$ and $A_{\mathrm{strat}}$ for the accuracies the two reach, the gap between them is
\begin{equation}
\label{eq:mixture}
  A_{\mathrm{strat}} - A_{\mathrm{pool}}
  \;=\; \sum_{k} w_{k}\left|\pi_{k} - \tfrac{1}{2}\right|
        \;-\; \left|\sum_{k} w_{k}\left(\pi_{k} - \tfrac{1}{2}\right)\right|
  \;\ge\; 0 .
\end{equation}
On this test set they are \PropPool\ and \PropStrat, because $S_{1}$ and $S_{3}$ are \PropMajOne{} while $S_{2}$ is \PropMajTwo.  The stratified figure is a diagnostic, not an opponent a model is asked to beat, since which reporting form a sponsor used is fixed only once the result exists. Section~\ref{sec:stratum_failure} measures where each model sits against both.

\subsection{Building the Label}

\paragraph{What the label means.}
\label{sec:label_meaning}
The label records how the registry reports the outcome of the trial's own registered analysis, read at $\alpha$.  It is \emph{not} a judgment that the treatment helped, since a significant result can record harm as readily as benefit and a p-value inside a testing hierarchy carries a meaning the number alone does not show.  We call the target reported statistical significance and avoid the words \emph{benefit}, \emph{efficacy} and \emph{approval} for it. Phase~1 pharmacokinetic endpoints and comparisons whose arms report identical numbers are kept and flagged, not deleted (Appendix~\ref{app:construction}), because removing either would select on the reporting convention we set out to measure.

\paragraph{The limits of the target.} A reported p-value, exact or bounded, decides the row, and the modifiers AACT uses to say how its numbers should be read are set out in Appendix~\ref{app:construction}.  Where none is reported we inspect the interval, and a positive label requires it to exclude $\nu$, which is equivalent to $p < 0.05$ only for a two-sided 95\% interval read against a matching superiority test, and neither condition holds everywhere.  The stated coverage is not constant, since \texttt{ci\_percent} takes 60 distinct values, and a non-inferiority design asks instead whether one directional bound stays inside a pre-specified margin, which AACT does not store.  For those rows no label is recoverable from the registry at all and a second pass withdraws them, the single largest reason a comparison goes unlabeled.  $S_{3}$ is therefore a rule-derived evidence label rather than a p-value, which is why the tier travels with every row and $S_{3}$ is reported as its own stratum throughout.

\subsection{The Prompt}
\label{sec:prompt}

The prompt is structured, and Appendix~\ref{app:eval_details} gives its instruction preamble and a representative prompt with the trial record in full.

One line of that preamble shapes every number in this paper.  After naming the task it tells the model, \emph{if information is insufficient, lean toward FAILURE (0) with low confidence}.  That is a prior, not a description of the task, and it pushes every API model toward the negative answer, so the say-yes rates of Section~\ref{sec:rankings} and the per-class recalls throughout are rates under that instruction and not under a neutral one.  It also runs opposite to the pronounced optimism bias observed when language models are prompted neutrally on trial outcomes \citep{jin2024can, chen2026inclinicoagent}.  Because we did not run a neutral-prompt variant here, we cannot isolate how much of the conservatism in the operating points of Table~\ref{tab:main_results} is induced by this instruction rather than by intrinsic model calibration.

The same preamble states the target as $p < \alpha$, which is what decides a row in $S_{1}$ and $S_{2}$.  It is not what decides one in $S_{3}$, where the label is read off an interval and the equivalence to a p-value holds only under the conditions set out above.  \SThreeScoredShare\ of the scored comparisons fall in $S_{3}$, so on those rows the instruction names a narrower target than the rule that scores them.  We report $S_{3}$ as its own stratum throughout for this reason, and we did not rewrite the preamble, which would have made the completed runs incomparable.

\paragraph{Field length caps.} Five free-text fields are capped, and a field over its cap keeps its first characters and ends in \texttt{(truncated)}; it is not dropped whole. Appendix~\ref{app:truncation} gives the cap on each field and scores a sample of heavily capped comparisons twice, once capped and once restored.  Neither paired difference has an interval excluding zero, which is evidence of no large effect on those rows, not a bound on the average cost of capping across the cohort.

All \NSft\ fine-tuned checkpoints read this same prompt string, preceded by a short system message naming the task and followed by an answer tag, and were fine-tuned on those same strings.  The two groups of models in Table~\ref{tab:main_results} are therefore matched on input as well as on rows and labels.  A checkpoint emits one token where an API model returns a JSON object, and the sequence limit those runs were trained under is not applied when they are scored (Appendix~\ref{app:training_details}).

\paragraph{Prompt sanitization.} No statistic derived from \texttt{outcome\_analyses} reaches a prompt, and neither do the post-hoc administrative fields \texttt{overall\_status}, \texttt{enrollment\_type} and \texttt{results\_first\_submitted\_date}.  What remains is trial design and protocol free text, namely the NCT identifier, title, phase, sponsor, conditions, interventions, design, eligibility criteria, registered arm groups, summaries, locations and the primary outcome measure, time frame and description.  Two of those blocks come from the post-results state of the record, the arm titles and descriptions, which exist only once a sponsor posts results, and the outcome description, which AACT stores at its \emph{latest} protocol version.  Neither carries an outcome statistic, and we measured the consequence rather than assuming it.  A TF-IDF logistic-regression probe trained on the training partition (disjoint trials) reaches AUC 0.736 on the test set with these blocks present and 0.731 with them deleted, which bounds their contribution to this probe and not what a stronger probe could find.  30.5\% of retained arm descriptions are phrased in the past tense (Appendix~\ref{app:training_details}); while a linear n-gram probe shows minimal sensitivity to these post-results blocks, frontier LLMs may still exploit subtle semantic and tense cues that a registration-time record would not carry.  A rule-based scanner then excises individual sentences asserting a post-hoc event from every free-text field and from the prompts the fine-tuned models receive (Appendix~\ref{app:training_details}).

\subsection{Holding Out the Test Set, and What That Controls}

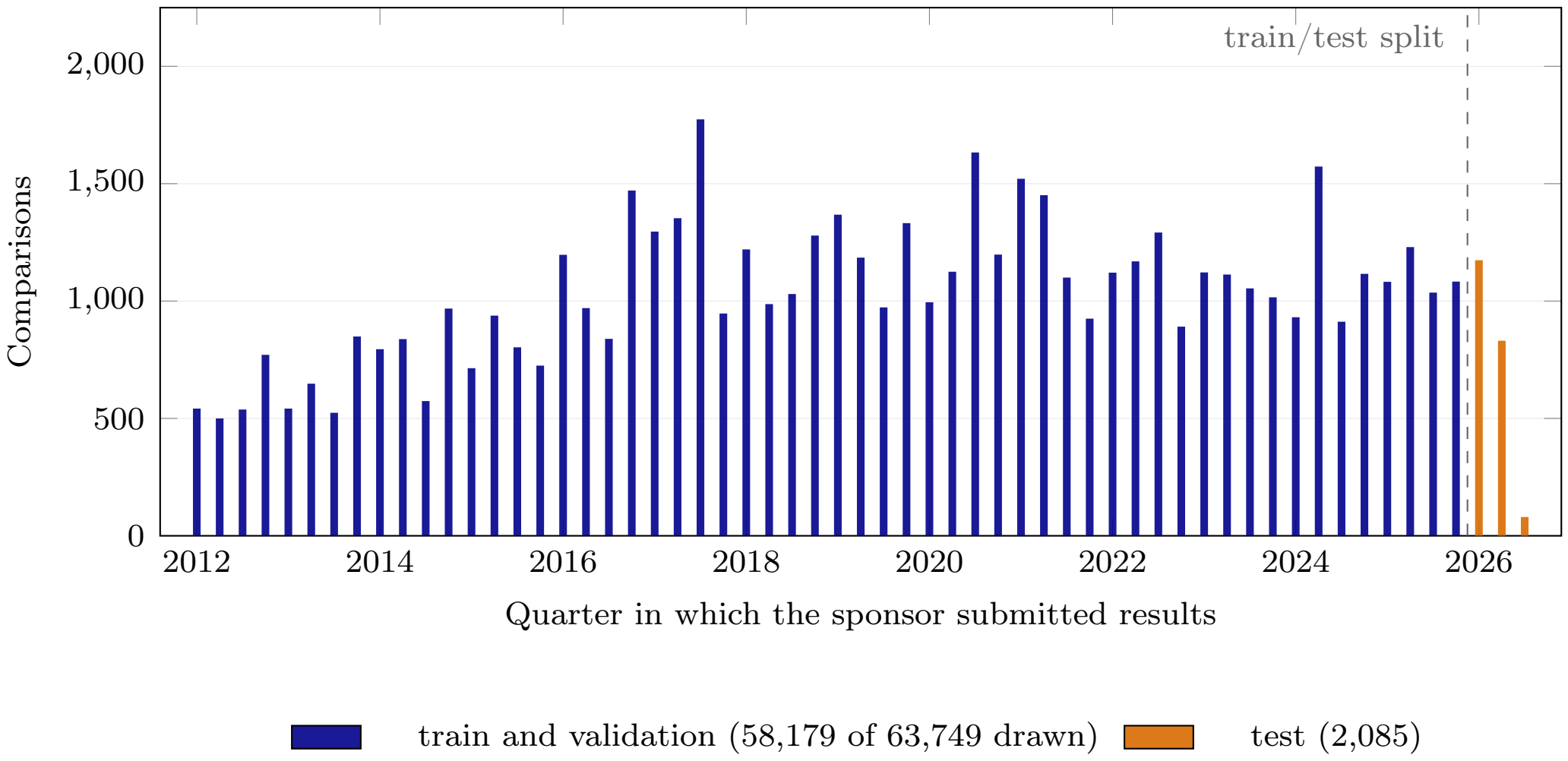
\begin{figure}[t]
\centering
\adjustbox{max width=\linewidth}{%% figs/main/split_density.tex -- AUTO-GENERATED by split_density_gen.py
%% train+val 58,179 comparisons from 2012, test 2,085; split at 2026.00.
\begin{tikzpicture}
\begin{axis}[
    width=12.2cm, height=4.6cm, scale only axis=true,
    ymin=0, ymax=2250,
    ytick distance=500, bar width=1.9pt,
    xmin=2011.6, xmax=2026.9,
    xtick={2012,2014,2016,2018,2020,2022,2024,2026},
    xticklabel style={/pgf/number format/1000 sep=},
    xlabel={Quarter in which the sponsor submitted results},
    ylabel={Comparisons},
    xlabel style={font=\scriptsize}, ylabel style={font=\scriptsize},
    tick label style={font=\scriptsize},
    ymajorgrids, grid style={gray!18, very thin},
    legend style={at={(0.5,-0.32)}, anchor=north, legend columns=2,
                  font=\scriptsize, draw=none, fill=none,
                  column sep=12pt, /tikz/every even column/.append style={column sep=4pt}},
    legend cell align=left, clip mode=individual]

\addplot[ybar, area legend, draw=none, fill=blue!55!black, fill opacity=0.9] coordinates {
  (2012.00,542) (2012.25,500) (2012.50,538) (2012.75,771) (2013.00,542) (2013.25,648) (2013.50,524) (2013.75,849)
  (2014.00,795) (2014.25,838) (2014.50,574) (2014.75,968) (2015.00,714) (2015.25,938) (2015.50,803) (2015.75,725)
  (2016.00,1197) (2016.25,970) (2016.50,839) (2016.75,1471) (2017.00,1296) (2017.25,1353) (2017.50,1774) (2017.75,947)
  (2018.00,1220) (2018.25,987) (2018.50,1030) (2018.75,1279) (2019.00,1368) (2019.25,1185) (2019.50,973) (2019.75,1332)
  (2020.00,995) (2020.25,1125) (2020.50,1633) (2020.75,1198) (2021.00,1521) (2021.25,1451) (2021.50,1100) (2021.75,925)
  (2022.00,1121) (2022.25,1169) (2022.50,1292) (2022.75,891) (2023.00,1122) (2023.25,1113) (2023.50,1054) (2023.75,1016)
  (2024.00,931) (2024.25,1573) (2024.50,912) (2024.75,1116) (2025.00,1082) (2025.25,1230) (2025.50,1036) (2025.75,1083)
 };
\addlegendentry{train and validation (58{,}179 of 63{,}749 drawn)}
\addplot[ybar, area legend, draw=none, fill=orange!85!black, fill opacity=0.9] coordinates {
  (2026.00,1174) (2026.25,831) (2026.50,80)};
\addlegendentry{test (2{,}085)}

\draw[black!60, dashed, thin] (axis cs:2025.875,0) -- (axis cs:2025.875,2250);
\node[font=\scriptsize, anchor=north east, text=black!60] at (axis cs:2025.800,2250) {train/test split};

\end{axis}
\end{tikzpicture}}
\caption{\textbf{When the benchmark is.}  Labeled comparisons per quarter of results-submission date, the date the split is taken on, with the train and validation splits in blue and the test window in orange.  The axis starts at 2012 and the 5{,}570 earlier training comparisons are counted in the legend only.  Where each model's knowledge cutoff falls against this window is Figure~\ref{fig:cutoff_timeline}.}
\label{fig:split_density}
\end{figure}

The hold-out is by date.  Everything whose results were submitted to the registry through 2025 forms the train and validation splits, and calendar 2026 the test set (Section~\ref{sec:dataset}).  Figure~\ref{fig:split_density} shows where that cut lands: the test window is three quarters of a cohort whose density has been roughly flat since 2017.  Submission precedes public posting by a median of 57 days, so the split falls earlier than the date a result became visible.  The test set is not thereby leakage-free: a model's cutoff can fall inside the window, and a topline can reach a press release months before the registry (Section~\ref{sec:knowledge_cutoff}).  Table~\ref{tab:leakage} states each source of leakage, the control we apply and what is left over.

\begin{table}[htbp]
\centering\small
\caption{\textbf{What the design controls.}  The residual column is why Section~\ref{sec:knowledge_cutoff} measures exposure.}
\label{tab:leakage}
\begin{tabular}{@{}p{0.23\linewidth}p{0.36\linewidth}p{0.33\linewidth}@{}}
\toprule
Source of leakage & Control & Residual \\
\midrule
The posted result itself &
No outcome statistic reaches any prompt; results posted in 2026 &
Seven of 19 models have cutoffs inside or after the window \\
A surrogate that implies the result &
Post-hoc status fields excluded; post-hoc sentences excised &
A topline may have been public before the registry posting \\
In-flight signal &
None: registry edits and trial continuation were public throughout &
Uncontrolled by construction; the trial is under way while it is scored \\
Sponsor and mechanism priors &
None: these are the features the task is about &
Base rates differ by sponsor and intervention (Section~\ref{sec:context_strata}) \\
\bottomrule
\end{tabular}
\end{table}

\subsection{What the Test Set Looks Like}

Table~\ref{tab:phases_combined} gives the test set by phase, and Appendix~\ref{app:test_set_details} gives it by label provenance.  Appendix~\ref{app:per_phase} shows how much of the spread in positive rate across phases is tier composition rather than what happened in the trials.

\section{Experiments}
\label{sec:experiments}

\subsection{The Scored Cohort}
\label{sec:dataset}

The unit throughout is the comparison of Section~\ref{sec:formal}, and the cohort every model in the main tables is scored on is the \NTest\ comparisons whose results were submitted during 2026 and whose trial records a development phase.  Table~\ref{tab:phases_combined} gives that cohort by phase.  The \NUnphased\ unphased comparisons are held out of it because they are a different population, not a noisier sample of the same one.  Pooling the two would make every headline number a statement about the mixture as much as about the models, which is the failure Equation~\eqref{eq:mixture} makes exact.  We report them separately wherever they carry the substance, in Appendix~\ref{app:context_strata} for intervention type and Appendix~\ref{app:unphased} for the full unphased leaderboard.  Both populations are labeled by the same ladder, and every number we report for either is computed from the same snapshot.

\subsection{API Models Evaluated}
\label{sec:api_models}

Every API model is evaluated through one interface.  Each receives an identical structured prompt built from the trial's registry record and returns a JSON object with fields \texttt{success}, \texttt{confidence} and \texttt{reasoning}, at temperature~0, so what separates two API rows of Table~\ref{tab:main_results} is the model and not the way it was asked.  The grid is \NApi\ frontier models from Google, OpenAI, Anthropic, xAI, Moonshot \citep{kimi2025k2} and DeepSeek \citep{deepseek2024v3}. Table~\ref{tab:cutoffs} names each one with the API identifier its request carried and the cutoff date used for it, and Appendix~\ref{app:eval_details} shows the prompt's instruction preamble and one complete prompt as a model received it.

\subsection{Fine-Tuned Baseline}
\label{sec:sft}

To place the API results on an absolute scale, we fine-tune \NSft\ checkpoints across two families, Qwen3-Base \citep{yang2025qwen3} and Liquid AI's LFM2.5 \citep{liquid2025lfm25,liquid2025lfm2}, spanning 0.6B to 8B parameters.  One protocol covers all six and does not move from checkpoint to checkpoint, LoRA adapters over a frozen base, one epoch of the labeled training split, one seed.  Appendix~\ref{app:training_details} prints that protocol in full, with the two settings that vary with memory and not with the experiment, and the control runs behind the choice of one epoch and of the natural class distribution.

The six are comparable to the API grid through the scoring, not the training.  They are scored on \emph{the same} \NTest\ comparisons as the API models, so Table~\ref{tab:main_results} is a single leaderboard.  They read the same prompt string the API models are sent, which is the string they were fine-tuned on, and it passes through the same sentence excision.  The training split shares no trial with the test set.

\subsection{Evaluation Protocol}
\label{sec:eval_protocol}

We rank by macro-$F_1$ throughout, for the reason given in Section~\ref{sec:scoring}.  Accuracy is reported alongside it because it is familiar, and because the per-stratum analyses are stated as a margin over a stratum's majority-class accuracy.  The two are never mixed within one comparison.

All intervals are percentile 95\% intervals from a 2,000-resample bootstrap that resamples trials, not rows (Section~\ref{sec:scoring}).

Models emit the binary label directly, so there is no probability-threshold sweep.  Every accuracy is computed at the model's own output, never at a post-hoc calibrated threshold.  The confidence field is used only for the calibration analysis (Appendix~\ref{app:calibration}).

\paragraph{Denominators.} One rule covers every rate we report.  Macro-$F_1$, accuracy, MCC and both per-class recalls are computed over all \NTest\ comparisons, with an unanswered one counted as the wrong answer, in the table and in every figure alike. Scored any other way, a model could raise its rate by declining the rows it finds hard.  Abstention is rare, 44 calls across the whole API grid (0.20\%) returning no usable answer, and the note to Table~\ref{tab:main_results} gives the per-model spread.

\begin{table}[t]
\centering
\small
% AUTO-GENERATED by tools/target_dist_gen.py. Do not edit by hand.
% Phase composition, phased trials only; 938 no-phase comparisons excluded.
\begin{tabular}{lcccccc}
\toprule
Phase & Trials & $N$ (comp.) & Positive & Negative & Pos.\% & Majority baseline \\
\midrule
Phase 1 & 18 & 69 & 22 & 47 & 31.9\% & 0.681 \\
Phase 2 & 151 & 440 & 127 & 313 & 28.9\% & 0.711 \\
Phase 3 & 180 & 399 & 265 & 134 & 66.4\% & 0.664 \\
Phase 4 & 34 & 239 & 45 & 194 & 18.8\% & 0.812 \\
\midrule
\textbf{Overall} & \textbf{383} & \textbf{1{,}147} & \textbf{459} & \textbf{688} & \textbf{40.0\%} & \textbf{0.600} \\
\bottomrule
\end{tabular}

\vspace{0.3em}
\caption{\textbf{Test-set composition by trial phase.} Phased trials only, with \texttt{EARLY\_PHASE1} folded into Phase~1 and each seamless code assigned the later of its two stages, so the four rows cover all \NTest\ scored comparisons over all \NTrials\ scored trials.  A trial carries one phase, so the trial counts partition as the comparison counts do, and the ratio between the two columns is the multiplicity the trial-weighted analysis in Appendix~\ref{app:trial_weight} responds to.  The last column is the accuracy a constant answer achieves within each row, which is why accuracies are not comparable across rows (Figure~\ref{fig:phase_performance}).}
\label{tab:phases_combined}
\end{table}

\begin{table}[htbp]
\caption{\textbf{Test-set results.}  1{,}147 comparisons from 383 trials, results
  posted in calendar 2026, ranked by macro-$F_1$, with a 95\% CI from a
  trial-clustered bootstrap.  \emph{Rec.\,pos} and \emph{Rec.\,neg} are recall
  on comparisons that did and did not reach significance.  Their gap exceeds
  0.30 for three models and 0.25 for seven.  \emph{Seen} is the share of the
  test set already submitted to the registry by that model's cutoff date
  (cutoff dates in Table~\ref{tab:cutoffs}, shares in
  Figure~\ref{fig:cutoff_timeline}), \colorbox{leak}{tinted} where above zero
  (Section~\ref{sec:knowledge_cutoff}).  These retrospective, analysis-level scores reflect the stratum mixture (stratified constant accuracy \PropStrat; Section~\ref{sec:stratum_failure}) and post-results registry inputs; only the top three models, all with 2026 cutoff overlap, beat TF-IDF + LightGBM after Holm correction (Table~\ref{tab:paired_baseline}), and no LLM AUROC is computed.}
\label{tab:main_results}
\centering\footnotesize\setlength{\tabcolsep}{2.0pt}
\begin{tabular}{@{}lcccccccccc@{}}
\toprule
Model & $F_1$ & 95\% CI & Acc. & Bal.\,acc & MCC & $F_1$pos & $F_1$neg & Rec.\,pos & Rec.\,neg & Seen \\
\midrule
\multicolumn{11}{@{}l}{\textit{Frontier API models}} \\[2pt]
\rowcolor{leak}Claude Opus 5 & \textbf{0.844} & [0.807, 0.873] & \textbf{0.854} & \textbf{0.839} & \textbf{0.692} & 0.807 & 0.882 & 0.765 & 0.913 & \textbf{85\%} \\
\rowcolor{leak}Gemini 3.8 Flash & 0.829 & [0.792, 0.862] & 0.840 & 0.822 & 0.664 & 0.786 & 0.873 & 0.732 & 0.913 & \textbf{58\%} \\
\rowcolor{leak}Grok 4.6$\dagger$ & 0.824 & [0.784, 0.857] & 0.837 & 0.816 & 0.658 & 0.777 & 0.871 & 0.710 & 0.922 & \textbf{9\%} \\
GPT-5.5$\dagger$ & 0.815 & [0.768, 0.855] & 0.822 & 0.815 & 0.630 & 0.778 & 0.852 & 0.778 & 0.852 & -- \\
GPT-5.2 & 0.790 & [0.739, 0.829] & 0.810 & 0.780 & 0.602 & 0.725 & 0.855 & 0.627 & \textbf{0.932} & -- \\
\rowcolor{leak}Grok 4.5$\dagger$ & 0.785 & [0.737, 0.824] & 0.798 & 0.781 & 0.573 & 0.733 & 0.837 & 0.695 & 0.866 & \textbf{9\%} \\
GPT-5 & 0.775 & [0.725, 0.815] & 0.794 & 0.766 & 0.566 & 0.709 & 0.841 & 0.627 & 0.906 & -- \\
GPT-5 Mini & 0.775 & [0.724, 0.815] & 0.794 & 0.766 & 0.566 & 0.709 & 0.841 & 0.625 & 0.907 & -- \\
o3 & 0.769 & [0.725, 0.807] & 0.778 & 0.769 & 0.537 & 0.723 & 0.814 & 0.725 & 0.812 & -- \\
o4-mini$\dagger$ & 0.754 & [0.706, 0.792] & 0.773 & 0.747 & 0.519 & 0.684 & 0.823 & 0.612 & 0.881 & -- \\
\rowcolor{leak}Claude Sonnet 5$\dagger$ & 0.752 & [0.686, 0.815] & 0.757 & 0.760 & 0.511 & 0.719 & 0.786 & 0.778 & 0.743 & \textbf{9\%} \\
\rowcolor{leak}Claude Opus 4.8 & 0.747 & [0.658, 0.824] & 0.748 & 0.763 & 0.516 & 0.727 & 0.766 & \textbf{0.839} & 0.688 & \textbf{9\%} \\
Gemini 3.1 Pro & 0.743 & [0.645, 0.827] & 0.745 & 0.760 & 0.511 & 0.724 & 0.762 & \textbf{0.839} & 0.682 & -- \\
Kimi K2 Thinking$\dagger$ & 0.738 & [0.688, 0.780] & 0.749 & 0.738 & 0.476 & 0.685 & 0.791 & 0.682 & 0.794 & -- \\
\rowcolor{leak}Kimi K2.5$\dagger$ & 0.732 & [0.680, 0.779] & 0.745 & 0.729 & 0.464 & 0.670 & 0.793 & 0.647 & 0.811 & \textbf{8\%} \\
Claude Sonnet 4.6 & 0.729 & [0.671, 0.785] & 0.731 & 0.742 & 0.475 & 0.704 & 0.754 & 0.797 & 0.688 & -- \\
Claude Opus 4.6$\dagger$ & 0.719 & [0.651, 0.781] & 0.727 & 0.721 & 0.439 & 0.670 & 0.767 & 0.693 & 0.750 & -- \\
GPT-4.1 Mini$\dagger$ & 0.704 & [0.640, 0.750] & 0.708 & 0.714 & 0.419 & 0.671 & 0.738 & 0.743 & 0.685 & -- \\
DeepSeek V3.2 & 0.658 & [0.568, 0.741] & 0.658 & 0.688 & 0.377 & 0.661 & 0.655 & 0.834 & 0.541 & -- \\
\midrule
\multicolumn{11}{@{}l}{\textit{Fine-tuned locally, LoRA, matched budget}} \\[2pt]
LFM2.5-2.6B & 0.761 & [0.704, 0.806] & 0.770 & 0.762 & 0.522 & 0.716 & 0.807 & 0.723 & 0.801 & -- \\
Qwen3-4B & 0.759 & [0.713, 0.797] & 0.771 & 0.756 & 0.518 & 0.705 & 0.813 & 0.684 & 0.828 & -- \\
Qwen3-8B & 0.753 & [0.707, 0.795] & 0.766 & 0.750 & 0.508 & 0.697 & 0.810 & 0.671 & 0.830 & -- \\
Qwen3-1.7B & 0.741 & [0.692, 0.781] & 0.752 & 0.740 & 0.481 & 0.687 & 0.794 & 0.682 & 0.798 & -- \\
LFM2.5-1.2B & 0.712 & [0.657, 0.760] & 0.737 & 0.706 & 0.438 & 0.626 & 0.797 & 0.551 & 0.860 & -- \\
Qwen3-0.6B & 0.649 & [0.508, 0.762] & 0.652 & 0.660 & 0.314 & 0.617 & 0.682 & 0.699 & 0.621 & -- \\
\midrule
\multicolumn{11}{@{}l}{\textit{Classical baselines, same train split, same prompt text}} \\[2pt]
TF-IDF + logistic regression & 0.648 & [0.503, 0.762] & 0.653 & 0.655 & 0.304 & 0.605 & 0.691 & 0.664 & 0.645 & -- \\
TF-IDF + LightGBM & 0.750 & [0.692, 0.795] & 0.765 & 0.745 & 0.504 & 0.687 & 0.813 & 0.643 & 0.847 & -- \\
\midrule
\multicolumn{11}{@{}l}{\textit{Constant predictors}} \\[2pt]
``Significant'' always & 0.286 & --- & 0.400 & 0.500 & 0.000 & 0.572 & 0.000 & 1.000 & 0.000 & -- \\
``Not significant'' always & 0.375 & --- & 0.600 & 0.500 & 0.000 & 0.000 & 0.750 & 0.000 & 1.000 & -- \\
\bottomrule
\end{tabular}
\vspace{0.9em}

{\footnotesize
$\dagger$~9 of the 19 API models did not answer every comparison{,} ranging from 1{,}132 (Kimi K2.5) to 1{,}146; the other 10 answered all 1{,}147.
All rates are computed over all 1{,}147 scored comparisons, with an abstention scored as incorrect; the dagger marks models that abstained at least once.
}
\end{table}

\section{Results}
\label{sec:results}

All \NModels\ models (\NApi\ frontier APIs and \NSft\ fine-tuned checkpoints) are scored on the same \NTest\ held-out comparisons across \NTrials\ trials (Table~\ref{tab:main_results}).

\subsection{Label Strata and the Mixture Effect}
\label{sec:stratum_failure}

\begin{figure}[htbp]
\centering
\adjustbox{max width=\linewidth}{\input{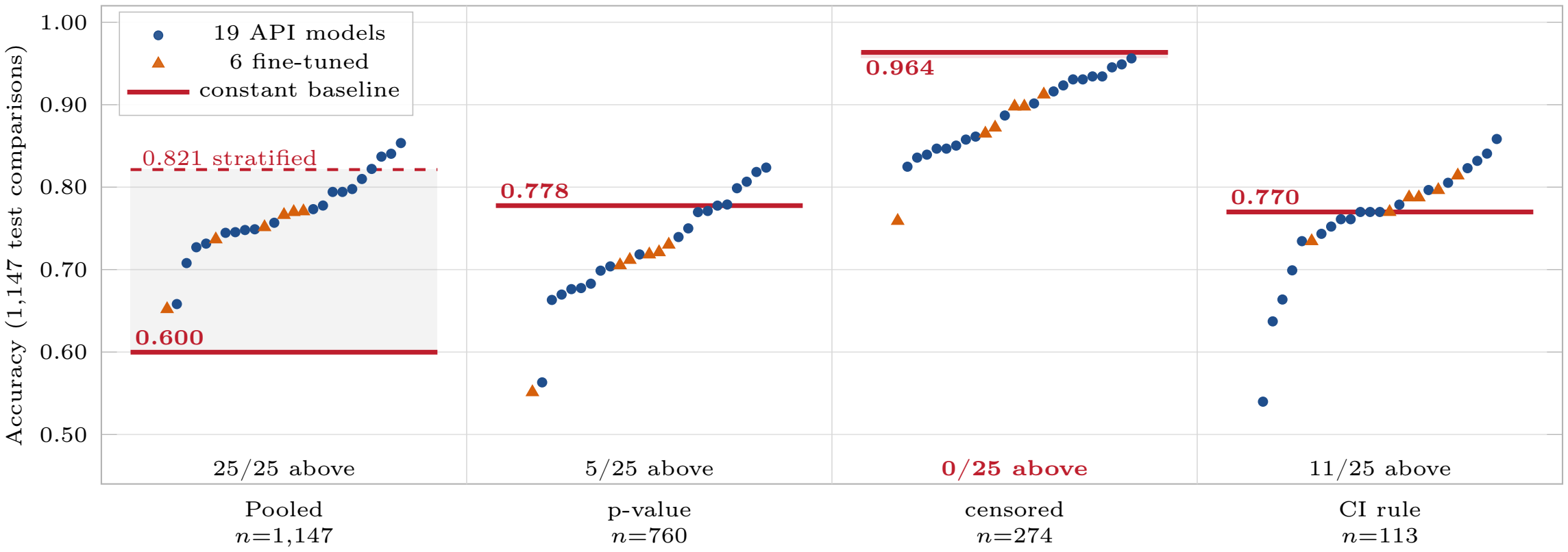}}
\caption{\textbf{Accuracy within each label stratum, and pooled.}  One point per model.  The red rule is the constant-predictor accuracy within that stratum, and the dashed rule in the Pooled panel is the stratified constant \PropStrat\ of Eq.~\ref{eq:mixture}, with the gray band spanning the two.  Each panel prints how many models clear its red rule.}
\label{fig:stratum_failure}
\end{figure}

Aggregate accuracy spans 0.658--0.854 across frontier models (Table~\ref{tab:main_results}), and that figure is a mixture.  The three label strata carry positive rates of \PropPiOne, \PropPiTwo\ and \PropPiThree, so a constant answer scores \PropAccOne, \PropAccTwo\ and \PropAccThree\ within them against \PropPool\ over their union, and Equation~\eqref{eq:mixture} gives the gap exactly (Figure~\ref{fig:stratum_failure}).  A benchmark assembled from the same registry with a different balance of reporting conventions would produce a different headline number for the same predictions.  We report per-stratum results throughout for that reason, and rank on the margin over the trained baselines of Section~\ref{sec:rankings}.

One stratum limits what any predictor can do in it.  Of the \BoundedN\ comparisons whose $p$-value is reported only as a bound, \BoundedLT\ are written ``less than'' and \BoundedGT\ ``greater than'', so the stratum is \BoundedPos\% positive.  Sponsors write a bound almost only when the result is unambiguous.  A model that located those \BoundedNeg\ negatives precisely would score above the constant here, and none of the \NModels\ does.  What the confusion matrices show instead is an unfavorable trade.  Only \BoundedNAllFound\ of the \NModels\ find every negative, and they pay for it on the other class: \BoundedSweeper\ answers ``not significant'' \BoundedSweeperNo\ times to do it, so \BoundedSweeperWrong\ of those answers are wrong.  \BoundedBest\ makes the trade most precisely and is right on \BoundedBestFound\ of \BoundedBestNo.

\subsection{Agreement with Trial-Level Benchmarks}
\label{sec:top_agreement}

Section~\ref{sec:formal} argued that a trial-level target is recoverable from comparison-level truth only through an aggregation operator $g$ that the registry does not supply. We roll our comparison labels up to one label per trial under three operators, requiring any, a majority, or all primary endpoints to be significant, and compare against the published labels of HINT/TOP \citep{fu2022hint} on the 2{,}901 trials both resources cover.  Moving from all to any changes our positive rate from 0.604 to 0.657 without touching a single underlying statistic.  No operator reaches near-identity with TOP.  The best agreement is \TopAgreement\ at $\kappa = \TopKappa$, so our label disagrees with TOP's on roughly one trial in six, and one-sidedly (Appendix~\ref{app:operators}).
\paragraph{What a trial-level label is made of.} Agreement with CTO \citep{gao2024automatically} is weaker still, 0.639 at $\kappa = 0.133$.  A single rule reproduces CTO's human-validated labels almost exactly, namely, predicting success if and only if \texttt{overall\_status} is \texttt{COMPLETED} (Table~\ref{tab:benchmark_comparison}).  The label joins two clauses, that the program ran to completion and that it was judged to have worked, and the first does almost all the separating.  TOP has the milder version of the same shape.  TrialBench is absent from the comparison because across its four binary tasks the feature tables name no trial.

\begin{table}[htbp]
\caption{\textbf{How much of each public label is already in the registry's status field.}  One probe applied to every label set, namely predict \emph{success iff} \texttt{overall\_status} \emph{is} \texttt{COMPLETED}, and read off how often that single rule is right.  \emph{Constant} is the majority-class rate it has to beat, and $\kappa$ corrects for that imbalance.  For CTO the reason is structural.  Of its 11{{,}}012 human-validated trials the 7{{,}}142 that are terminated, withdrawn or suspended carry a failure label without exception, so a curator judges only the completed third, where 91.6\% are successes.}
\label{tab:benchmark_comparison}
\centering\small
\begin{tabular}{@{}llrccc@{}}
\toprule
Label set & Unit & $n$ & Status rule & Constant & $\kappa$ \\
\midrule
CTO, human-validated \citep{gao2024automatically} & trial & 11{,}012 & 97.0 & 67.8 & 0.934 \\
HINT/TOP test split \citep{fu2022hint} & trial & 3{,}427 & 84.1 & 62.0 & 0.635 \\
\midrule
\textbf{This benchmark} (ours), rolled up & trial & 2{,}708 & \textbf{61.6} & 56.2 & \textbf{0.163} \\
\bottomrule
\end{tabular}
\end{table}

The same probe is much weaker on our labels.  On the trials where CTO's human labels and ours both exist, the status rule gains 5.4 points over a constant, against the 29.2 points it buys on CTO's.  This describes the labels, not the published models: we did not inspect their inputs and have no evidence that any of them reads \texttt{overall\_status}.  Whether a program was halted is knowable from the registry without any judgment about whether the treatment worked, so a model can score well against such a label without making one.  Neither label is wrong: a clinical curator asks whether the trial achieved its program objective (which includes early termination for futility or safety), whereas we ask whether a posted statistical analysis cleared $\alpha$.  The status probe is a caution against leaking post-hoc administrative fields into retrospective predictors.  A pipeline restricted to registration-time features, or a benchmark whose trials have not reported yet, does not carry this field at all.  Restricting a benchmark to trials that posted statistical analyses removes status correlation at the cost of survivorship bias, since trials halted early for futility rarely post \texttt{outcome\_analyses} (Section~\ref{sec:discussion}).

\paragraph{A label set built by agents rather than curators.} HINT/TOP and CTO
are both curated resources. TheVirtualBiotech \citep{virtualbiotech2026}
publishes a third, produced by a language-model pipeline reading the registry
and the literature, which is how a reader would most likely assemble such a
label today. It names \VbtRows\ trials and reaches a verdict on the primary endpoint for
\VbtBinaryTrials\ of them, marking \VbtUnknownRows\ \texttt{UNKNOWN} and
leaving the field empty on \VbtEmptyRows\ more, \VbtNoLabelPct\% in all.
Our pool shares \VbtTrialIntersect\ trials with it; dropping the
\VbtDroppedEmpty\ whose verdict field is empty and the
\VbtDroppedUnknownTrials\ that read \texttt{UNKNOWN} leaves
\VbtOverlapRows\ primary analyses over \VbtOverlapTrials\ trials,
\VbtShareOfAnalyses\% of our labelled analyses.

Taken row by row the two look far apart. Our label and their trial verdict
agree on \VbtAnalysisAgree\ of the overlapping analyses at $\kappa =
\VbtAnalysisKappa$, and they call \VbtTheirPos\ of those rows a success
against our \VbtOurPos. Most of that distance is the unit rather than the
statistics. Roll our labels up to one per trial under the any-significant
operator and agreement is \VbtTrialAgree\ at $\kappa = \VbtTrialKappa$
(Table~\ref{tab:vbt_agreement}). Broadcast that trial-level label back down to
every analysis in its trial and our rate becomes \VbtBroadcastPos\ against
their \VbtTheirPos: a gap of \VbtRawGap\ closes to \VbtBroadcastGap\ with no
statistic re-read. Their one verdict per trial behaves like a disjunction over
the analyses we label separately, which is what the operator $g$ of
Section~\ref{sec:formal} predicts, though matching two marginals does not
identify it and \VbtResidualTotal\ trials, \VbtResidualPct\%, still disagree
under that operator. Half the overlapping trials (\VbtMultiTrials) carry more
than one primary analysis and in \VbtMultiSplitPct\% of those our analyses
disagree with each other, so for those trials no single verdict can be right
about all of them, whichever way it falls.

\begin{table}[htbp]
\centering\small
\caption{\textbf{Our labels against TheVirtualBiotech's, under each roll-up
  operator.}  The comparison runs over the \VbtOverlapRows\ primary analyses
  from the \VbtOverlapTrials\ trials their pipeline gave a binary verdict.
  The first row compares their single trial verdict against each of our
  analyses separately, so a trial with four analyses contributes four rows.}
\label{tab:vbt_agreement}
\begin{tabular}{@{}lrccc@{}}
\toprule
Roll-up & $n$ & Agreement & $\kappa$ & Our positive rate \\
\midrule
one analysis, no roll-up & 17,619 & 0.729 & 0.448 & 0.519 \\
any significant & 6,531 & 0.883 & 0.747 & 0.624 \\
majority significant & 6,531 & 0.837 & 0.670 & 0.520 \\
all significant & 6,531 & 0.786 & 0.581 & 0.463 \\
\midrule
their positive rate, per analysis & --- & --- & --- & 0.727 \\
their positive rate, per trial & --- & --- & --- & 0.649 \\
\bottomrule
\end{tabular}

\end{table}

This is the closest any external set in this paper comes to ours, but the
reason is partly shared evidence rather than convergent judgment:
\VbtRegistryPct\% of the overlapping trials record their own source as the
registry, so their agent read much the same posted statistics our rule parses,
which is not true of TOP or CTO. What moves agreement within the overlap is
multiplicity, not provenance. On trials registering a single analysis $\kappa$
is \VbtOneAnalysisKappa; on trials registering four or more it is
\VbtFourPlusKappa. Splitting instead on whether their pipeline reported
reading the registry or the literature moves $\kappa$ by
\VbtSourceDelta, the literature-sourced trials the lower of the two, interval
$[\VbtSourceLo, \VbtSourceHi]$. Phase~3 agrees better than phase~2,
$\kappa$ \VbtPhaseThreeKappa\ against \VbtPhaseTwoKappa, a difference of
\VbtPhaseKappaDelta\ [\VbtPhaseKappaLo, \VbtPhaseKappaHi]
(Appendix~\ref{app:vbt}).

Three limits bound all of this. Their file gives a binary verdict for phase~2
and phase~3 only: the \VbtPhaseOneRows\ phase~1, \VbtPhaseFourRows\ phase~4
and \VbtPhaseHalfRows\ phase-0.5 records in it carry none, so this is a
statement about phase~2 and~3 trials with posted results and not about our
cohort. \VbtTrainTrials\ of the \VbtOverlapTrials\ overlapping trials fall in
our training split, and of the \NTrials\ trials in our scored test set
\VbtTestSeen\ appear in their file at all and \VbtTestUsable\ carry a verdict,
covering \VbtTestRows\ of the \NTest\ scored comparisons, so their labels
cannot rescore any model in Table~\ref{tab:main_results}. And agreement is not
accuracy: neither side is ground truth, they abstain on half their file, and
our own rule reads a met non-inferiority margin as a failure.

\subsection{Comparison with Trained Baselines}
\label{sec:rankings}

\begin{figure}[htbp]
\centering
\adjustbox{max width=\linewidth}{% figs/main/leaderboard.tex -- AUTO-GENERATED by leaderboard_gen.py
% 25 models, 2000 trial-clustered bootstrap resamples, seed 0.
% Reference line: strongest trained baseline, macro-F1 0.750.
% Widest interval: 0.254; narrowest: 0.066.
\begin{tikzpicture}
\begin{groupplot}[
  group style={group size=2 by 1, horizontal sep=0.55cm,
               y descriptions at=edge left},
  height=9.6cm, ytick=data, y dir=reverse,
  ymin=-0.7, ymax=24.7,
  ytick={0,1,2,3,4,5,6,7,8,9,10,11,12,13,14,15,16,17,18,19,20,21,22,23,24},
  yticklabels={{Claude Opus 5},{Gemini 3.8 Flash},{Grok 4.6},{GPT-5.5},{GPT-5.2},{Grok 4.5},{GPT-5},{GPT-5 Mini},{o3},{LFM2.5-2.6B},{Qwen3-4B},{o4-mini},{Qwen3-8B},{Claude Sonnet 5},{Claude Opus 4.8},{Gemini 3.1 Pro},{Qwen3-1.7B},{Kimi K2 Thinking},{Kimi K2.5},{Claude Sonnet 4.6},{Claude Opus 4.6},{LFM2.5-1.2B},{GPT-4.1 Mini},{DeepSeek V3.2},{Qwen3-0.6B}},
  yticklabel style={font=\scriptsize},
  xticklabel style={font=\scriptsize},
  xlabel style={font=\scriptsize},
  title style={font=\scriptsize\bfseries, yshift=-2pt},
  xmajorgrids, grid style={black!10},
  axis line style={black!45}, tick style={draw=none},
]
\nextgroupplot[title={macro-$F_1$ with 95\% CI}, width=0.60\linewidth,
               xmin=0.48, xmax=0.89, xtick={0.5,0.6,0.7,0.8},
               xlabel={macro-$F_1$}]
\draw[red!65!black, dashed, thin] (axis cs:0.7497,-0.7) -- (axis cs:0.7497,24.7);
\addplot[only marks, mark=*, mark size=1.5pt, color=blue!70!black, error bars/.cd, x dir=both, x explicit, error bar style={blue!70!black, thin}, error mark=|, error mark options={blue!70!black, mark size=1.2pt}] table[x=f1,y=idx,x error plus=ep,x error minus=em] {
f1 idx ep em
0.8445 0 0.0290 0.0372
0.8294 1 0.0325 0.0376
0.8243 2 0.0326 0.0407
0.8148 3 0.0401 0.0471
0.7901 4 0.0393 0.0512
0.7852 5 0.0383 0.0487
0.7751 6 0.0395 0.0499
0.7748 7 0.0407 0.0510
0.7687 8 0.0383 0.0442
0.7535 11 0.0382 0.0471
0.7523 13 0.0625 0.0662
0.7465 14 0.0770 0.0889
0.7432 15 0.0836 0.0979
0.7381 17 0.0423 0.0497
0.7315 18 0.0474 0.0516
0.7291 19 0.0562 0.0586
0.7187 20 0.0626 0.0675
0.7041 22 0.0454 0.0642
0.6582 23 0.0831 0.0904
};
\addplot[only marks, mark=square*, mark size=1.5pt, color=orange!85!black, error bars/.cd, x dir=both, x explicit, error bar style={orange!85!black, thin}, error mark=|, error mark options={orange!85!black, mark size=1.2pt}] table[x=f1,y=idx,x error plus=ep,x error minus=em] {
f1 idx ep em
0.7611 9 0.0447 0.0572
0.7587 10 0.0386 0.0458
0.7534 12 0.0416 0.0463
0.7405 16 0.0409 0.0481
0.7115 21 0.0488 0.0541
0.6491 24 0.1126 0.1413
};
\nextgroupplot[title={MCC}, width=0.34\linewidth,
               xmin=-0.05, xmax=0.74, xtick={0,0.2,0.4,0.6},
               xlabel={MCC}]
\draw[red!65!black, dashed, thin] (axis cs:0,-0.7) -- (axis cs:0,24.7);
\addplot[only marks, mark=*, mark size=1.5pt, color=blue!70!black] coordinates {
  (0.6922,0)
  (0.6645,1)
  (0.6576,2)
  (0.6295,3)
  (0.6024,4)
  (0.5735,5)
  (0.5657,6)
  (0.5659,7)
  (0.5374,8)
  (0.5193,11)
  (0.5112,13)
  (0.5162,14)
  (0.5107,15)
  (0.4762,17)
  (0.4643,18)
  (0.4752,19)
  (0.4386,20)
  (0.4191,22)
  (0.3767,23)
};
\addplot[only marks, mark=square*, mark size=1.5pt, color=orange!85!black] coordinates {
  (0.5224,9)
  (0.5183,10)
  (0.5082,12)
  (0.4811,16)
  (0.4384,21)
  (0.3136,24)
};
\end{groupplot}
\end{tikzpicture}}
\caption{\textbf{The rankings of Table~\ref{tab:main_results}, with their uncertainty.}  Macro-$F_1$ on the left with a 95\% trial-clustered bootstrap interval over 2{,}000 resamples, and MCC on the right in the same row order. Blue circles are API models and orange squares fine-tuned checkpoints.  The dashed rule is the stronger trained baseline on the left and chance on the right.}
\label{fig:leaderboard}
\end{figure}
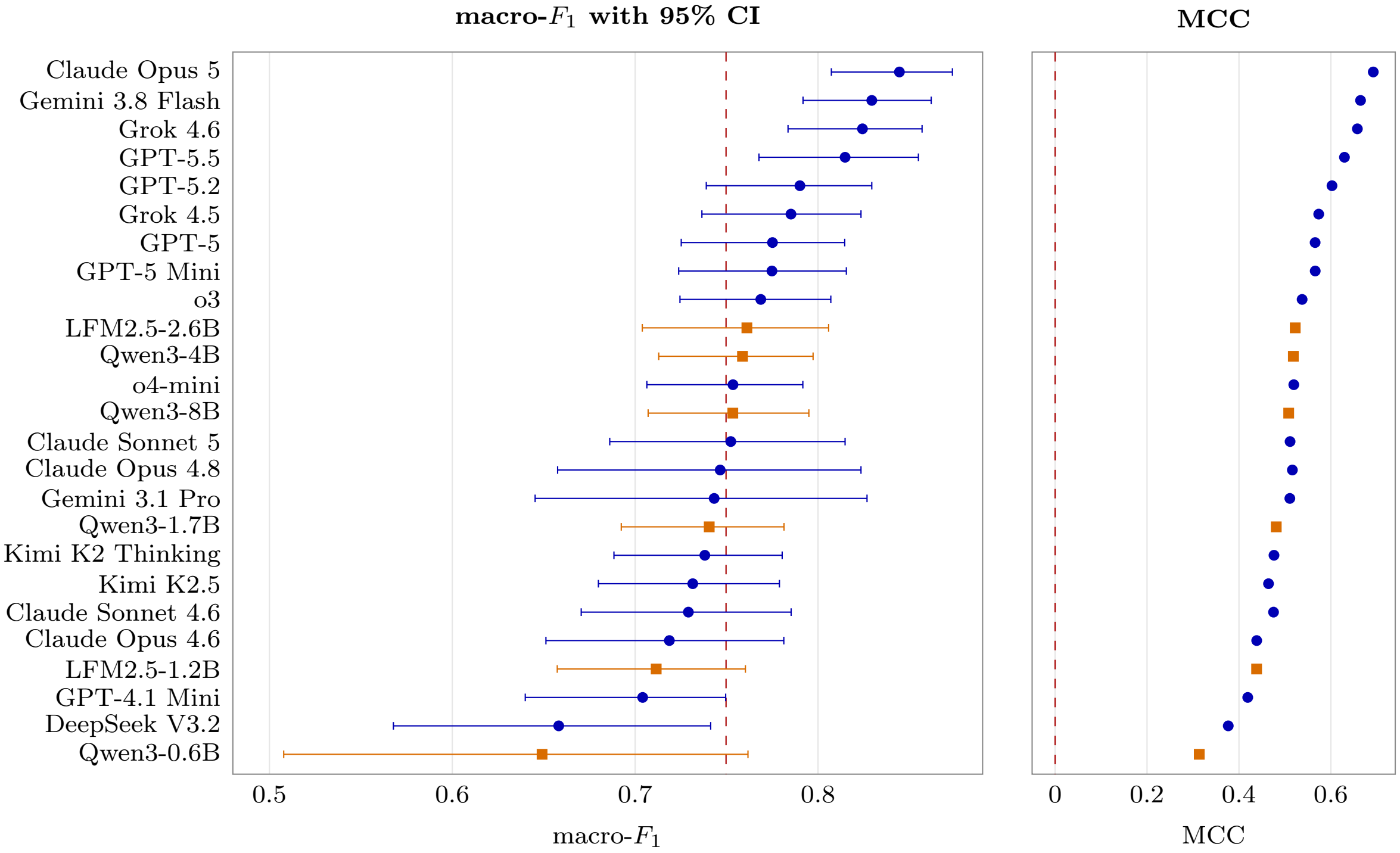

\paragraph{A trained baseline that reads the same prompt.} A constant answers without reading the trial at all, so we also compare against a model fitted on the prompts themselves.  Its features are word and character n-grams of the prompt string of Section~\ref{sec:prompt}, the string the API models are sent and the one the checkpoints were fine-tuned on, with no field that the models do not see.  We fit two such baselines on the same 60{,}737 labeled training comparisons. The decision threshold comes from the 3{,}012 validation comparisons and never from test, and both are scored on the same \NTest\ rows as every model above them.  TF-IDF into gradient boosting is the stronger of the two at macro-$F_1$ \BaselineFOne, at MCC 0.504 and ROC-AUC 0.803.

Only \NAboveBaseline\ of the \NModels\ evaluated models clear it on the point estimate, while \NBelowBaseline\ fall below, including \NSftBelowBaseline\ of the \NSft\ fine-tuned checkpoints and \NApiBelowBaseline\ of the \NApi\ frontier APIs.  The median of all \NModels\ models scores \MedianFOne\ against the baseline's \BaselineFOne, a margin of \MedianLead, and the median of the \NApi\ API models alone is \MedianApiFOne.  The leader is Claude~Opus~5 at \BestFOne\ (Figure~\ref{fig:leaderboard}).

A point estimate on either side of \BaselineFOne\ is not yet a difference.  The baseline carries sampling uncertainty of its own, and it is scored on the same trials as every model above it, so the two make correlated errors.  A paired interval settles it.  We resample trials and score the model and the baseline on the same resampled trials, then take the interval of the difference in macro-$F_1$ (Table~\ref{tab:paired_baseline}).  Pairing cancels the shared difficulty of the cohort, so the interval of the difference is much tighter than the gap between two marginal intervals suggests.

\NPairedWinWord\ of the \NModels\ models separate from the baseline by an interval excluding zero.  The leader, Claude~Opus~5, is ahead by \BestPairedDelta\ [\BestPairedLo, \BestPairedHi].  \NPairedLoseWord\ model is behind it by an interval excluding zero.  For the remaining 18 the question is open on this test set.

These are \NModels\ contrasts against one baseline, so the uncorrected count overstates what survives.  Under a Holm correction across the family, \NPairedWinHolmWord\ remain: Claude~Opus~5 ($\BestPairedDelta$, Holm $p = 0.013$), Gemini~3.8~Flash ($+0.080$, Holm $p = 0.013$), and Grok~4.6 ($+0.075$, Holm $p = 0.013$).  All three carry reported knowledge cutoffs extending into the 2026 test window (85\%, 58\%, and 9\% temporal overlap, respectively; Table~\ref{tab:main_results} and Section~\ref{sec:knowledge_cutoff}).  None of the 12 frontier API models whose cutoff, published or proxied by a release date, falls before 2026 separates from the TF-IDF + LightGBM baseline after Holm correction (the strongest pre-2026 model, GPT-5.5, has Holm $p = 0.588$; Table~\ref{tab:paired_baseline}).  Dropping \BiggestTrialId, the trial carrying \BiggestTrialShare\% of the cohort, raises the uncorrected count from \NPairedWin\ to \NPairedWinDrop, and every model that separated on the full cohort separates without that trial as well (Appendix~\ref{app:paired}).

Below the leader the ordering is not stable.  The rows are unevenly spread over trials, and rescoring without the largest one, or weighting every trial equally, moves models by up to \TrialWeightShiftDrop\ and \TrialWeightShiftEqual\ places respectively (Appendix~\ref{app:trial_weight}).  \Leader\ is first under all three weightings, and \NTiedWithLeaderWord\ of the other 24 models are not separated from it in an exploratory uncorrected pass.  The order in the middle of Table~\ref{tab:main_results} is not significant.  Headline levels move with trial multiplicity and with the cohort scored.  Weighting each of the \NTrials\ trials equally lowers macro-$F_1$ for \TrialWeightDown\ of the \NModels\ models, taking \Leader\ from \BestFOne\ to 0.814 (Table~\ref{tab:trial_weight}).  Scoring the \NUnphased\ unphased comparisons on their own puts \UnphasedLeader\ in front instead, at Spearman $\rho = \UnphasedSpearman$ against the phased order (Appendix~\ref{app:unphased}); pooling the two cohorts leaves \Leader\ in front at 0.787 (Table~\ref{tab:full_leaderboard}).

We report the margin over a trained baseline, not over a constant, because the distance from a constant is a property of the label mixture, which Equation~\eqref{eq:mixture} shows can be moved without touching a model.  The distance from a trained baseline is harder to move that way, though it is not a clean measure of ability either: it depends on the cohort, on the features the baseline is given and on how far it is tuned.

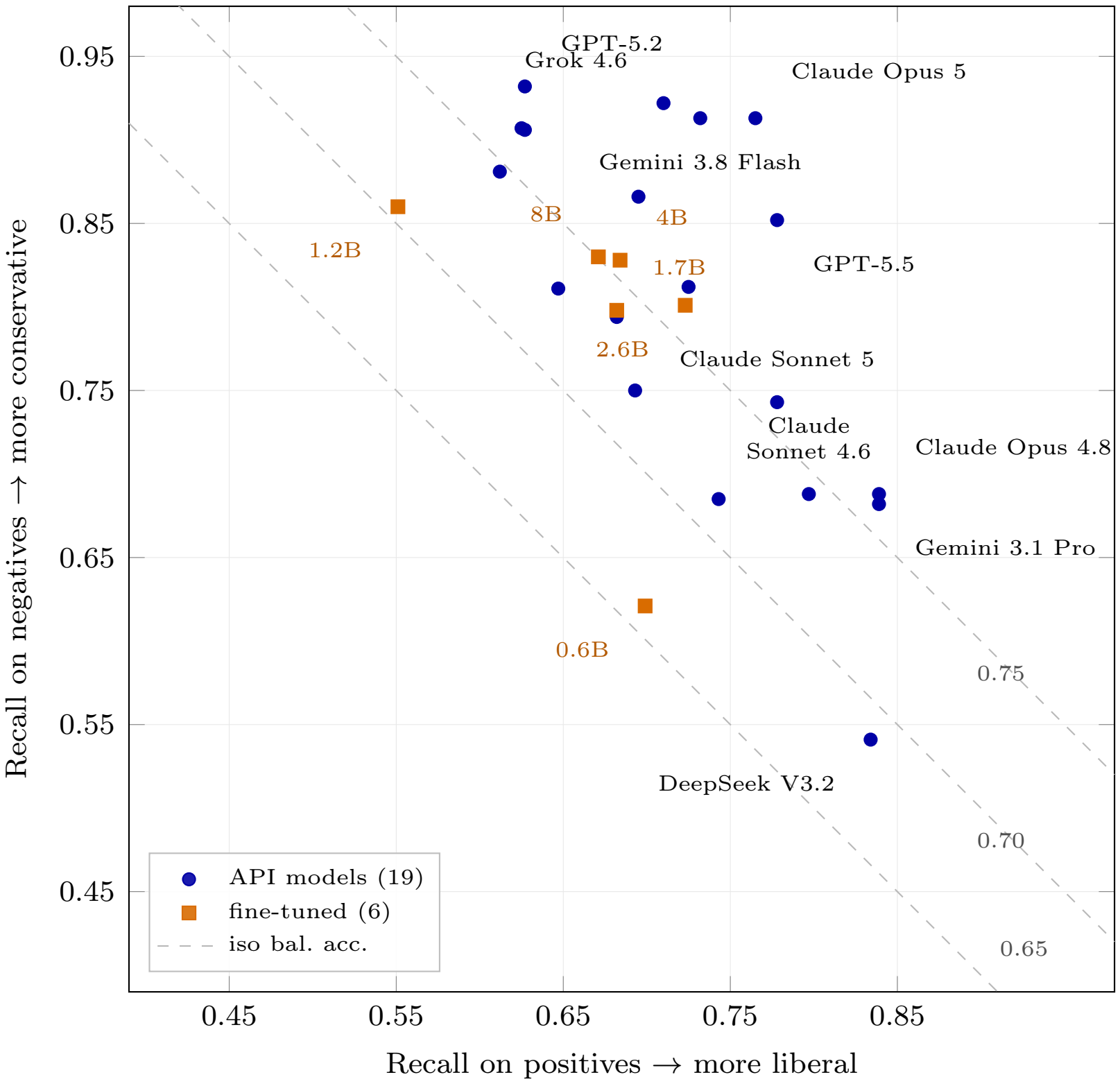
\begin{figure}[t]
\centering
% figs/main/recall_tradeoff.tex -- AUTO-GENERATED by recall_tradeoff_gen.py from
%   out/preds_cmp_test.parquet (19 frontier API models) and
%   out/preds_sft_on_cmptest.parquet (6 local fine-tuned checkpoints),
% both scored on the identical 1,147 test comparisons (positive rate 0.400).
% x = recall on positives, y = recall on negatives, abstentions scored wrong.
% Gray dashed lines are iso-balanced-accuracy: y = 2*b - x.
\begin{tikzpicture}
\begin{axis}[
    width=9.4cm, height=9.4cm,
    scale only axis=true,
    xlabel={Recall on positives $\rightarrow$ more liberal},
    ylabel={Recall on negatives $\rightarrow$ more conservative},
    xlabel style={font=\scriptsize}, ylabel style={font=\scriptsize},
    tick label style={font=\scriptsize},
    xmin=0.39, xmax=0.98, ymin=0.39, ymax=0.98,
    xtick={0.45,0.55,0.65,0.75,0.85},
    ytick={0.45,0.55,0.65,0.75,0.85,0.95},
    grid=major, grid style={gray!18, very thin},
    legend style={at={(0.02,0.02)}, anchor=south west, font=\tiny,
                  draw=gray!50, fill=white, fill opacity=0.9, text opacity=1,
                  row sep=-1pt, inner sep=2pt},
    legend cell align=left,
    clip mode=individual]

% --- iso-balanced-accuracy lines -------------------------------------------
\addplot[gray!55, dashed, thin, forget plot, domain=0.39:0.98, samples=2] {1.30-x};
\addplot[gray!55, dashed, thin, forget plot, domain=0.39:0.98, samples=2] {1.40-x};
\addplot[gray!55, dashed, thin, forget plot, domain=0.39:0.98, samples=2] {1.50-x};
\node[font=\tiny, gray!60!black, anchor=south west] at (axis cs:0.903,0.403) {0.65};
\node[font=\tiny, gray!60!black, anchor=south east] at (axis cs:0.935,0.468) {0.70};
\node[font=\tiny, gray!60!black, anchor=south east] at (axis cs:0.935,0.568) {0.75};

%% --- frontier API models ----------------------------------------------------
\addplot[only marks, mark=*, mark size=1.7pt, blue!65!black] coordinates {
  (0.693,0.750) (0.839,0.688) (0.765,0.913) (0.797,0.688)
  (0.778,0.743) (0.834,0.541) (0.839,0.682) (0.732,0.913)
  (0.743,0.685) (0.627,0.906) (0.625,0.907) (0.627,0.932)
  (0.778,0.852) (0.695,0.866) (0.710,0.922) (0.682,0.794)
  (0.647,0.811) (0.725,0.812) (0.612,0.881)};
\addlegendentry{API models (19)}

%% --- locally fine-tuned checkpoints -----------------------------------
\addplot[only marks, mark=square*, mark size=1.8pt, orange!85!black] coordinates {
  (0.699,0.621) (0.682,0.798) (0.684,0.828) (0.671,0.830) (0.551,0.860) (0.723,0.801)};
\addlegendentry{fine-tuned (6)}

\addlegendimage{gray!55, dashed, thin}
\addlegendentry{iso bal.\ acc.}

%% --- labels: API ------------------------------------------------------------
\node[font=\tiny, anchor=south west] at (axis cs:0.640,0.945) {GPT-5.2};
\node[font=\tiny, anchor=south east] at (axis cs:0.697,0.935) {Grok 4.6};
\node[font=\tiny, anchor=north] at (axis cs:0.732,0.900) {Gemini 3.8 Flash};
\node[font=\tiny, anchor=south west] at (axis cs:0.778,0.926) {Claude Opus 5};
\node[font=\tiny, anchor=north west] at (axis cs:0.791,0.839) {GPT-5.5};
\node[font=\tiny, anchor=south] at (axis cs:0.778,0.756) {Claude Sonnet 5};
\node[font=\tiny, anchor=south west] at (axis cs:0.852,0.701) {Claude Opus 4.8};
\node[font=\tiny, anchor=north west] at (axis cs:0.852,0.669) {Gemini 3.1 Pro};
\node[font=\tiny, anchor=south, align=center] at (axis cs:0.797,0.701) {Claude\\Sonnet 4.6};
\node[font=\tiny, anchor=north east] at (axis cs:0.821,0.528) {DeepSeek V3.2};

%% --- labels: fine-tuned ------------------------------------------------------
\node[font=\tiny, orange!70!black, anchor=north east] at (axis cs:0.686,0.608) {0.6B};
\node[font=\tiny, orange!70!black, anchor=north east] at (axis cs:0.710,0.788) {2.6B};
\node[font=\tiny, orange!70!black, anchor=south west] at (axis cs:0.695,0.811) {1.7B};
\node[font=\tiny, orange!70!black, anchor=north east] at (axis cs:0.538,0.847) {1.2B};
\node[font=\tiny, orange!70!black, anchor=south west] at (axis cs:0.697,0.841) {4B};
\node[font=\tiny, orange!70!black, anchor=south east] at (axis cs:0.658,0.843) {8B};

\end{axis}
\end{tikzpicture}
\caption{\textbf{Conservative and liberal models are two ends of one trade-off.} Recall on positives against recall on negatives for all \NModels\ models, scored as in Table~\ref{tab:main_results} with an abstention counted wrong. Gray dashed lines are contours of one balanced accuracy $b$, that is $y = 2b - x$, so models along one differ only in which error they make.}
\label{fig:recall_tradeoff}
\end{figure}

\paragraph{Accuracy is the wrong headline metric.} Table~\ref{tab:main_results} is ranked by macro-$F_1$ and reports per-class recall, because models separate by how often they answer \emph{yes}.  The conservative half of the field recovers most of the failures and little over half of the successes; the liberal half reverses that.  Figure~\ref{fig:recall_tradeoff} separates operating point from quality: where a model sits along one contour is a choice of which error to make, but the models do not all sit on one contour, and \Leader\ beats 15 of the other 24 on both recalls at once.  A contour is not an indifference curve for the metric we rank on, since at a positive rate of \TestPositive\ its conservative end scores higher in macro-$F_1$ than its liberal end, so contours order models only under equal error cost.  The \NSft\ fine-tuned checkpoints fall inside the same band, so operating point is not a property of scale or of being an API model.

Neither recall is a recommendation on its own, since either can be bought outright by answering one way.  Models have to be compared on the pair, which one accuracy number collapses.

The three aggregates agree closely here.  No model moves more than \MaxRankGapMcc\ places between macro-$F_1$ and MCC, and none moves more than \MaxRankGapAcc\ between macro-$F_1$ and accuracy. None of the three separates the field by much: 14 of the \NModels\ fall between 0.72 and 0.78 accuracy.  These models' errors are heavily shared, so what separation the aggregates find is decided on a minority of the test set (Appendix~\ref{app:agg_agreement}).

\subsection{Stratification by Trial Context}
\label{sec:context_strata}

The label-method strata of Section~\ref{sec:stratum_failure} give a mostly negative picture, and a uniformly negative one in bounded-$p$.  Stratifying instead by \emph{trial context}, meaning sponsor class, intervention type and drug class, appears to reverse that conclusion and to localize where model skill is real.  The strata do separate, and the ordering is near-identical for every model, the weakest included, so whatever the effect is it belongs to the stratum and not to any particular model.

Most of that separation tracks how lopsided each stratum already is.  Regress each of the \StrataCount\ context strata's mean margin on the height of its own baseline and the two correlate at $\StrataCorr$, with a largest residual of \StrataMaxRes\ in either direction, smaller than the width of a single model's bootstrap interval.  Models look strong exactly where the stratum's own constant answer is near a coin flip, and collapse onto the baseline where that constant is already close to right (Table~\ref{tab:strata_context}).  Part of that correlation is arithmetic.  The margin is accuracy minus the baseline, so the baseline enters it with a negative sign and a strong negative association is expected before any model is consulted.  The residuals show that almost nothing is left over once it is accounted for.  This subsection therefore measures headroom; it does not isolate any domain skill, and does not show that none is present.  Appendix~\ref{app:context_strata} gives the strata that clear its reporting floor, and Table~\ref{tab:failure_strata_full} every stratum tested.

Two facts bear on the design, not on the models. Behavioral and device trials are almost absent from the scored cohort, 17 and 7 comparisons, because the registry leaves them unphased; measured where they are, they carry 473 and 275 (Appendix~\ref{app:unphased}).  That is the reason the two populations are reported separately.  And sponsor class separates the field in both directions, since only three of the \NModels\ models clear the NIH stratum's own constant answer while all of them clear the industry stratum's (Table~\ref{tab:strata_context}).

\subsection{Which Successes the Field Misses}
\label{sec:failure_modes}

Call a comparison \emph{hard} when at least \HardThresh\ of the \NModels\ models miss it.  \NHard\ of the \NTest\ scored rows qualify, and they are \HardPositive\ positive against \TestPositive\ across the cohort; the \NUnanimous\ rows every model misses are \UnanimousPositive\ positive.  The errors the field shares are mostly missed successes, and on the \NUnanimous\ rows every model misses they are almost all of them.

Individual models differ.  The median model draws \MedianMissedShare\ of its errors from missed successes, the spread runs from \MinMissedShare\ to \MaxMissedShare, and \NFalseAlarmLean\ of the \NModels\ make more false alarms than they miss successes.

Macro-$F_1$ falls as a model answers \emph{yes} more often, at \SayYesCorr\ across the \NModels.  The four leading models answer \emph{yes} on 0.33 to 0.40 of comparisons against a base rate of \TestPositive; the weakest three answer on 0.49 to 0.61.  The benchmark penalizes over-prediction of success, and the prompt pushes the same way by instructing the model to lean toward failure when the record is thin (Section~\ref{sec:prompt}).  We ran no neutral variant, so this evaluation cannot say how much of the effect is the instruction.

\begin{table}[htbp]
\caption{\textbf{Shared false negatives by stratum.}  \emph{Missed} is a stratum's hard positive comparisons divided by all its positive comparisons, and \emph{Rest} is the same share over every other positive comparison in the cohort; a comparison is hard when at least 19 of the \NModels\ models miss it.  \emph{Trials} is how many trials the stratum's successes come from, which is the number of independent units the test has.  $p$ is a two-sided randomization p-value that reassigns whole trials, Holm-corrected across the \NStrataTested\ strata tested.  For the label-source strata that permutation is approximate, since the rung belongs to the analysis and not to the trial, and their $p$ is indicative.  The strata that do not survive, the exact-p restriction and the tier-standardized contrast are in Appendix~\ref{app:failures}.  A success is a registered statistical test clearing $\alpha = 0.05$ ($y = 1$), not clinical efficacy, regulatory approval or trial-level advancement (Section~\ref{sec:formal}).}
\label{tab:failure_modes}
\centering\small
\begin{tabular}{@{}llrrrrrr@{}}
\toprule
Stratifier & Stratum & $n$ & Succ. & Trials & Missed & Rest & Holm $p$ \\
\midrule
Control & Placebo comparator & 206 & 80 & 55 & \textbf{35\%} & 11\% & $0.002$ \\
Sponsor & OTHER & 321 & 87 & 37 & \textbf{34\%} & 10\% & $0.041$ \\
Label source & exact p & 760 & 169 & 103 & \textbf{33\%} & 4\% & $<0.001$ \\
Phase & Phase 2 & 412 & 124 & 61 & \textbf{31\%} & 9\% & $0.008$ \\
Sponsor & Industry & 641 & 352 & 169 & \textbf{10\%} & 32\% & $0.028$ \\
Phase & Phase 3 & 356 & 255 & 115 & \textbf{5\%} & 26\% & $<0.001$ \\
Label source & bounded p & 274 & 264 & 121 & \textbf{3\%} & 31\% & $<0.001$ \\
\bottomrule
\end{tabular}
\end{table}

\paragraph{Where the missed successes are.} A raw hard rate per stratum would largely recover that stratum's positive rate, which is the composition error of Section~\ref{sec:stratum_failure} one level down.  Table~\ref{tab:failure_modes} conditions on the label and reports the share of each stratum's \emph{successes} that the field misses, \BaseMiss\% across the cohort.  Comparisons within a trial are not independent, so the $p$-values come from a randomization test over whole trials, and the table carries the trials behind each stratum's successes because that is the number of independent units the test has.

\NStrataSig\ of \NStrataTested\ strata depart from the rest of the cohort under a Holm correction.  \NStrataSigTier\ of them are the label rung itself, and they carry the largest effects in the table.  Successes labeled from an exact p-value are missed at \ExactMiss\%, against \BoundedMiss\% for those labeled from a bound.  Bounded successes are \BoundedShareOfPos\% of all successes in the cohort. Shared false-negative rates therefore differ sharply by label provenance. Reporting conventions and other differences between these groups of comparisons may contribute; this analysis does not separate their effects.

\TopSigStratum\ is the strongest contrast that is not the label rung.  The field misses \TopSigStratumMiss\% of its \TopSigStratumN\ successes, drawn from \TopSigStratumTrials\ trials, against \TopSigStratumRest\% elsewhere, and it is the only stratum of \NStrataTestedAdj\ to survive once the contrast is standardized on the label rung.  Restricted to exact-p successes it reaches $p = \TopSigStratumExactHolm$ after correction, so it does not survive every cut.  \WorstStratum\ is the steepest descriptive contrast in the cohort, \WorstStratumMiss\% of \WorstStratumN\ successes from \WorstStratumTrials\ trials against \WorstStratumRest\% elsewhere, and does not survive the correction ($p = \WorstStratumHolm$).  We report it as an observation in this cohort.  Several stratum contrasts weaken once label provenance is accounted for, and Appendix~\ref{app:failures} gives the test, both restrictions and the strata that do not survive.

Some of the hard set cannot be answered from the input at all.  The prompt names the trial, the endpoint and the arms, but not which of several registered analyses of that pair is being asked about, so \NConflicted\ of the \NTest\ scored rows share a prompt with a row carrying the opposite label (Appendix~\ref{app:training_details}).  \NHardConflicted\ of the \NHard\ hard comparisons sit in such a group, and \NUnanimousConflicted\ of the \NUnanimous\ every model misses.  Conflicting labels on one input impose an error floor: no predictor reading this prompt can be right on every member of the group.

\paragraph{What the models say.} Table~\ref{tab:failure_reasons} categorizes the \NExplanations\ explanations the \NLeadersRead\ leading models gave on hard comparisons they missed, beside the \NCorrectCalls\ explanations the same models gave on true negatives.

In \TopReasonShare\% of the errors the model cites prior evidence against the agent or its class, and in \SecondReasonShare\% it argues from the enrollment figure that the trial was too small.  The same arguments appear in \TopReasonCorrectShare\% and \SecondReasonCorrectShare\% of the true negatives. No category's gap has an interval excluding zero under a trial-clustered bootstrap.  These categories describe how the models write a negative prediction; they do not identify what separates the errors.  The one category leaning the other way, \InverseReason, appears in \InverseReasonShare\% of errors against \InverseReasonCorrectShare\%, and its interval also covers zero.

The two sets differ in difficulty.  Every error row is hard by construction and \NCorrectCallsHard\ of the true negatives are, so the comparison bounds how far these categories can be read as a mechanism.  A sharper test needs explanations on hard rows the models answered correctly, and there are too few.

\begin{table}[htbp]
\caption{\textbf{Stated arguments, on the errors and on the correct calls.}  Keyword categories over the explanations the leading three API models gave on hard comparisons they called failures (186 explanations, 68 comparisons) and on the failures they called correctly (1{,}890 explanations, 668 comparisons).  First matching rule wins.  The difference carries a 95\% interval from a trial-clustered bootstrap.  The two sets differ in difficulty: 17 of the correct calls are on hard comparisons.  Appendix~\ref{app:failures} gives the rules and the models.}
\label{tab:failure_reasons}
\centering\footnotesize\setlength{\tabcolsep}{4pt}
\begin{tabular}{@{}lrrrr@{}}
\toprule
Argument the model gives & Explanations & Share & Share among correct & Difference \\
 &  &  & failure calls & (95\% CI) \\
\midrule
Prior evidence against this agent or class & 61 & 33\% & 26\% & $+$7.2 [$-$5.3, $+$19.1] \\
Trial too small for the effect & 48 & 26\% & 22\% & $+$4.1 [$-$5.9, $+$13.7] \\
Endpoint hard to move & 6 & 3\% & 3\% & $+$0.5 [$-$3.4, $+$7.4] \\
Dose or regimen too low & 3 & 2\% & 1\% & $+$0.6 [$-$1.2, $+$2.9] \\
Design or population issue & 12 & 6\% & 21\% & $-$14.1 [$-$28.3, $+$1.4] \\
Other & 56 & 30\% & 28\% & $+$1.7 [$-$10.2, $+$14.3] \\
\bottomrule
\end{tabular}
\end{table}

\UncategorisedShare\% of the error explanations match no rule, against \UncategorisedCorrectShare\% of the true negatives.  The released \texttt{23\_failure\_reasons.csv} carries both sets with their categories and the rules each explanation matched.

\begin{table}[htbp]
\caption{\textbf{Two comparisons every model missed.}  Drawn from the \NUnanimous\ comparisons all \NModels\ models answered wrongly, each the lowest posted p-value of its kind: the first shares its prompt with analyses carrying the opposite label, the second does not.  Quotations are verbatim prefixes of Claude Opus 5, with \mbox{[\dots]} where they continue.}
\label{tab:error_cases}
\centering\footnotesize\setlength{\tabcolsep}{4pt}
\begin{tabular}{@{}lp{0.78\linewidth}@{}}
\toprule
Trial & \texttt{NCT04857983}, Phase 3. \emph{Memantine Augmentation of Targeted Cognitive Training in Schizophrenia} \\
Endpoint & MATRICS Consensus Cognitive Battery Global Composite T-score (MCCB-C) \\
Arms & TCT + PBO vs TCT + MEM \\
Label & p=0.001; stratum $S_{1}$ (exact p-value), so $y=1$. The prompt is shared with 2 further registered analyses of the same endpoint and the same arms, posting p=0.323, p=0.885, so the input does not decide between them. \\
Answers & All \NModels\ answered failure, median self-reported confidence 0.65 across the \NApi\ API models. \\
\multicolumn{2}{@{}p{0.97\linewidth}@{}}{\emph{Claude Opus 5 (confidence 0.72):} ``Single-site, modest-sample augmentation trial using MCCB global composite, a notoriously insensitive endpoint over 16 weeks. Prior memantine trials in schizophrenia cognition have largely failed; supportive evidence is limited to biomarker/auditory-learning measures rather than global neurocognition.~[\dots]''} \\
\midrule
Trial & \texttt{NCT06381076}, Phase 3. \emph{High-protein Oral Supplement With Liposomal Curcumin in Adults Undergoing Hemodialysis.} \\
Endpoint & High-sensitivity C-reactive Protein \\
Arms & Intervention vs Control \\
Label & p=0.004; stratum $S_{1}$ (exact p-value), so $y=1$. No other registered analysis shares this prompt. \\
Answers & All \NModels\ answered failure, median self-reported confidence 0.78 across the \NApi\ API models. \\
\multicolumn{2}{@{}p{0.97\linewidth}@{}}{\emph{Claude Opus 5 (confidence 0.85):} ``N=15 total is grossly underpowered for hs-CRP, a highly variable marker in hemodialysis. Curcumin's anti-inflammatory signal is modest with poor bioavailability; even liposomal forms show inconsistent CRP effects.~[\dots]''} \\
\bottomrule
\end{tabular}
\end{table}

Table~\ref{tab:error_cases} shows one comparison of each kind.  In the first, the trial registered three analyses of one endpoint on one arm pair, posting \ErrCaseOneStat\ for one and the two statistics beside it for the others.  All three carry the same prompt, so a model answering \emph{failure} is right twice and wrong once.  In the second, a \ErrCaseTwoPhase\ trial posted \ErrCaseTwoStat\ on a single registered analysis and every model called it a failure, the leader at confidence \ErrCaseTwoLeadConf, arguing from enrollment against a result that contradicts the argument.

Appendix~\ref{app:failures} gives the per-model error split.

\subsection{Knowledge Cutoffs and Exposure}
\label{sec:knowledge_cutoff}

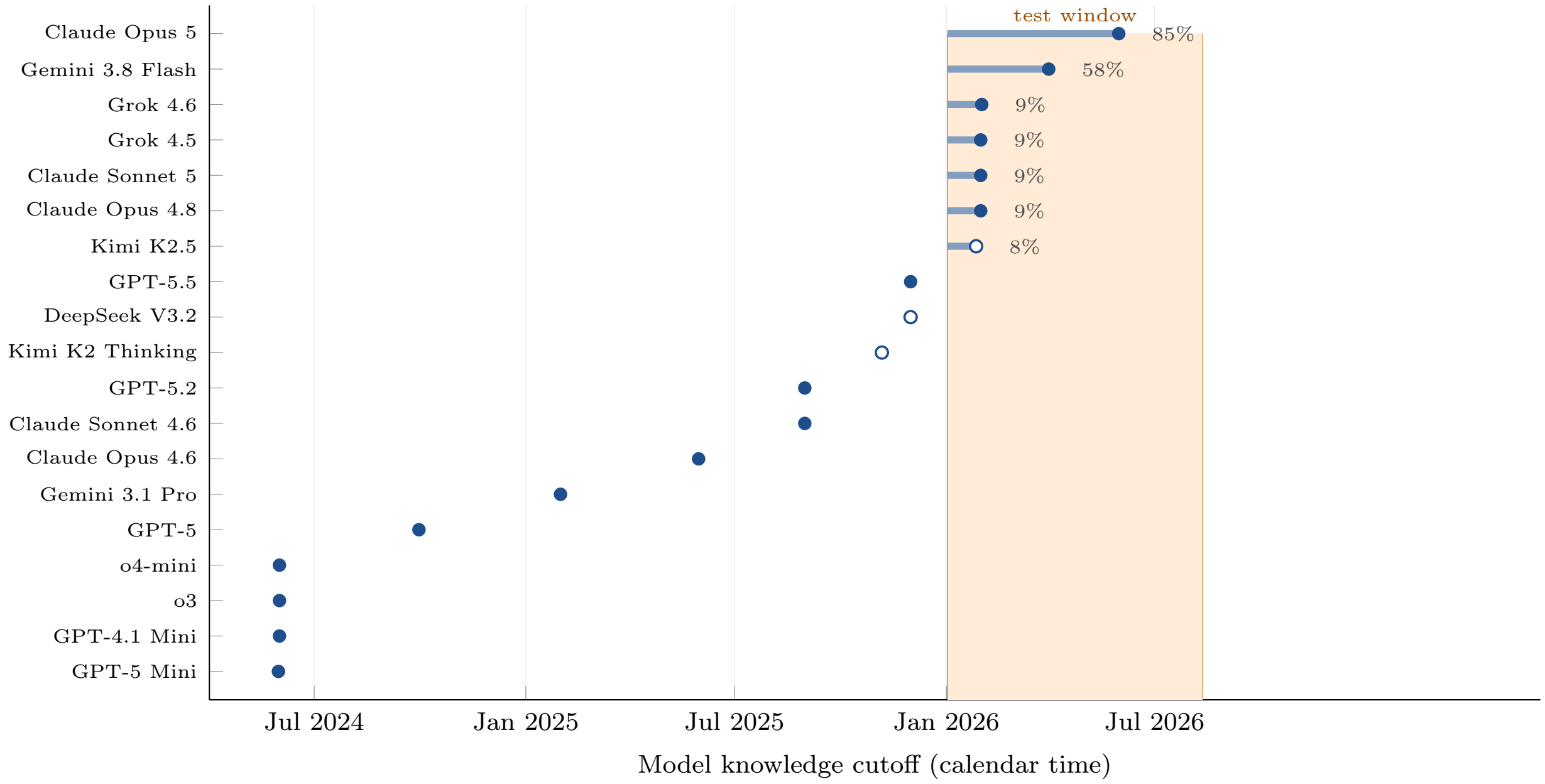
\begin{figure}[htbp]
\centering
\adjustbox{max width=\linewidth}{% cutoff_timeline.tex -- AUTO-GENERATED by cutoff_timeline_gen.py
% Sources: out/model_knowledge_cutoffs.json, out/cmp_test.parquet.
% Test window: 2026-01-02 to 2026-08-12 (1147 scored comparisons).
% 3 of 19 models carry a release-date proxy rather than a published cutoff.
%   gpt-5-mini         2024-05-31  sees   0.0% of the window
%   gpt-4.1-mini       2024-06-01  sees   0.0% of the window
%   o3                 2024-06-01  sees   0.0% of the window
%   o4-mini            2024-06-01  sees   0.0% of the window
%   gpt-5              2024-09-30  sees   0.0% of the window
%   gemini-3.1-pro     2025-01-31  sees   0.0% of the window
%   claude-opus-4-6    2025-05-31  sees   0.0% of the window
%   claude-sonnet-4-6  2025-08-31  sees   0.0% of the window
%   gpt-5.2            2025-08-31  sees   0.0% of the window
%   kimi-k2-thinking   2025-11-06  sees   0.0% of the window   (proxy)
%   deepseek-v3.2      2025-12-01  sees   0.0% of the window   (proxy)
%   gpt-5.5            2025-12-01  sees   0.0% of the window
%   kimi-k2.5          2026-01-27  sees   7.6% of the window   (proxy)
%   claude-opus-4-8    2026-01-31  sees   8.5% of the window
%   claude-sonnet-5    2026-01-31  sees   8.5% of the window
%   grok-4.5           2026-01-31  sees   8.5% of the window
%   grok-4.6           2026-02-01  sees   8.5% of the window
%   gemini-3.8-flash   2026-03-31  sees  57.9% of the window
%   claude-opus-5      2026-05-31  sees  85.4% of the window
\definecolor{apiblue}{RGB}{31,78,140}
\begin{tikzpicture}
\begin{axis}[
    width=0.98\columnwidth, height=9.2cm,
    xlabel={Model knowledge cutoff (calendar time)},
    xlabel style={font=\scriptsize},
    tick label style={font=\scriptsize},
    xmin=2.99, xmax=40.97,
    ymin=-0.8, ymax=18.8,
    xtick={5.98,12.02,17.97,24.02,29.96},
    xticklabels={Jul 2024,Jan 2025,Jul 2025,Jan 2026,Jul 2026},
    ytick={0,1,2,3,4,5,6,7,8,9,10,11,12,13,14,15,16,17,18},
    yticklabels={GPT-5 Mini,GPT-4.1 Mini,o3,o4-mini,GPT-5,Gemini 3.1 Pro,Claude Opus 4.6,Claude Sonnet 4.6,GPT-5.2,Kimi K2 Thinking,DeepSeek V3.2,GPT-5.5,Kimi K2.5,Claude Opus 4.8,Claude Sonnet 5,Grok 4.5,Grok 4.6,Gemini 3.8 Flash,Claude Opus 5},
    y tick label style={font=\tiny, anchor=east},
    axis x line*=bottom, axis y line*=left,
    xmajorgrids, grid style={gray!20, very thin}]

% the test window: results submitted to the registry during 2026
\fill[orange!16] (axis cs:24.05,-0.8) rectangle (axis cs:31.34,18);
\draw[orange!70!black, very thin] (axis cs:24.05,-0.8) -- (axis cs:24.05,18);
\draw[orange!70!black, very thin] (axis cs:31.34,-0.8) -- (axis cs:31.34,18);
\node[font=\tiny, orange!60!black, anchor=south] at (axis cs:27.70,18) {test window};

\addplot[only marks, mark=*, mark size=1.9pt, draw=apiblue, fill=apiblue, forget plot] coordinates {(4.96,0)};
\addplot[only marks, mark=*, mark size=1.9pt, draw=apiblue, fill=apiblue, forget plot] coordinates {(4.99,1)};
\addplot[only marks, mark=*, mark size=1.9pt, draw=apiblue, fill=apiblue, forget plot] coordinates {(4.99,2)};
\addplot[only marks, mark=*, mark size=1.9pt, draw=apiblue, fill=apiblue, forget plot] coordinates {(4.99,3)};
\addplot[only marks, mark=*, mark size=1.9pt, draw=apiblue, fill=apiblue, forget plot] coordinates {(8.97,4)};
\addplot[only marks, mark=*, mark size=1.9pt, draw=apiblue, fill=apiblue, forget plot] coordinates {(13.01,5)};
\addplot[only marks, mark=*, mark size=1.9pt, draw=apiblue, fill=apiblue, forget plot] coordinates {(16.95,6)};
\addplot[only marks, mark=*, mark size=1.9pt, draw=apiblue, fill=apiblue, forget plot] coordinates {(19.98,7)};
\addplot[only marks, mark=*, mark size=1.9pt, draw=apiblue, fill=apiblue, forget plot] coordinates {(19.98,8)};
\addplot[only marks, mark=*, mark size=1.9pt, draw=apiblue, fill=white, line width=0.7pt, forget plot] coordinates {(22.18,9)};
\addplot[only marks, mark=*, mark size=1.9pt, draw=apiblue, fill=white, line width=0.7pt, forget plot] coordinates {(23.00,10)};
\addplot[only marks, mark=*, mark size=1.9pt, draw=apiblue, fill=apiblue, forget plot] coordinates {(23.00,11)};
\draw[apiblue!55, line width=2.2pt] (axis cs:24.05,12) -- (axis cs:24.87,12);
\addplot[only marks, mark=*, mark size=1.9pt, draw=apiblue, fill=white, line width=0.7pt, forget plot] coordinates {(24.87,12)};
\node[font=\tiny, anchor=west, gray!60!black] at (axis cs:25.47,12) {8\%};
\draw[apiblue!55, line width=2.2pt] (axis cs:24.05,13) -- (axis cs:25.00,13);
\addplot[only marks, mark=*, mark size=1.9pt, draw=apiblue, fill=apiblue, forget plot] coordinates {(25.00,13)};
\node[font=\tiny, anchor=west, gray!60!black] at (axis cs:25.60,13) {9\%};
\draw[apiblue!55, line width=2.2pt] (axis cs:24.05,14) -- (axis cs:25.00,14);
\addplot[only marks, mark=*, mark size=1.9pt, draw=apiblue, fill=apiblue, forget plot] coordinates {(25.00,14)};
\node[font=\tiny, anchor=west, gray!60!black] at (axis cs:25.60,14) {9\%};
\draw[apiblue!55, line width=2.2pt] (axis cs:24.05,15) -- (axis cs:25.00,15);
\addplot[only marks, mark=*, mark size=1.9pt, draw=apiblue, fill=apiblue, forget plot] coordinates {(25.00,15)};
\node[font=\tiny, anchor=west, gray!60!black] at (axis cs:25.60,15) {9\%};
\draw[apiblue!55, line width=2.2pt] (axis cs:24.05,16) -- (axis cs:25.03,16);
\addplot[only marks, mark=*, mark size=1.9pt, draw=apiblue, fill=apiblue, forget plot] coordinates {(25.03,16)};
\node[font=\tiny, anchor=west, gray!60!black] at (axis cs:25.63,16) {9\%};
\draw[apiblue!55, line width=2.2pt] (axis cs:24.05,17) -- (axis cs:26.94,17);
\addplot[only marks, mark=*, mark size=1.9pt, draw=apiblue, fill=apiblue, forget plot] coordinates {(26.94,17)};
\node[font=\tiny, anchor=west, gray!60!black] at (axis cs:27.54,17) {58\%};
\draw[apiblue!55, line width=2.2pt] (axis cs:24.05,18) -- (axis cs:28.94,18);
\addplot[only marks, mark=*, mark size=1.9pt, draw=apiblue, fill=apiblue, forget plot] coordinates {(28.94,18)};
\node[font=\tiny, anchor=west, gray!60!black] at (axis cs:29.54,18) {85\%};
\end{axis}
\end{tikzpicture}}
\caption{\textbf{Which models could have read the answer.}  One row per API model, ordered by cutoff.  The shaded band is the 2026 test window.  A filled marker is a published cutoff, a hollow one the release date we use where none is published, an upper bound on it.  The bar and the percentage give the share of the test set submitted by then.}
\label{fig:cutoff_timeline}
\end{figure}

Figure~\ref{fig:cutoff_timeline} puts every model on a calendar against the test window.  Exposure here means the share of the scored test set already submitted to the registry by a model's cutoff date, which is a date proxy and not an observation of what any model read.  Twelve of the \NApi\ API models carry a cutoff before the window opens, so their proxy is zero.  For the other seven it is positive, and the two largest are Gemini~3.8~Flash at 57.9\% and Claude~Opus~5 at 85.4\%, which are the two highest-scoring models in Table~\ref{tab:main_results}.  One of the seven exposed models carries a release date in place of a published cutoff, drawn hollow in the figure, so that row overstates its exposure. Across the \NApi, exposure and macro-$F_1$ correlate at Spearman $0.498$ ($p = 0.030$), confounded in the obvious way: a later cutoff means a newer model, and a leaderboard cannot separate the two.

Reading the gap off the ranking would therefore measure recency.  We difference twice instead, contrasting each exposed model before and after its own cutoff against the models whose cutoff precedes the window, for whom the same calendar split is composition alone.  The late window is mechanically easier for everyone, since it carries \CensShareLate\% bounded-$p$ comparisons against \CensShareEarly\% earlier and that stratum is \BoundedPos\% positive, which is what the second difference removes.  The result is $\DiDValue$ with a 95\% interval of $[\DiDCILo, \DiDCIHi]$.  The diagnostic finds no exposure-associated advantage under this specification, which is not the same as establishing that none exists: \DiDExposedN{} exposed models cannot separate a small effect from none, and the interval admits one of up to \DiDCIHi.

Two of three structural probes agree with that null (Appendix~\ref{app:temporal}).  A model reading toplines should gain most on trials registering a single primary analysis, where our label and the trial's public headline agree; it does not, once the height of each bucket's own baseline is taken out.  Splitting the cohort on the wait between a trial starting and its results posting moves the margin by \AgeDelta, on an interval containing zero.  The third, a split by quarter, is the one that does not agree on its face: most models score higher later in the window, and that rise is composition rather than improvement.  No date in our data records when a result first became public, so none of this bounds that route.  Because our difference-in-differences uses ClinicalTrials.gov results-submission dates and treats as the baseline the \DiDPlaceboN\ unexposed models that carry a published cutoff, two of the twelve resting on a release-date proxy instead, any topline disclosed via press release, conference abstract, or journal article prior to 2026 can be absorbed by both exposed and pre-2026 control models, attenuating the contrast toward zero.  Pooled over the 16 models with published cutoffs, accuracy is flat ($\approx 0.78$) across trials registered before each model's cutoff and dips to 0.66 on those registered 0--12 months after it, which would be consistent with multi-year in-flight exposure (a median of \AgeLagMedian\ years from trial start to posting).  That bin's interval (0.55--0.81) overlaps the pre-cutoff level and its composition differs, so we do not read the dip as an effect (Appendix~\ref{app:temporal}, Figure~\ref{fig:knowledge_cutoff}).

\subsection{Fine-Tuned Models}
\label{sec:sft_results}

We fine-tune \NSft\ checkpoints across two families under the matched conditions of Section~\ref{sec:sft}, Qwen3-Base at four sizes and LFM2.5 at two, scored on the same \NTest\ comparisons and the same prompt string as the API models (Section~\ref{sec:prompt}).  The difference between the two groups is supervision: a checkpoint has been trained on 60{,}737 labeled comparisons drawn from this registry, and an API model has had no benchmark-specific supervised training.

The \NSft\ span macro-$F_1$ \SftFOneLo\ to \SftFOneHi, a wider range than the one covering the top fourteen API models of Table~\ref{tab:main_results}. \NSftAboveBaselineCap\ are above the stronger classical baseline on the point estimate and \NSftBelowBaseline\ below it.

\paragraph{Scale is mostly unresolved here.} Holding architecture, data, recipe and seed fixed and varying only parameter count, \NSizeSeparated\ of the \NSizePairs\ paired differences within Qwen3 exclude zero: \SizeSeparatedFrom\ against \SizeSmallest\ (Table~\ref{tab:size_comparison} in Appendix~\ref{app:size}).  The other four contrasts are unresolved in both directions, including \SizeSmallest\ against 1.7\,B, and the largest checkpoint is not the best.  These are nominal intervals from one run at one seed, uncorrected across the family.

Operating point moves across the ladder.  Say-yes runs from \SizeSayYesLo\ to \SizeSayYesHi\ against a base rate of \TestPositive, and the checkpoint answering \emph{yes} on half of comparisons scores worst, as in Section~\ref{sec:rankings}.  These numbers are consistent with the checkpoints differing mainly in where the decision threshold settles, and this evaluation does not test that.  Appendix~\ref{app:training_details} records the scoring conditions for all \NSft.

\subsection{Confidence Calibration}
\label{sec:calibration}

All \NApi\ frontier API models emit a verbalized self-assessed confidence alongside their binary label, but these values are poorly calibrated (Appendix~\ref{app:calibration}, Figure~\ref{fig:calibration}).  Sixteen of the \NApi\ models are systematically underconfident relative to empirical accuracy (by up to $-0.296$ for o4-mini), while expected calibration error (ECE) spans 0.077 (Gemini~3.8~Flash) to 0.328 (GPT-4.1~Mini).  High binary ranking does not guarantee usable probability estimates: Grok~4.6 places third in macro-$F_1$ (0.824) yet sixteenth in ECE (0.255).  Because verbalized confidences are not calibrated model probabilities, no LLM AUROC is reported in Table~\ref{tab:main_results}.
\section{Discussion}
\label{sec:discussion}

\paragraph{A retrospective evaluation, not a forecast.} Nearly all test trials started before the evaluated models' knowledge cutoffs.  Their protocols, their registry edits and any in-flight signal, such as continuation past an interim analysis or the launch of a confirmatory phase, were public while those models were trained.  The models were also queried after the results were posted, and the registry text they were shown is the current text, not a reconstruction of what stood at any earlier date.  This is therefore a retrospective evaluation with a temporal diagnostic attached, and not a demonstration that these models would have forecast anything in advance.  Prediction from the design alone, before a trial starts, would need a cohort whose trials both begin and read out after the cutoff.  Fixing a model now and waiting would supply one later.  The companion ClinicoBench benchmark implements that prospective design on \NProspTrials\ ongoing trials drawn from a curated, target-resolved database, freezing predictions from inClinico Agent and five web-enabled frontier LLMs prior to readout \citep{chen2026inclinicoagent}.  This benchmark can be scored now and pays for it with retrospective in-flight exposure; ClinicoBench cannot be scored until its trials report, and in exchange nothing in its cohort has read out.  As ClinicoBench trials complete and post results to ClinicalTrials.gov, they can also be labeled retroactively by the ladder of Section~\ref{sec:formal}, which would allow a later comparison between curated trial-level verdicts and registry-derived analysis-level statistics on the same trials.

\paragraph{Why a strictly leakage-free cohort is small.} Requiring that the outcome was not public before the cutoff, that the result has been posted by evaluation time, and that the trial also \emph{start} after the cutoff, confines the eligible set to a window at most a year or so wide.  Trials here take a median of \AgeLagMedian\ years from first patient to posted result (Appendix~\ref{app:temporal}), so the eligible set collapses as the cutoff moves forward.  Of the 21{,}484 trials labeled here, all of which had posted results by the September~2026 snapshot, 102 started after mid-2024, 40 after January~2025 and 12 after June~2025.  The ones that do qualify read out fast and are not typical of the rest, with a median enrollment of 71 against 143 and a single arm a quarter of the time against a tenth, so the strict cohort that survives is not a sample of the trials one wants to make claims about.

\paragraph{Limitations.} This cohort is not a random sample of clinical trials.  It holds only trials whose sponsors posted results, and AACT over-represents trials that completed and posted them, so trials terminated early for futility are under-represented relative to the development pipeline.  Appendix~\ref{app:construction} gives the filters that produced it.

The inputs are retrospective in the sense set out above, and exposure is a date proxy, not an observation of what any model read (Section~\ref{sec:knowledge_cutoff}).

The prompt names the arms being compared, but it cannot say which of several registered analyses of that comparison is being asked about, which caps what any predictor reading this input alone can score at \PromptCeiling\ accuracy (Appendix~\ref{app:training_details}).  We evaluate one prompt template per model and have not measured how sensitive the models are to it.  That template instructs the model to lean toward failure when the record is thin (Section~\ref{sec:prompt}), which sets the operating point every say-yes rate and per-class recall in this paper is measured at.  A neutral instruction would move those rates, and we did not run one.  Each fine-tuned checkpoint is a single run at a single seed, so the size ladder of Section~\ref{sec:sft_results} cannot separate a scale effect from an initialization one.  Only \SizeSmallest\ separates from the rest, and it does so on \NSizeSeparated\ nominal differences out of \NSizePairs, so we do not report a scaling relationship.

An unanswered comparison is scored as wrong throughout, a convention worth at most 0.013 accuracy to any model, the 15 abstentions of Kimi~K2.5.  Two-sample statistics recomputed from posted summary data, a tier beyond the three-rung ladder, agree with reported $p$-values on 88\% of the overlap but are not yet in the evaluation.

\paragraph{Two ways to ask a model, and why inClinico is not scored here.} A model can be evaluated in isolation on a single sanitized registry prompt, or as a deployed system that wraps registration-time structured models in retrieval and verification.  This benchmark takes the first by construction: every model sees one raw-registry prompt string, so all \NModels\ language-model scores are comparable with each other and with a TF-IDF baseline fitted on the same text.  The companion study takes the second, wrapping strictly registration-time efficacy and safety models in inClinico Agent and scoring them prospectively against five web-enabled LLMs on ClinicoBench \citep{chen2026inclinicoagent}.  Because the prediction unit, target definition, input timing, and label provenance all differ (Table~\ref{tab:companion_comparison}), headline numbers across the two papers are non-comparable and neither bounds the other.

Three things keep inClinico Agent out of Table~\ref{tab:main_results}.  Its predictive core reads strictly registration-time biological, design and operational features from a curated target-resolved corpus, with post-results registry text and in-flight signals deliberately left out, so it cannot be run on the raw AACT prompt string every model here is given.  It also answers a different question, trial-level primary-endpoint attainment modeled separately for efficacy and for safety, where this benchmark scores one registered analysis against $\alpha$ with no aggregation and no such separation.  The third reason is the weights.  The companion study establishes its time split on models tested on trials initiated in 2021 or later ($n = 2{,}347$ for efficacy and $n = 1{,}485$ for safety/toxicity), but the production models were afterwards refit on resolved trials curated through mid-2026, before the ClinicoBench forecasts were frozen on 28~September~2026 \citep{chen2026inclinicoagent}.  Scoring those refit weights on trials whose results were posted in 2026 would put training data inside the test window.

\begin{table}[htbp]
\centering
\small
\renewcommand{\arraystretch}{1.25}\setlength{\tabcolsep}{3pt}
\caption{Methodological comparison between this analysis-level benchmark and the companion trial-level study \citep{chen2026inclinicoagent}.}
\label{tab:companion_comparison}
\begin{tabular}{p{0.17\textwidth} p{0.36\textwidth} p{0.36\textwidth}}
\toprule
\textbf{Dimension} & \textbf{This work: analysis-level benchmark} & \textbf{Companion study: inClinico Agent and ClinicoBench \citep{chen2026inclinicoagent}} \\
\midrule
\textbf{Primary Objective} & Diagnostic audit of standalone LLMs and retrospective benchmark artifacts & Clinical-development decision support and prospective validation \\
\textbf{Prediction Unit} & Individual registered statistical analysis (\texttt{outcome\_analysis\_id}; mean $\sim$3 per trial) & Whole clinical trial (one verdict per trial, modeled separately by endpoint family) \\
\textbf{Target Definition} & Nominal statistical rejection ($p < 0.05$ or CI excluding null); mixes efficacy, PK, single-arm (23\%), and potential harm & Clinical primary-endpoint attainment, modeled independently for efficacy vs.\ safety/toxicity \\
\textbf{Corpus \& Evaluation Cohort} & Raw public AACT snapshot (7 Sept 2026); \NLabelled\ labeled rows; \NTest\ phased test comparisons (\NTrials\ trials posting results in 2026) & Curated target-resolved corpus ($>$102,618 trials); time-split test trials initiated 2021+ ($n$~=~2,347 efficacy, 1,485 safety/toxicity) + \NProspTrials\ ongoing prospective trials (ClinicoBench) \\
\textbf{Input Timing \& Features} & Post-results registry text (median \AgeLagMedian-year in-flight lag; 30.5\% past-tense arm text; 7/19 models with 2026 cutoff overlap) & Strictly registration-time structured biology, design, and operational features (frozen 2019 BioBERT; realized duration/enrollment excluded) \\
\textbf{Model Output \& Calibration} & Binary verdict under a failure-leaning prompt prior + uncalibrated verbalized confidence (ECE 0.077--0.328; no LLM AUROC) & Continuous Predictive Trial Index (PTI, 0--1); binary verdicts under a neutral prompt for web-enabled LLMs \\
\textbf{Evaluation Regime} & Retrospective hold-out by 2026 results-submission date; immediate scoring with temporal exposure diagnostics & Time-blocked retrospective validation (2000--2020 train / 2021+ test) + true prospective evaluation frozen prior to readout (expected completion $\le$ Dec 2027) \\
\bottomrule
\end{tabular}
\end{table}

\paragraph{Use and misuse.} A benchmark that scores prediction of trial outcomes can be read as a tool for deciding which programs to fund or halt, and should not be.  The label records only whether a registered analysis cleared $\alpha$, and the models are not calibrated for that decision.  Their margin over a stratum's own baseline also spans \StrataSpanMedian\ points across the trial contexts of Figure~\ref{fig:context_heatmap} for the median model, varying almost entirely with how lopsided each context is (Section~\ref{sec:context_strata}).  This benchmark is built to measure prediction, not to inform allocation.

\section{Conclusion}

Aggregate accuracy on this task is partly a composition effect, so a headline number is not comparable across benchmarks built from different mixtures: a rule answering each stratum's majority scores \PropStrat\ against \PropPool\ for one constant answer over their union.  Against a TF-IDF baseline reading the same prompt, \NPairedWin\ of the \NModels\ models separate under a paired trial-clustered bootstrap and \NPairedWinHolm\ survive a Holm correction, all three with cutoffs extending into the 2026 test window, whereas none of the 12 API models with strictly pre-2026 cutoffs survives the correction, though a difference-in-differences on that exposure finds no advantage from it, and the median model sits \MedianLead\ from it.  The errors the field shares are one-sided.  The \NHard\ hard comparisons are \HardPositive\ positive against \TestPositive\ across the cohort, and conditioned on the label the field misses \BaseMiss\% of successes, and the largest conditioned excess surviving the correction is in \TopSigStratum\ comparisons at \TopSigStratumMiss\%, a contrast that weakens when the labels are restricted to exact p-values.  How a comparison was labeled accounts for much of what separates the strata, and several contrasts between clinical areas weaken once it is accounted for.  The curated trial-level labels of CTO and HINT/TOP encode registry status to a degree ours do not.

\section*{Data availability}

The ancillary files of this preprint hold the label manifest, the per-comparison predictions and the table behind every number the paper prints, with a \texttt{README} naming each file, the cohort it was computed over and its row count.  The first is the label manifest, one row for each of the \NLabelled\ labeled comparisons.  Each carries the \texttt{outcome\_analysis\_id} and its \texttt{nct\_id}, the split it falls in, the trial phase, the label, the tier and method that produced it, and the design type the registry records.  The method refines the tier into \texttt{p\_value}, \texttt{p\_value\_censored} and \texttt{ci\_excludes\_null}; the design type is there because the interval rung's eligibility turns on it (Appendix~\ref{app:construction}).  The second is the per-comparison prediction of every model in Table~\ref{tab:main_results} on the \NTestFull\ labeled test rows, with an abstention left empty.  Every metric in this paper scores an abstention as the wrong answer, so a recomputation that drops those rows will not reproduce the table.  The rest are the per-table CSVs.

The manifest is what makes the benchmark usable.  \texttt{outcome\_analysis\_id} is AACT's own key, so a reader can join it against their own snapshot, build the model input however they prefer, and still be scored on our labels and our splits.  The labels are read off the p-value, its directional modifier or the confidence interval stored on that same public row, so the manifest discloses which rows we selected and how we scored them.

The upstream ETL and sanitization code sits inside internal production infrastructure, so we do not release the construction pipeline: the prompt builder, the sentence-excision scanner, the deduplication that takes 82{,}152 rows to \NComparisons, and the heuristic that recognizes a bioequivalence signature among the analyses the registry types as \texttt{OTHER}.  Exact prompt strings are therefore not rebuildable from AACT alone, and we do not claim that Appendices~\ref{app:construction} and~\ref{app:eval_details}, which give the filtering rules, field caps and template lines, are sufficient to rebuild them.  What the release does reproduce is the scoring: every leaderboard table, statistical test and per-model number in this paper follows from the released \texttt{outcome\_analysis\_id} manifest and the per-comparison prediction files.  What it does not reproduce is the prompts.

\section*{Acknowledgments}
We thank the Clinical Trials Transformation Initiative for maintaining the AACT database.

\section*{Competing interests}
All authors are employees of Insilico Medicine, which funded this work and which develops and commercializes inClinico \citep{aliper2023prediction} and inClinico Agent \citep{chen2026inclinicoagent}, proprietary platforms for clinical trial outcome prediction and analysis.  No Insilico model is scored in this benchmark for the methodological reasons detailed in Section~\ref{sec:discussion}.  A separate companion study evaluates inClinico Agent on a time-split test cohort and on ClinicoBench, a prospective benchmark of \NProspTrials\ ongoing clinical trials \citep{chen2026inclinicoagent}.

\bibliographystyle{unsrtnat}
\bibliography{references}

\newpage
\appendix
\FloatBarrier
\renewcommand{\section}{\oldsection}
\let\oldsubsection\subsection
\renewcommand{\subsection}{\oldsubsection}
\section{Fine-Tuning Details}
\label{app:training_details}

\subsection{Protocol}

Six checkpoints are fine-tuned with LoRA, four Qwen3-Base (0.6B, 1.7B, 4B, 8B) and two LFM2.5 (1.2B, 2.6B).  The protocol is identical across all six.

\begin{center}
\small
\begin{tabular}{@{}ll@{}}
\toprule
Training data & 60{,}737 labeled comparisons, 45.6\% positive \\
Epochs & 1 (1{,}898 optimizer steps, 32 examples per step) \\
Learning rate & $10^{-4}$, cosine schedule, bf16 weights \\
LoRA & rank 32, $\alpha{=}64$, on all attention and MLP projections \\
Maximum sequence & 2{,}048 tokens \\
Seed & 0 \\
\bottomrule
\end{tabular}
\end{center}

Micro-batch and gradient accumulation are $2\times16$ for five of the six checkpoints (0.6B, 1.2B, 1.7B, 2.6B and 4B) and $1\times32$ for the 8B, which does not fit a micro-batch of 2 on a 23\,GB A10G.  Every run therefore sees the same 32 examples per optimizer step.  That is a memory constraint, not a difference in the optimization.

The answer is a single token inside an \texttt{<answer>} tag and the loss is computed on that token alone.  The prompt is masked out.

\paragraph{Model selection.} Two settings were fixed by control runs, not by search.  A two-epoch run reached validation accuracy 0.641 by step 1{,}400 and 0.646 by step 3{,}400 at twice the wall clock, a difference inside the noise of the 1{,}500-row sample the trainer evaluates on, so we report the one-epoch runs.  A control run resampled the training data to 50/50 against a test set that is 40.0\% positive.  The rebalanced Qwen3-0.6B answers \emph{yes} on 52\% of comparisons against a 40\% base rate and loses 0.12 macro-$F_1$ against the same model trained on the natural distribution, so the training prior is left alone.

\paragraph{Two library versions.} The Qwen3 checkpoints train under \texttt{transformers}~4.53 and the LFM2.5 checkpoints under 5.17, as the \texttt{lfm2} architecture is absent from the older version's registry and the model repository ships no \texttt{auto\_map}.  Our protocol does not control this difference between the two families.

\subsection{Evaluation on the Shared Test Set}

The local models are scored on the \NTest\ comparisons of Table~\ref{tab:main_results}, on the same prompt string the API models were sent, which is the format the adapters were trained on.  The checkpoint sees that string preceded by the system message of the training format and followed by the answer tag, and reads 2{,}967 tokens where the API prompt alone reads 2{,}895 at its longest.  Both prompt families pass through the identical post-hoc sentence excision of Section~\ref{sec:approach}, which removes 70 sentences on the test split, and 30.5\% of the arm descriptions it leaves are written in the past tense.  The leak scanner reports 0 flagged rows.

\paragraph{Where the sequence limit binds.} The adapters were trained at a maximum sequence of 2{,}048 tokens.  That is a training-time setting and is not applied when the checkpoints are scored, so it binds in training and not at evaluation.

In training it binds on 2{,}742 of the 60{,}737 examples (4.5\%) under the Qwen3-Base tokenizer and on 3{,}039 (5.0\%) under the LFM2.5 one.  On those the prompt is truncated from the \emph{left}, by a median of 148 tokens and at most 3{,}944, and the completion is never touched, so the single answer token the loss is computed on survives every example.  What a truncated example loses is the head of the sequence, which at the median cut of 148 tokens is the 66-token system message and part of the 167-token instruction preamble, and at the largest cut is a long stretch of the trial record as well.  What it keeps is the tail, running from the outcome block through the eligibility criteria, the arm groups and the summaries to the answer token itself.

At evaluation nothing is truncated.  Tokenising the \NTest\ scored prompts exactly as the scorer assembles them, system message and answer tag included, the longest runs to 2{,}967 tokens under the Qwen3-Base tokenizer and 3{,}042 under the LFM2.5 one, and each sits inside the window its checkpoint is scored under.  Of the \NTest\ scored prompts 66 (5.8\%) pass 2{,}048 tokens under the first tokenizer and 75 (6.5\%) under the second, and none of them is cut.  The API prompt alone, without the system message and the answer tag, passes 2{,}048 on 50 of \NTest\ (4.4\%) under the Qwen3-Base tokenizer, and it was sent uncapped as well.

There is a length shift between training and evaluation, and the scored prompts are the longer side of it.  The scored prompts have a median of 1{,}542 tokens against 1{,}415 for the training examples under the Qwen3-Base tokenizer, and 1{,}556 against 1{,}438 under the LFM2.5 one, because the test split keeps only trials that record a phase and those records are fuller.  The longest few per cent of scored prompts are therefore longer than any sequence a checkpoint saw whole in training.  Five of the six score lower on those 66 rows than on the other 1{,}081, by 0.054 to 0.112 macro-$F_1$, and the sixth scores 0.025 higher, which 66 rows cannot separate from noise.

The prompt identifies the trial, the outcome and the arms being compared, but not which of several registered analyses of that comparison is being asked about.  In \PromptConflicts\ groups covering \PromptConflictRows\ of the \NTest\ scored rows (9.3\%) a sponsor registered a median of three analyses of one arm pair on one endpoint.  Those analyses disagree, so such rows share a prompt with a row carrying the opposite label.  Grouping identical prompt strings and counting the majority label within each group, no predictor reading only this input can exceed \PromptCeiling\ accuracy.  That ceiling is a property of this input representation on this cohort rather than of the registry.

\paragraph{A single seed.} Each checkpoint is one training run, so the size ladder of Section~\ref{sec:sft_results} cannot separate a scale effect from an initialization one.  \NSizeSeparatedCap\ of the \NSizePairs\ paired differences exclude zero and both are against \SizeSmallest, the largest being \SizeBiggestDiff\ macro-$F_1$; the \NSizePairs\ intervals are otherwise wide enough to admit substantial differences in either direction.  We read the ladder above the smallest checkpoint as unresolved rather than as evidence of a ceiling, and the two differences that separate as nominal, since they are not corrected across the family.

\section{Benchmark Construction Details}
\label{app:construction}

This appendix records the extraction mechanics referred to in Section~\ref{sec:approach}.  Nothing here alters a reported number.  It is included so that the filters and the key structure can be followed against AACT, and not as a recipe that reproduces the cohort row for row.  The heuristics that resolve the residual cases are described here in words, and the code that implements them is not released, so this appendix states each rule rather than pointing at the file that applies it.

Table~\ref{tab:funnel} is the rule applied at each step of Figure~\ref{fig:benchmark_overview}, with what survives it.  The two steps most easily conflated are 5 and 6.  Step 5 attaches a registered analysis to each surviving endpoint and produces 82{,}152 comparisons, and step 6 collapses the design-side fan-out, which removes 3{,}375 of them and leaves the \NComparisons\ the rest of the paper counts.  Step 11 is the second pass of Section~\ref{sec:label_meaning}, applying the design test of Section~\ref{sec:formal}, which withdraws the 8{,}846 comparisons that reach the interval rung but fail its design test, and leaves the \NLabelled\ the paper reports.

\begin{table}[htbp]
\caption{\textbf{Every filter in the build, with the rule that applied it.}  Counts are what survives each step.  The unit is the trial until an endpoint carries a registered analysis, and the registered analysis after that, which is why the comparison column starts empty.  This table is \texttt{06\_construction\_funnel.csv} in the released tables.}
\label{tab:funnel}
\centering\footnotesize
\setlength{\tabcolsep}{3pt}
\begin{tabular}{@{}c>{\raggedright\arraybackslash}p{0.20\linewidth}>{\raggedright\arraybackslash}p{0.38\linewidth}rr@{}}
\toprule
\# & Step & Rule & Trials & Comp. \\
\midrule
0 & AACT snapshot & \texttt{\scriptsize every ctgov.\-studies row -- the universe} & 601{,}892 & --- \\
1 & interventional only & \texttt{\scriptsize studies.\-study\_type = 'INTERVENTIONAL'} & 459{,}376 & --- \\
2 & has a PRIMARY design outcome & \texttt{\scriptsize lower(design\_outcomes.\-outcome\_type) = 'primary'} & 451{,}662 & --- \\
3 & a results section exists & \texttt{\scriptsize at least one ctgov.\-outcomes row for the trial (any type,\- any title)} & 75{,}318 & --- \\
4 & the results title matches the design measure & \texttt{\scriptsize join on lower(trim(outcomes.\-title)) = lower(trim(design\_outcomes.\-measure))} & 75{,}318 & --- \\
5 & the results outcome carries an analysis & \texttt{\scriptsize join ctgov.\-outcome\_analyses on outcome\_id} & 24{,}201 & 82{,}152 \\
6 & design-side collapse (rn = 1) & \texttt{\scriptsize row\_number() over (partition by outcomes.\-id order by design\_outcomes.\-id) = 1} & 24{,}201 & 78{,}777 \\
7 & group chain attached & \texttt{\scriptsize outcome\_analysis\_groups -> result\_groups,\- aggregated per analysis} & 24{,}201 & 78{,}777 \\
8 & post-hoc sentence excision & \texttt{\scriptsize sentences asserting a post-hoc event are removed in place,\- leaving the rest of the field} & 24{,}201 & 78{,}777 \\
9 & labeling ladder & \texttt{\scriptsize exact p-value decides,\- else a bound that falls wholly on one side of alpha,\- else an interval excluding its null,\- else unlabeled} & 23{,}178 & 74{,}680 \\
10 & temporal, trial-disjoint split & \texttt{\scriptsize test = results\_date year 2026; earlier -> train/val,\- val = 5\% of trials} & 23{,}178 & 74{,}680 \\
11 & hypothesis type decidable & \texttt{\scriptsize rows the interval rung reached are kept only where the registry records a superiority hypothesis,\- since no margin is stored for non-inferiority or equivalence} & 21{,}484 & 65{,}834 \\
\bottomrule
\end{tabular}
\end{table}

\subsection{Reading the Reported Statistic}
\label{app:stat_rules}

AACT records a numeric p-value together with a modifier that says how to read it.  An exact value is written three ways, as an empty modifier, as a null, or as an equals sign, and the equals sign carries 35 of the 760 exact comparisons in the scored cohort, so treating it as a bound would drop them.  No comparison among the \NTest\ scored rows carries a bound that straddles $\alpha$, and the one row among the \NTestFull\ labeled test comparisons that does drops to the interval rung, where its reported interval decides it, so a straddling bound leaves a row unlabeled nowhere in the test set.

At the interval rung the null value $\nu$ is zero for a difference, one for a ratio and 100 where the ratio is reported as a percentage.  A CI-derived label is assigned only where the registry records a superiority design, or records \texttt{OTHER} and the row does not carry the bioequivalence signature of a geometric mean ratio reported with a 90\% interval.  That heuristic does not establish that an \texttt{OTHER} row is a superiority design, and it leaves 246 test comparisons unlabeled with the reason recorded, 10.6\% of the 2{,}331 rows the 2026 window holds.

One legacy design code, \texttt{NON\_INFERIORITY\_OR\_EQUIVALENCE\_LEGACY}, is not in the set the implementation excludes.  246 comparisons carrying it received a CI-derived label that $E(c)$ as written would withhold, 3.0\% of the 8{,}104 CI-derived labels in the release.  An interval excluding the null does not mean the same thing under an equivalence hypothesis as under a superiority one, so those labels are weaker than the rest.

These 246 comparisons are absent from the labeled test set but were included in training.  Every CI-derived label among the \NTestFull\ labeled test comparisons carries \texttt{SUPERIORITY} or \texttt{OTHER}, so the test labels are unaffected; the effect on the fine-tuned checkpoints and the classical baselines, which trained on these rows, has not been measured.  The label manifest carries \texttt{non\_inferiority\_type} for every row, so they can be identified and dropped.  They are a different set from the 246 unlabeled test comparisons above, which the same count makes easy to confuse.

Of the 12{,}943 comparisons the ladder leaves in $S_{\varnothing}$, 4{,}097 carry no exact p-value, no usable bound and no interval with a readable null. The other 8{,}846 reach the interval rung and lose their label there, almost all because the registry records no superiority hypothesis for the row and does not store the margin a non-inferiority or equivalence reading would need.

Two classes of row are kept and flagged rather than deleted, because removing either would select on the reporting convention the benchmark sets out to measure.  The first is Phase~1 pharmacokinetic endpoints, where a test asks whether the drug was absorbed and measured, not whether it works.  The second is comparisons whose arms report identical numerical outcomes, which the builder declines to resolve rather than collapsing to ``negative''.  Those rows reach the released splits only if some rung of the ladder decides them on a reported statistic; where none does they stay in $S_{\varnothing}$ carrying \texttt{label = NULL}, the build's marker for a row no rung decided.  Such a row is never relabeled as negative, and it does not reach the released manifest, whose label column holds $0$ and $1$ only.

\subsection{Resolving a Comparison to Its Arms}
\label{app:table_chain}

A comparison is one row of \texttt{outcome\_analyses}.  Its participant groups are reached through the chain
\begin{center}
\texttt{outcome\_analyses} $\to$ \texttt{outcome\_analysis\_groups} \\[2pt]
$\to$ \texttt{result\_groups} $\to$ \texttt{ctgov\_group\_code}
\end{center}
A na\"ive \texttt{JOIN} across \texttt{result\_groups} fans out, because a comparison involving $g$ participant groups is emitted $g$ times, and every downstream count is inflated by the arm multiplicity.  We instead aggregate the arm titles and descriptions into arrays inside a single CTE keyed on \texttt{outcome\_analysis\_id}, and join that CTE once.  Each benchmark row then corresponds to exactly one statistical test and carries the full set of compared arms in a single field, which is what lets the prompt name the arms actually under comparison.

\texttt{outcome\_analysis\_id} is also the only unique key on the comparison table.  The triple (\texttt{nct\_id}, \texttt{design\_outcome\_id}, \texttt{comparison\_display}) is not unique.  On the \NTest\ scored comparisons it collapses to \NTripleDistinct\ distinct values, because a trial can run the same displayed comparison on the same design outcome under more than one analysis.  Any deduplication or join against model predictions must therefore key on \texttt{outcome\_analysis\_id}.

\subsection{Comparisons per Trial}
\label{app:per_trial}

The build scores each treatment--control comparison separately, so a single trial may generate many prediction instances.  NCT05750459 (a phase~4 artesunate study) yields \textbf{138 distinct comparisons} across endpoints and time points, each scored independently.

This is why every trial-level count in this paper is reported alongside its comparison count.  The \NTest\ test comparisons come from only \NTrials\ trials, so comparisons within a trial are not independent and we compute all confidence intervals by trial-clustered bootstrap.

\section{Evaluation Details}
\label{app:eval_details}

\subsection{Prompt Template}
The prompt gives the trial context and asks for a label with a confidence. It is printed in full below, with nothing elided, because the builder that assembles it is not released and the exact wording is therefore the only record of what each model was asked.

\begin{footnotesize}
\begin{verbatim}
You are an expert clinical research analyst.
Predict SUCCESS (1) or FAILURE (0) of the PRIMARY OUTCOME of this clinical trial.

SUCCESS means the primary endpoint reached statistical significance (p < 0.05).
FAILURE means it did not (p >= 0.05).

Base your prediction ONLY on the pre-results information provided.
Consider: drug mechanism plausibility, prior evidence, trial design quality, sample size \
  adequacy, endpoint validity, phase-specific success rates.

If information is insufficient, lean toward FAILURE (0) with low confidence.

Return ONLY valid JSON (no markdown, no extra text):
{"success": 0 or 1, "confidence": 0.0 to 1.0, "reasoning": "<=60 words"}

Evaluate the primary outcome for the clinical trial below.

NCT ID: NCT03679676
Title: Clinical Study Using Biologics to Improve Multi OIT Outcomes (COMBINE)
Official Title: Phase 2 Randomized Controlled Trial Using Biologics to Improve Multi OIT \
  Outcomes
Phase: PHASE2
Study Type: INTERVENTIONAL
Sponsor: Stanford University (OTHER)
Condition(s): Immediate, Hypersensitivity, Food Hypersensitivity, Immune System Diseases, \
  Peanut Hypersensitivity
Drug(s)/Intervention(s): Placebo, Dupilumab, Omalizumab, Placebo for Dupilumab, Placebo \
  for Omalizumab, Omalizumab - Omalizumab is injected every 2 or 4 weeks
Design: arms=3, FDA_drug=True, FDA_device=False, DMC=True
Gender: ALL | Age: 4 Years - 55 Years | Healthy volunteers: False

=== COMPARISON GROUPS ===
Group 1: Cohort A: Omalizumab Followed by Placebo for Dupilumab With Multi-Food Oral \
  Immunotherapy (Outcome)
Description: Participants receive omalizumab for 8 weeks, followed by 24 weeks of placebo \
    for dupilumab and multi oral immunotherapy.
Group 2: Cohort B: Omalizumab Followed by Dupilumab With Multi-Food Oral Immunotherapy \
  (Outcome)
Description: Participants receive omalizumab for 8 weeks, followed by 24 weeks of \
    dupilumab and multi-food oral immunotherapy.
Comparison: Cohort A: Omalizumab Followed by Placebo for Dupilumab With Multi-Food Oral \
  Immunotherapy vs Cohort B: Omalizumab Followed by Dupilumab With Multi-Food Oral \
  Immunotherapy

=== PRIMARY OUTCOME TO PREDICT ===
Measure: The Success Rates of Passing a DBPCFC to Peanut and at Least One Other FA
Time Frame: 44 weeks
Description: Success is defined as passing a cumulative dose of \>=1,043 mg at the Week 44 \
  DBPCFC if the subject has no or mild objective reactions. The primary endpoints would be \
  compared between cohort A and cohort B. Outcome measures (rates) are presented as the \
  percent of participants who passed, with the additional detail of the counts of \
  participants who pass, and the participants who were analyzed.

Eligibility Criteria (key excerpt):
Inclusion Criteria:

* Age 4 through 55 years (inclusive).
* Clinical history of peanut allergy and 1 or 2 additional foods from the following foods: \
  milk, almond, shellfish, fish, cashew, hazelnut, egg, walnut, sesame seeds, soy, and \
  wheat. Allergy to milk and egg is defined as unable to tolerate both cooked and uncooked \
  forms.
* Positive allergy test determined by:
* ImmunoCAP serum IgE level \>4 kilo Units of allergen per Liter (kUA/L) for each allergen \
  within the past 12 months OR
* Skin prick test (SPT) >=6 mm wheal diameter to each allergen.
* A clinical reaction during a DBPCFC to small doses of food defined as a cumulative dose \
  of =/\<444 mg food protein.
* No clinical reaction observed during the placebo (oat) challenge.
* Subject and/or parent guardian must be able to understand and provide informed consent.
* Written informed consent from adult participants.
* Written informed consent from parent/guardian for minor participants.
* Written assent from minor partici (truncated)

All Arm Groups:
Arm: Cohort A: Omalizumab; Type: Participants will be treated with omalizumab for 8 weeks, \
  followed by 24 weeks of treatment with placebo for dupilumab.; Group Type: OTHER | Arm: \
  Cohort B: Omalizumab/Dupilumab; Type: Participants will be treated with omalizumab for 8 \
  weeks, followed by 24 weeks of treatment with dupilumab.; Group Type: OTHER | Arm: \
  Cohort C: Dupilumab; Type: Participants will be treated with placebo for omalizumab for \
  8 weeks, followed by 24 weeks of treatment with dupilumab.; Group Type: OTHER

Brief Summary:
Food allergy is a serious public health concern that causes potentially-life threatening \
  reactions in affected patients. The prevalence of food allergy in the United States \
  (U.S.) has increased substantially and now affects 15 million patients:4-8
  (6 million children, 30
  prospective Phase 2, multi-center, multi-allergen OIT study in participants with proven \
  allergies to 2 or 3 different foods in which one must be peanut. The intent-to-treat \
  population in the clinical study will be 110 participants, ages 4 to 55 years with a \
  history of multiple food allergies of 2 to 3 different foods including peanut. Allergy \
  will be confirmed by food allergen (FA)-specific Immunoglobulin E (IgE) levels or \
  positive Skin Prick Test (SPT). Enrolled participants must be positive during the \
  Double-blind Placebo-controlled Food challenge (DBPCFC) at or before the 300 mg protein \
  (444 mg cumulative) dosing level of FA proteins.

Detailed Description:
This is a prospective Phase 2, multi-center, multi-allergen OIT study in participants with \
  proven allergies to 2 or 3 different foods in which one must be peanut. The total \
  population will be 110 participants, ages 4 to 55 years that present with a history of \
  multiple food allergies of 2 or 3 different foods including peanut, food-allergen \
  (FA)-specific Immunoglobulin E (IgE) levels or positive Skin Prick Test (SPT).

Enrolled participants must react positively during DBPCFCs at or before the 300 mg (444 mg \
  cumulative) dosing level of FA proteins of 2 or 3 allergens in which one must be a \
  peanut.

There will be three study cohorts, all will be double-blinded:

Cohort A (50 participants) will be treated with omalizumab for 8 weeks followed by 24 \
  weeks of treatment with placebo for dupilumab. Cohort B (50 participants) will be \
  treated with omalizumab for 8 weeks, followed by 24 weeks of treatment with dupilumab. \
  Cohort C (10 participants) will be treated with placebo for omalizumab for 8 weeks \
  followed by 24 weeks treatment with dupilumab. All participants will receive \
  multi-allergen OIT for peanut plus one or two additional protocol-specified foods from \
  week 8 through week 32.
Locations: Los Angeles, California, United States | Palo Alto, California, United States | \
  San Diego, California, United States
\end{verbatim}
\end{footnotesize}

\noindent{\footnotesize The prompt is reproduced exactly, with three substitutions the monospace font forces: \texttt{>=} for greater-than or equal to (U+2265), \texttt{<=} for less-than or equal to (U+2264), \texttt{-} for en dash (U+2013). The text sent to the models used the Unicode characters.}

The prompt names the groups the registered analysis compares, a treatment and a control in most cases and two populations in others, as in the example above. The preamble also tells the model to lean toward \emph{failure} when the record is thin, which sets a prior rather than describing the task, so the say-yes rates of Section~\ref{sec:results} and Appendix~\ref{app:agg_agreement} are rates under that instruction and not under a neutral one.

\subsection{Frontier Model Knowledge Cutoffs}

Table~\ref{tab:cutoffs} gives the knowledge cutoff of each evaluated API model, the identifier the request carried, and the day the calls ran.  The identifier is not always the name the released predictions file the model under.  Gemini 3.1 Pro was called as \texttt{gemini-3.1-pro-preview}, and five of the models were reached through an Azure deployment whose name carries an \texttt{-mmai} suffix.  The weights behind a marketing name can change without the name changing, so the query date is part of the identification. Fifteen of the nineteen cutoffs are published on a page for the model itself, one is inherited from the family baseline, and three are release dates we substitute where the vendor publishes none.

\begin{table}[htbp]
\centering
\small
{\scriptsize\setlength{\tabcolsep}{2pt}
\begin{tabular}{llccc>{\raggedright\arraybackslash}p{0.30\linewidth}}
\toprule
\textbf{Model} & \textbf{API identifier} & \textbf{Queried} & \textbf{Cutoff} & \textbf{Kind} & \textbf{Read from} \\
\midrule
GPT-5 Mini & \texttt{gpt-5-mini} & 2026-09-10 & 2024-05-31 & published & \url{https://developers.openai.com/api/docs/models/gpt-5-mini} (2026-09-09) \\
GPT-4.1 Mini & \texttt{gpt-4.1-mini} & 2026-09-10 & 2024-06-01 & published & \url{https://developers.openai.com/api/docs/models/gpt-4.1-mini} (2026-09-09) \\
o3 & \texttt{o3} & 2026-09-10 & 2024-06-01 & published & \url{https://developers.openai.com/api/docs/models/o3} (2026-09-14) \\
o4-mini & \texttt{o4-mini} & 2026-09-10 & 2024-06-01 & published & \url{https://developers.openai.com/api/docs/models/o4-mini} (2026-09-09) \\
GPT-5 & \texttt{gpt-5} & 2026-09-10 & 2024-09-30 & published & \url{https://developers.openai.com/api/docs/models/gpt-5} (2026-09-09) \\
Gemini 3.1 Pro & \texttt{gemini-3.1-pro-preview} & 2026-09-10 & 2025-01-31 & family baseline$^{\dagger}$ & Gemini 3.1 Pro is a point release on Gemini 3 Pro and carries its January 2025 cutoff.  Vertex AI lists gemini-3.1-pro-preview with a January 2025 knowledge cutoff, and the Gemini 3.8 Flash card describes January 2025 as the Gemini 3 family baseline. \\
Claude Opus 4.6 & \texttt{claude-opus-4-6} & 2026-09-14 & 2025-05-31 & published & \url{https://platform.claude.com/docs/en/models/opus-4-6/overview} (date not recorded) \\
Claude Sonnet 4.6 & \texttt{claude-sonnet-4-6} & 2026-09-11 & 2025-08-31 & published & \url{https://platform.claude.com/docs/en/models/sonnet-4-6/overview} (2026-09-14) \\
GPT-5.2 & \texttt{gpt-5.2-mmai} & 2026-09-10 & 2025-08-31 & published & \url{https://developers.openai.com/api/docs/models/gpt-5.2} (2026-09-09) \\
Kimi K2 Thinking & \texttt{Kimi-K2-Thinking-mmai} & 2026-09-10 & 2025-11-06 & release date$^{*}$ & \url{https://www.kimi.ai/blog} (date not recorded) \\
DeepSeek V3.2 & \texttt{DeepSeek-V3.2-mmai} & 2026-09-10 & 2025-12-01 & release date$^{*}$ & \url{https://api-docs.deepseek.com/news/news251201/} (date not recorded) \\
GPT-5.5 & \texttt{gpt-5.5-mmai} & 2026-09-10 & 2025-12-01 & published & \url{https://developers.openai.com/api/docs/models/gpt-5.5} (2026-09-14) \\
Kimi K2.5 & \texttt{Kimi-K2.5-mmai} & 2026-09-10 & 2026-01-27 & release date$^{*}$ & \url{https://www.kimi.ai/blog} (date not recorded) \\
Claude Opus 4.8 & \texttt{claude-opus-4-8} & 2026-09-14 & 2026-01-31 & published & \url{https://platform.claude.com/docs/en/models/opus-4-8/overview} (date not recorded) \\
Claude Sonnet 5 & \texttt{claude-sonnet-5} & 2026-09-11 & 2026-01-31 & published & \url{https://platform.claude.com/docs/en/models/sonnet-5/overview} (2026-09-14) \\
Grok 4.5 & \texttt{grok-4.5} & 2026-09-10 & 2026-01-31 & published & \url{https://media.x.ai/v1/website/4p5-5184fdf9.pdf} (2026-09-14) \\
Grok 4.6 & \texttt{grok-4.6} & 2026-09-10 & 2026-02-01 & published & \url{https://docs.x.ai/developers/models} (2026-09-14) \\
Gemini 3.8 Flash & \texttt{gemini-3.8-flash} & 2026-09-10 & 2026-03-31 & published & \url{https://deepmind.google/models/model-cards/gemini-3-8-flash/} (date not recorded) \\
Claude Opus 5 & \texttt{claude-opus-5} & 2026-09-14 & 2026-05-31 & published & \url{https://platform.claude.com/docs/en/models/opus-5/overview} (date not recorded) \\
\bottomrule
\end{tabular}
}

\caption{\textbf{Knowledge cutoffs of the 19 evaluated API models.} \emph{Queried} is the day the calls ran, read off the frozen predictions. $^{*}$No cutoff is published, so the release date stands as an upper bound. $^{\dagger}$The date is published for the Gemini 3 family rather than for this model, so \emph{Read from} gives provenance in place of a URL.}
\label{tab:cutoffs}
\end{table}

These are the dates providers published at the time of evaluation, and they are estimates.  Providers disagree with themselves, publish separate ``reliable knowledge'' and ``training data'' dates for the same weights, and revise them without notice.  A cutoff is a coverage curve over months rather than a single date.

Results in the test set were submitted in 2026, but models may have met the protocols, press releases or scientific discussion during pretraining.  We cannot fully quantify that exposure.  It is the \emph{surrogate that implies the result} row of Table~\ref{tab:leakage}, and it is why the evaluation measures prediction from a record already in flight and not prognosis from the design alone (Section~\ref{sec:discussion}).

\subsection{What the Field Caps Cost}
\label{app:truncation}

Section~\ref{sec:approach} caps five prompt fields, eligibility criteria at 1{,}000 characters, the brief summary at 2{,}000, the detailed description at 3{,}000, the arm-group block at 800 and the outcome description at 600.  At least one field is cut in 85.9\% of test prompts and the outcome description in 82\%, and test prompts run 2{,}837 to 12{,}631 characters with a median of 6{,}041.  This is the experiment that measures what the caps cost.

\paragraph{Design.} We sampled \TruncN\ comparisons from the rows carrying two or more capped fields, restored each capped field to its full text from AACT, and scored every comparison twice with the same model, the same system prompt and temperature zero.  The restoration is a splice.  The comparison block, the arm groups, the outcome and the field ordering stay byte-identical, so the only difference between the two conditions is the text the cap removed.  Restored text passes through the same post-hoc sentence excision as the original, or the experiment would measure leakage rather than truncation.  The sample is drawn from the most heavily capped rows, so the measured difference should overstate the average effect over the cohort rather than estimate it.

\paragraph{Result.} Restored prompts are \TruncGrowth$\times$ longer at the median.  Claude~Opus~5 scores \TruncOpusCapped\ capped against \TruncOpusFull\ restored, a paired difference of \TruncOpusDelta\ with a 95\% interval of \TruncOpusCI. Gemini~3.8~Flash scores \TruncGeminiCapped\ against \TruncGeminiFull, a difference of \TruncGeminiDelta\ \TruncGeminiCI.  Neither interval excludes zero.  Opus changes its answer on \TruncOpusFlip\ of the \TruncN\ comparisons and Gemini on \TruncGeminiFlip, and in both cases the changes go in both directions and largely cancel.

\paragraph{What it does not show.} Two models, one sampling scheme, and intervals that reach \TruncBound\ accuracy rather than a demonstration of equality.  A model that reasons over eligibility text more aggressively than these two could lose more.  The numbers in Table~\ref{tab:main_results} were produced under the caps and are comparable only with runs that keep them.

\section{Robustness of the Baseline Comparison}
\label{app:robustness}

Two checks sit behind the claims of Section~\ref{sec:rankings}.  The first replaces a comparison of intervals with a comparison of the difference.  The second asks how much of the ordering is an artifact of which trials happen to contribute the most rows.  Both run on the predictions already scored, so neither requires re-querying any model.

\subsection{Each Model Against the Baseline, Paired}
\label{app:paired}

A model whose own interval lies above the baseline's point estimate has not been shown to beat the baseline.  The baseline has an interval too, and both are scored on the same trials, so their errors are correlated and the two marginal intervals overstate the uncertainty of the difference.

Table~\ref{tab:paired_baseline} resamples trials and scores the model and the baseline on the same resampled trials, then reports the interval of the difference.  The pairing is what makes the comparison tight.  Where the unpaired reading left most of the field undecided, \NPairedWin\ models separate from the baseline and \NPairedLose\ falls behind it.

The interval on any single row of Table~\ref{tab:paired_baseline} is a nominal 95\% interval.  Across the family of \NModels\ contrasts, \NPairedWinHolm\ survive a Holm correction on the bootstrap p-values, and the table reports both counts.  The three that survive are the three largest margins, and the lower bounds of the three that do not are all within 0.01 of zero.

Table~\ref{tab:paired_baseline} also repeats every contrast with \BiggestTrialId\ removed, the trial contributing \BiggestTrialRows\ of the \NTest\ comparisons.  Removing it does not weaken the result: \NPairedWinDrop\ models separate from the baseline without that trial against \NPairedWin\ with it, and every model that separated on the full cohort separates on the reduced one.  Removing it raises the count because the trial is heavily negative and the baseline reads it well, so its presence flatters the baseline, not the models.

\begin{table}[htbp]
\caption{\textbf{Every model against the trained baseline, paired.}  Difference in macro-$F_1$ from TF-IDF + LightGBM, with a 95\% interval from a trial-clustered bootstrap in which both models are scored on the same resampled trials.  \emph{Separated} reads \emph{ahead} or \emph{behind} where that interval excludes zero.  Per-model values for the drop-largest-trial cohort are in the released \texttt{14\_paired\_vs\_baseline.csv} (Appendix~\ref{app:paired}).}
\label{tab:paired_baseline}
\centering\small
\begin{tabular}{@{}lcccc@{}}
\toprule
Model & $\Delta$ macro-$F_1$ & 95\% CI & Separated & Holm $p$ \\
\midrule
\textbf{Claude Opus 5} & $+0.095$ & $[+0.058, +0.139]$ & ahead & \textbf{$0.013$} \\
\textbf{Gemini 3.8 Flash} & $+0.080$ & $[+0.045, +0.122]$ & ahead & \textbf{$0.013$} \\
\textbf{Grok 4.6} & $+0.075$ & $[+0.043, +0.113]$ & ahead & \textbf{$0.013$} \\
\textbf{GPT-5.5} & $+0.065$ & $[+0.007, +0.123]$ & ahead & $0.588$ \\
\textbf{GPT-5.2} & $+0.040$ & $[+0.010, +0.077]$ & ahead & $0.264$ \\
\textbf{Grok 4.5} & $+0.036$ & $[+0.003, +0.073]$ & ahead & $0.588$ \\
GPT-5 & $+0.025$ & $[-0.009, +0.063]$ & -- & $1.000$ \\
GPT-5 Mini & $+0.025$ & $[-0.007, +0.063]$ & -- & $1.000$ \\
o3 & $+0.019$ & $[-0.031, +0.070]$ & -- & $1.000$ \\
LFM2.5-2.6B & $+0.011$ & $[-0.019, +0.038]$ & -- & $1.000$ \\
Qwen3-4B & $+0.009$ & $[-0.031, +0.056]$ & -- & $1.000$ \\
o4-mini & $+0.004$ & $[-0.029, +0.042]$ & -- & $1.000$ \\
Qwen3-8B & $+0.004$ & $[-0.044, +0.051]$ & -- & $1.000$ \\
Claude Sonnet 5 & $+0.003$ & $[-0.079, +0.084]$ & -- & $1.000$ \\
Claude Opus 4.8 & $-0.003$ & $[-0.109, +0.099]$ & -- & $1.000$ \\
Gemini 3.1 Pro & $-0.007$ & $[-0.122, +0.097]$ & -- & $1.000$ \\
Qwen3-1.7B & $-0.009$ & $[-0.046, +0.028]$ & -- & $1.000$ \\
Kimi K2 Thinking & $-0.012$ & $[-0.062, +0.042]$ & -- & $1.000$ \\
Kimi K2.5 & $-0.018$ & $[-0.073, +0.036]$ & -- & $1.000$ \\
Claude Sonnet 4.6 & $-0.021$ & $[-0.098, +0.059]$ & -- & $1.000$ \\
Claude Opus 4.6 & $-0.031$ & $[-0.118, +0.053]$ & -- & $1.000$ \\
LFM2.5-1.2B & $-0.038$ & $[-0.085, +0.011]$ & -- & $1.000$ \\
\textbf{GPT-4.1 Mini} & $-0.046$ & $[-0.092, -0.003]$ & behind & $0.665$ \\
DeepSeek V3.2 & $-0.091$ & $[-0.198, +0.005]$ & -- & $1.000$ \\
Qwen3-0.6B & $-0.101$ & $[-0.255, +0.027]$ & -- & $1.000$ \\
\bottomrule
\end{tabular}
\end{table}

\subsection{How Much the Ordering Depends on Trial Weighting}
\label{app:trial_weight}

The scored cohort is \NTest\ comparisons from \NTrials\ trials, which is a mean of three comparisons per trial but a long tail.  \BiggestTrialId\ alone contributes \BiggestTrialRows\ rows, \BiggestTrialShare\% of the cohort.  The clustered bootstrap of Section~\ref{sec:approach} accounts for the dependence among rows of one trial.  It does not change how much that trial counts, and a model that reads one large trial well carries the benefit into every number we report.

Table~\ref{tab:trial_weight} rescores every model two further ways.  The first drops the largest trial outright.  The second scores each trial on its own and averages over trials with equal weight, so a trial contributing one comparison counts as much as one contributing \BiggestTrialRows.

Claude~Opus~5 is first under all three.  Below it the ordering is not stable. Models move by up to \TrialWeightShiftDrop\ places when one trial of \NTrials\ is removed, and by up to \TrialWeightShiftEqual\ under equal trial weight, with rank correlations of \TrialWeightSpearDrop\ and \TrialWeightSpearEqual\ against the reported order.  The two reweightings disagree with each other as well as with the headline, which is what we would expect if the middle of the table is not separated by this cohort.

Equal trial weight moves scores in both directions, down for \TrialWeightDown\ models by at most \TrialWeightMaxFall\ and up for \TrialWeightUp\ by at most \TrialWeightMaxRise, so it is not a uniform penalty.  Most trials carry few comparisons and a macro-$F_1$ computed on three rows is noisy, which is why that column is informative about order rather than about level.

\begin{table}[htbp]
\caption{\textbf{The leader is stable under reweighting and the rest of the order is not.}  Macro-$F_1$ as reported, then with the largest trial (NCT05750459, 138 of the \NTest\ comparisons) removed, then with each trial scored on its own and the trials averaged with equal weight.  Claude Opus 5 is first under all three.  Appendix~\ref{app:trial_weight} gives the rank shifts below it.}
\label{tab:trial_weight}
\centering\small
\begin{tabular}{@{}lccc@{}}
\toprule
Model & Macro-$F_1$ & Largest trial dropped & Equal trial weight \\
\midrule
Claude Opus 5 & 0.844 & 0.838 & 0.814 \\
Gemini 3.8 Flash & 0.829 & 0.823 & 0.782 \\
Grok 4.6 & 0.824 & 0.820 & 0.790 \\
GPT-5.5 & 0.815 & 0.832 & 0.799 \\
GPT-5.2 & 0.790 & 0.781 & 0.744 \\
Grok 4.5 & 0.785 & 0.780 & 0.748 \\
GPT-5 & 0.775 & 0.767 & 0.725 \\
GPT-5 Mini & 0.775 & 0.766 & 0.729 \\
o3 & 0.769 & 0.778 & 0.732 \\
LFM2.5-2.6B & 0.761 & 0.744 & 0.710 \\
Qwen3-4B & 0.759 & 0.759 & 0.703 \\
o4-mini & 0.754 & 0.752 & 0.702 \\
Qwen3-8B & 0.753 & 0.762 & 0.719 \\
Claude Sonnet 5 & 0.752 & 0.786 & 0.751 \\
Claude Opus 4.8 & 0.747 & 0.795 & 0.777 \\
Gemini 3.1 Pro & 0.743 & 0.798 & 0.759 \\
Qwen3-1.7B & 0.741 & 0.734 & 0.701 \\
Kimi K2 Thinking & 0.738 & 0.749 & 0.714 \\
Kimi K2.5 & 0.732 & 0.746 & 0.717 \\
Claude Sonnet 4.6 & 0.729 & 0.755 & 0.710 \\
Claude Opus 4.6 & 0.719 & 0.753 & 0.726 \\
LFM2.5-1.2B & 0.712 & 0.711 & 0.668 \\
GPT-4.1 Mini & 0.704 & 0.683 & 0.654 \\
DeepSeek V3.2 & 0.658 & 0.708 & 0.679 \\
Qwen3-0.6B & 0.649 & 0.730 & 0.683 \\
\bottomrule
\end{tabular}
\end{table}

\section{Failure Modes in Full}
\label{app:failures}

Section~\ref{sec:failure_modes} reports that the field's shared errors are mostly missed successes, that models disagree about which error to make, and that the strata where successes go missing are uneven.  This appendix gives the per-model split behind the first two claims, the full stratum table behind the third, the reason that table is conditioned on the label, the test that respects the clustering of comparisons within trials, and two checks on whether the label rung is doing the separating.

\paragraph{Why the rate is conditioned on the label.} The hard set is \HardPositive\ positive, so a stratum's raw hard rate mixes how often the field misses that stratum's successes with how many successes the stratum has.  Reading difficulty off that rate is the composition error of Sections~\ref{sec:stratum_failure} and~\ref{sec:context_strata}, applied to the hard set instead of to accuracy.  \WorstStratum\ and \BestStratum\ show what it costs: their raw rates are \WorstStratumRaw\% and \BestStratumRaw\%, a few points apart, while the field misses \WorstStratumMiss\% of the \WorstStratumN\ successes in the first and \BestStratumMiss\% of the \BestStratumN\ in the second.  The raw rate puts them side by side and the conditioned rate puts them at opposite ends of the table.

The conditioned column is about missed successes and says nothing about the other error.  \BestStratum\ makes that visible: none of its \BestStratumN\ successes is hard, and \BestStratumHardNeg\ of its \BestStratumNeg\ failures are, which is the field agreeing on a false alarm.  A mostly negative stratum can carry hard rows; they are the errors this table does not count. Tested on the raw rate under the same randomization test, \NStrataSigRaw\ of the \NStrataTested\ strata depart from the cohort under Holm, against \NStrataSig\ once the label is held fixed.  The two rates answer different questions: the conditioned one is about missed successes, the raw one about the whole stratum.

\begin{table}[htbp]
\caption{\textbf{Which way each model is wrong.}  Errors on the \NTest\ scored comparisons, split into successes called failures and failures called successes, with the share of errors that are missed successes.  The last column counts the \NHard\ hard comparisons the model misses.  A success is a registered statistical test clearing $\alpha = 0.05$ ($y = 1$), not clinical efficacy, regulatory approval or trial-level advancement (Section~\ref{sec:formal}).}
\label{tab:failure_split}
\centering\small
\begin{tabular}{@{}lrrrrr@{}}
\toprule
Model & Errors & Missed succ. & False alarms & Share missed & Hard missed \\
\midrule
Claude Opus 5 & 168 & 108 & 60 & 0.643 & 73 \\
Gemini 3.8 Flash & 183 & 123 & 60 & 0.672 & 76 \\
Grok 4.6 & 187 & 133 & 54 & 0.711 & 83 \\
GPT-5.5 & 204 & 102 & 102 & 0.500 & 81 \\
GPT-5.2 & 218 & 171 & 47 & 0.784 & 84 \\
Grok 4.5 & 232 & 140 & 92 & 0.603 & 83 \\
GPT-5 Mini & 236 & 172 & 64 & 0.729 & 84 \\
GPT-5 & 236 & 171 & 65 & 0.725 & 87 \\
o3 & 255 & 126 & 129 & 0.494 & 87 \\
o4-mini & 260 & 178 & 82 & 0.685 & 88 \\
Qwen3-4B & 263 & 145 & 118 & 0.551 & 81 \\
LFM2.5-2.6B & 264 & 127 & 137 & 0.481 & 75 \\
Qwen3-8B & 268 & 151 & 117 & 0.563 & 81 \\
Claude Sonnet 5 & 279 & 102 & 177 & 0.366 & 78 \\
Qwen3-1.7B & 285 & 146 & 139 & 0.512 & 76 \\
Kimi K2 Thinking & 288 & 146 & 142 & 0.507 & 85 \\
Claude Opus 4.8 & 289 & 74 & 215 & 0.256 & 74 \\
Kimi K2.5 & 292 & 162 & 130 & 0.555 & 83 \\
Gemini 3.1 Pro & 293 & 74 & 219 & 0.253 & 79 \\
LFM2.5-1.2B & 302 & 206 & 96 & 0.682 & 72 \\
Claude Sonnet 4.6 & 308 & 93 & 215 & 0.302 & 77 \\
Claude Opus 4.6 & 313 & 141 & 172 & 0.450 & 81 \\
GPT-4.1 Mini & 335 & 118 & 217 & 0.352 & 71 \\
DeepSeek V3.2 & 392 & 76 & 316 & 0.194 & 77 \\
Qwen3-0.6B & 399 & 138 & 261 & 0.346 & 74 \\
\bottomrule
\end{tabular}
\end{table}

Table~\ref{tab:failure_split} splits each model's errors.  \NFalseAlarmLean\ of the \NModels\ make more false alarms than they miss successes, so the aggregate direction is a property of the rows the field shares, not of every model.  The last column is close to flat: every model misses between \HardMissedMin\ and \HardMissedMax\ of the \NHard\ hard comparisons, the models with the fewest errors included.

Across the field, macro-$F_1$ moves with the share of a model's errors that are missed successes at \MissedShareCorr, and against how often a model answers \emph{yes} at \SayYesCorr.  Both are computed over the \NModels\ models on the scored cohort, and neither says that caution is itself a virtue.  The leading models answer \emph{yes} at about the base rate and the weakest answer well above it (Section~\ref{sec:failure_modes}), so what the pairing penalizes is over-prediction of success.  A reader who wants a model that errs the other way should read the operating point in Figure~\ref{fig:recall_tradeoff} rather than the ranking.

\begin{table}[htbp]
\caption{\textbf{Every stratum tested, with the trials behind it.}  All 32 strata holding at least 40 comparisons and 20 successes, sorted by the share of their successes the field misses.  \emph{Trials} is how many trials those successes come from.  \emph{Missed} is the share, \emph{Rest} the same share over the other positive comparisons, and \emph{Holm $p$} the trial-level randomization test of the difference.  \emph{Adj.\ $p$} repeats that test on a contrast standardized to the cohort's mix of exact and censored p-values; it is undefined for the label-source strata, which are that mix.  \emph{Raw} is the unconditioned share of the stratum that is hard, against \HardShare\% across the cohort.  Bold marks the \NStrataSig\ strata surviving the correction.}
\label{tab:failure_strata_full}
\centering\footnotesize\setlength{\tabcolsep}{3.5pt}
\begin{tabular}{@{}llrrrrrrrrr@{}}
\toprule
Stratifier & Stratum & $n$ & Pos. & Succ. & Trials & Missed & Rest & Holm $p$ & Adj.\ $p$ & Raw \\
\midrule
Disease area & Psychiatry & 97 & 0.30 & 29 & 12 & 55\% & 12\% & $0.056$ & $0.307$ & 16.5\% \\
Control & Placebo comparator & 206 & 0.39 & 80 & 55 & \textbf{35\%} & 11\% & $\mathbf{0.002}$ & $0.012$ & 15.0\% \\
Disease area & Cardiovascular & 46 & 0.43 & 20 & 13 & 35\% & 14\% & $1.000$ & $0.957$ & 15.2\% \\
Sponsor & OTHER & 321 & 0.27 & 87 & 37 & \textbf{34\%} & 10\% & $\mathbf{0.041}$ & $0.110$ & 9.7\% \\
Label source & exact p & 760 & 0.22 & 169 & 103 & \textbf{33\%} & 4\% & $\mathbf{<0.001}$ & -- & 9.7\% \\
Phase & Phase 2 & 412 & 0.30 & 124 & 61 & \textbf{31\%} & 9\% & $\mathbf{0.008}$ & $0.112$ & 10.2\% \\
Drug class & Small molecule & 362 & 0.21 & 76 & 46 & 28\% & 12\% & $0.443$ & $0.501$ & 6.6\% \\
Disease area & Neurology & 110 & 0.35 & 38 & 19 & 24\% & 14\% & $1.000$ & $1.000$ & 8.2\% \\
Label source & interval & 113 & 0.23 & 26 & 15 & 23\% & 14\% & $1.000$ & -- & 6.2\% \\
Disease area & Oncology & 160 & 0.36 & 58 & 39 & 19\% & 14\% & $1.000$ & $1.000$ & 8.8\% \\
Comparison & Vs placebo & 476 & 0.47 & 226 & 122 & 19\% & 11\% & $1.000$ & $0.790$ & 10.1\% \\
Drug class & Unmapped & 213 & 0.52 & 110 & 49 & 15\% & 15\% & $1.000$ & $1.000$ & 9.4\% \\
Intervention & Drug & 977 & 0.39 & 384 & 199 & 14\% & 17\% & $1.000$ & $1.000$ & 7.8\% \\
Intervention & Biological & 123 & 0.51 & 63 & 10 & 14\% & 15\% & $1.000$ & $1.000$ & 7.3\% \\
Control & Experimental & 289 & 0.42 & 122 & 57 & 14\% & 15\% & $1.000$ & $1.000$ & 8.3\% \\
Control & Active comparator & 163 & 0.46 & 75 & 31 & 13\% & 15\% & $1.000$ & $1.000$ & 8.0\% \\
Drug class & Monoclonal antibody & 140 & 0.49 & 69 & 36 & 13\% & 15\% & $1.000$ & $1.000$ & 9.3\% \\
Comparison & Single group & 264 & 0.23 & 62 & 26 & 11\% & 15\% & $1.000$ & $1.000$ & 3.8\% \\
Comparison & Drug vs drug & 215 & 0.51 & 110 & 39 & 11\% & 16\% & $1.000$ & $1.000$ & 9.8\% \\
Disease area & Unmapped & 102 & 0.47 & 48 & 15 & 10\% & 15\% & $1.000$ & $1.000$ & 5.9\% \\
Sponsor & Industry & 641 & 0.55 & 352 & 169 & \textbf{10\%} & 32\% & $\mathbf{0.028}$ & $0.084$ & 8.1\% \\
Phase & Phase 4 & 239 & 0.19 & 45 & 18 & 9\% & 15\% & $1.000$ & $1.000$ & 2.9\% \\
Comparison & Add on vs backbone & 78 & 0.36 & 28 & 13 & 7\% & 15\% & $1.000$ & $1.000$ & 3.8\% \\
Disease area & Immunology & 167 & 0.44 & 74 & 41 & 7\% & 16\% & $1.000$ & $1.000$ & 9.0\% \\
Drug class & Named agent unclassified & 133 & 0.57 & 76 & 31 & 7\% & 16\% & $1.000$ & $1.000$ & 3.8\% \\
Phase & Phase 3 & 356 & 0.72 & 255 & 115 & \textbf{5\%} & 26\% & $\mathbf{<0.001}$ & $0.242$ & 7.6\% \\
Drug class & Peptide protein & 50 & 0.74 & 37 & 19 & 5\% & 16\% & $1.000$ & $1.000$ & 6.0\% \\
Label source & bounded p & 274 & 0.96 & 264 & 121 & \textbf{3\%} & 31\% & $\mathbf{<0.001}$ & -- & 2.9\% \\
Disease area & Metabolic & 80 & 0.76 & 61 & 25 & 2\% & 17\% & $1.000$ & $1.000$ & 3.8\% \\
Disease area & Infectious disease & 260 & 0.26 & 67 & 12 & 1\% & 17\% & $1.000$ & $1.000$ & 0.4\% \\
Drug class & Vaccine & 51 & 0.65 & 33 & 3 & 0\% & 16\% & $1.000$ & $1.000$ & 0.0\% \\
Drug class & Steroid & 54 & 0.43 & 23 & 13 & 0\% & 16\% & $1.000$ & $1.000$ & 14.8\% \\
\bottomrule
\end{tabular}
\end{table}

\begin{table}[htbp]
\caption{\textbf{The same strata on exact-p successes only.}  The \NExactPos\ successes labeled from a reported numeric p-value, from \NExactPosTrials\ trials, which the field misses at \ExactMiss\% against \BoundedMiss\% for the \NBoundedPos\ labeled from a censored one.  All \NStrataTestedExact\ strata holding at least \MinStratumPos\ such successes are listed; the label-source stratifier is omitted because the restriction is a cut on it.  Columns are as in Table~\ref{tab:failure_strata_full}, with the unadjusted and Holm-corrected randomization $p$.  \NStrataSigExact\ survive the correction.}
\label{tab:failure_strata_exact}
\centering\footnotesize
\begin{tabular}{@{}llrrrrr@{}}
\toprule
Stratifier & Stratum & Succ. & Trials & Missed & $p$ & Holm $p$ \\
\midrule
Disease area & Psychiatry & 21 & 9 & 67\% & $0.021$ & $0.405$ \\
Control & Placebo comparator & 43 & 30 & 53\% & $0.013$ & $0.267$ \\
Phase & Phase 2 & 66 & 37 & 47\% & $0.030$ & $0.543$ \\
Sponsor & OTHER & 57 & 25 & 44\% & $0.174$ & $1.000$ \\
Comparison & Vs placebo & 83 & 57 & 40\% & $0.192$ & $1.000$ \\
Drug class & Unmapped & 41 & 24 & 39\% & $0.509$ & $1.000$ \\
Comparison & Drug vs drug & 29 & 18 & 38\% & $0.661$ & $1.000$ \\
Disease area & Neurology & 24 & 9 & 38\% & $0.756$ & $1.000$ \\
Control & Experimental & 33 & 21 & 33\% & $0.950$ & $1.000$ \\
Drug class & Small molecule & 41 & 28 & 32\% & $0.922$ & $1.000$ \\
Intervention & Drug & 144 & 93 & 29\% & $0.193$ & $1.000$ \\
Control & Active comparator & 35 & 22 & 29\% & $0.715$ & $1.000$ \\
Sponsor & Industry & 99 & 71 & 28\% & $0.383$ & $1.000$ \\
Drug class & Named agent unclassified & 20 & 13 & 25\% & $0.603$ & $1.000$ \\
Disease area & Oncology & 33 & 25 & 24\% & $0.416$ & $1.000$ \\
Phase & Phase 3 & 56 & 42 & 21\% & $0.129$ & $1.000$ \\
Drug class & Monoclonal antibody & 24 & 19 & 21\% & $0.330$ & $1.000$ \\
Comparison & Single group & 34 & 12 & 18\% & $0.277$ & $1.000$ \\
Disease area & Immunology & 20 & 17 & 15\% & $0.167$ & $1.000$ \\
Phase & Phase 4 & 29 & 12 & 10\% & $0.098$ & $1.000$ \\
\bottomrule
\end{tabular}
\end{table}

Table~\ref{tab:failure_strata_full} lists every stratum tested, not only the \NStrataSig\ that survive correction, and carries the raw rate beside the conditioned one for each.  A stratum is tested when it holds at least \MinStratumN\ comparisons and \MinStratumPos\ successes, since a share read off fewer successes than that is noise.  \NStrataUntested\ strata clear the first threshold and not the second, and they are released in the CSV rather than tested here.  One of them is the NIH sponsor class, almost all of whose comparisons are failures.  Its low raw hard rate said what that mix was and nothing about how hard the stratum is.

Of the \NStrataSig\ that survive, \NStrataSigAbove\ sit above the cohort rate of \BaseMiss\% and \NStrataSigBelow\ below it, so the correction is not selecting one tail.

\paragraph{The test.} Comparisons from one trial are not independent evidence: a trial contributes every endpoint and every arm grouping it registers, and \NPositives\ successes in this cohort come from \NPositiveTrials\ trials, with one trial carrying \MaxPosPerTrial.  A per-cell exact test counts those as \NPositives\ independent observations and a Holm correction does not repair it, since Holm addresses the multiplicity of the search and not the dependence inside a cell. We therefore compare each stratum with all \emph{other} positive comparisons under a randomization null drawn over \NPermDraws\ draws that reassigns whole trials, and correct across the \NStrataTested\ strata as before.  That null assumes a stratum is a property of the trial.  It is for phase, sponsor and disease area, and nearly so for the design strata, where \PlaceboMixedTrials\ of the \NPositiveTrials\ trials contributing successes carry more than one value.  It is not for the three label-source strata: the rung is a property of the analysis, and \TierMixedTrials\ trials carry successes read by more than one rung.  For those three the permutation is approximate and their $p$-values should be read as indicative.  The cost of ignoring the clustering is visible in one number: \WorstStratum\ reaches $p = \WorstStratumFisherHolm$ under the exact test and $p = \WorstStratumHolm$ under this one.  We chose a randomization null over a trial bootstrap because the bootstrap cannot resample past the trials a small stratum has, and it returned $p = 0.0001$ for a stratum whose 33 successes come from three trials and contain no hard row at all.

\paragraph{Two strata are called placebo, and they disagree.} Table~\ref{tab:failure_strata_full} carries both, and only the narrower one departs from the cohort.  They are built from different fields. \emph{Placebo comparator} is the arm-group type the registry records, matched to the arms the analysis names, and holds \PlaceboNarrowN\ comparisons. \emph{Vs placebo} is a keyword on one side of the comparison title and holds \PlaceboBroadN.  \PlaceboBothN\ comparisons are in both.  Of the \PlaceboBroadOnlyN\ that the keyword adds, \PlaceboBroadOnlyExp\ sit on arms the registry types as experimental, which is what a double-dummy design looks like from the title: a placebo appears in the name of an active arm.  The keyword stratum therefore mixes placebo-controlled comparisons with active-controlled ones that mention a placebo, and we report the registry's own classification.  We did not choose between them after seeing the result; both are in the table.

\paragraph{Is it the label rung?} Successes labeled from a bound are missed at \BoundedMiss\% against \ExactMiss\% for those carrying an exact p-value, and they are \BoundedShareOfPos\% of all successes in the cohort.  A stratum's mix of label sources therefore moves its missed-success rate on its own, which is the composition error of this section applied one level down.  A reported bound does not measure an effect size \citep{wasserstein2016asa}, so what this controls for is the reporting convention, not the size of the effects.  Two checks.  Restricting the whole table to the \NExactPos\ exact-p successes (Table~\ref{tab:failure_strata_exact}) leaves \NStrataTestedExact\ strata testable, of which \NStrataSigExactNominal\ reach a nominal $0.05$ and \NStrataSigExact\ survive Holm; the ordering is largely preserved (rank correlation \ExactRankCorr\ with the full table), so the restriction costs power rather than reversing the picture.  Standardizing the contrast on the rung instead leaves \NStrataSigAdj\ of \NStrataTestedAdj\ strata surviving, \TopAdjStratum, at $p = \TopSigStratumAdjHolm$.  \WorstStratum\ reaches $p = \WorstStratumAdjHolm$ there and \WorstStratumExactMiss\% of its \WorstStratumExactN\ exact-p successes are missed, still the steepest descriptive contrast in the table and still not separated from the cohort by this test.

The released \texttt{22\_failure\_modes.csv} carries both tables in full.  Every stratum has its hard count, the trials behind its successes and its lift over the cohort rate, and the \NStrataTested\ that were tested also carry the uncorrected $p$, the raw-rate $p$, the exact-p $p$ and the tier-standardized $p$ beside their corrected values.

\section{Test Set Characteristics}
\label{app:test_set_details}

The recent end of the test window (Section~\ref{sec:dataset}) is an incomplete and non-random sample of what sponsors submitted, which is a property of the registry rather than a choice.  A result becomes visible only once ClinicalTrials.gov completes its quality review, a median of 57~days on submissions since January~2025.  Re-reading the registry on 17~September~2026, ten days after the 7~September snapshot the rest of the paper uses, 76.6\% of the results submitted in July and 68.3\% of those submitted in August had been posted by snapshot time, against 93--99\% for January through June.  What the end of the window shows is the fast-review subset of it, and the ``By quarter'' note in Appendix~\ref{app:temporal} reports what that does to the last quarter.

The window is not free of model exposure.  Of the twelve API models whose cutoff precedes it, ten are vendor-published and two (DeepSeek~V3.2, Kimi~K2~Thinking) rest on a release-date proxy we substitute where the provider publishes no cutoff.  Section~\ref{sec:knowledge_cutoff} measures what the exposure of the other seven is worth.

\subsection{Dataset Statistics}
\label{app:test_set_stats}

Table~\ref{tab:test_set_composition} gives the test set by unit and Table~\ref{tab:label_methods} by the method that produced each label.

\begin{table}[htbp]
\centering
\caption{Test set composition.  Each row is one comparison, a single registered analysis identified by its
  \texttt{outcome\_analysis\_id} (Section~\ref{sec:formal}).  Trials are counted at the \texttt{nct\_id} level, and a single trial may contribute multiple comparisons. }
\label{tab:test_set_composition}
\begin{tabular}{lrrr}
\toprule
\textbf{Stratum} & \textbf{Trials} & \textbf{Comparisons} & \textbf{Positive} \\
\midrule
Early Phase 1 & 5 & 20 & 0.300 \\
Phase 1 & 13 & 49 & 0.327 \\
Phase 1/2 & 8 & 28 & 0.107 \\
Phase 2 & 143 & 412 & 0.301 \\
Phase 2/3 & 18 & 43 & 0.233 \\
Phase 3 & 162 & 356 & 0.716 \\
Phase 4 & 34 & 239 & 0.188 \\
\midrule
\textbf{Total} & \textbf{383} & \textbf{1{,}147} & \textbf{0.400} \\
\bottomrule
\end{tabular}

\end{table}

\noindent
The scored cohort is 40.0\,\% positive.  On the full labeled test set, which adds the unphased comparisons of Appendix~\ref{app:unphased}, it is 895 of \NTestFull, or 42.9\,\%.  In 264 of the scored comparisons (23.0\,\%) the trial arm structure has \texttt{n\_groups}\,=\,1, a single-arm study or a pre--post design, so the model predicts significance with no explicit comparator group.

\subsection{Label Method Distribution}
\label{app:label_methods}

\begin{table}[htbp]
\centering
\caption{Label assignment methods in the test set. \emph{Stratum} is the rung of the label ladder of Section~\ref{sec:formal} that decided the row, $S_{1}$ for an exact reported $p$-value, $S_{2}$ for a reported bound and $S_{3}$ for a confidence interval that excludes the null. \emph{Positive rate} is the fraction of comparisons with a significant label within each method. }
\label{tab:label_methods}
\begin{tabular}{llrrr}
\toprule
\textbf{Stratum} & \textbf{Label source} & \textbf{$N$} & \textbf{\%} & \textbf{Positive} \\
\midrule
$S_{1}$ & Reported $p$-value (exact) & 760 & 66.3 & 0.222 \\
$S_{2}$ & Reported $p$-value (censored\textsuperscript{a}) & 274 & 23.9 & 0.964 \\
\cmidrule(lr){1-5}
  & \emph{$S_{1}+S_{2}$ subtotal} & 1{,}034 & 90.1 & 0.419 \\
\midrule
$S_{3}$ & CI-derived & 113 & 9.9 & 0.230 \\
\midrule
\multicolumn{2}{l}{\textbf{Total}} & \textbf{1{,}147} & \textbf{100.0} & \textbf{0.400} \\
\bottomrule
\end{tabular}

\par\vspace{3pt}
\begin{minipage}{0.82\linewidth}
\footnotesize\textsuperscript{a}~A \emph{censored} $p$-value is one reported as
an inequality (\texttt{<0.05}, \texttt{>0.05}) instead of an exact numeric value.  The inequality is enough to fix the significant/not-significant label without the exact $p$.
\end{minipage}
\end{table}

\noindent
The two p-value strata $S_{1}$ and $S_{2}$ share a labeling rule ($p < 0.05 \Rightarrow$ significant) but have sharply different positive rates, \PropPiOne\ for exact $p$-values against \PropPiTwo\ for censored bounds.  Sponsors write ``$p < 0.001$'' almost exclusively when the result is unambiguous, so the bounded-$p$ stratum is nearly all-positive.  Their combined rate of 0.419 is a mixture of these two populations and should not be used as a baseline for either, which is why the paper uses the stratum-specific baselines (\PropAccOne\ and \PropAccTwo) instead.  Section~\ref{sec:stratum_failure} analyses the composition effect.

\section{The Unphased Cohort}
\label{app:unphased}

Section~\ref{sec:experiments} scores every model on the \NTest\ comparisons whose trial records a development phase.  This appendix reports the \NUnphased\ it sets aside.  They are not a residual but a different population, 46.5\% positive against \TestPositive\ for the phased rows, where a constant answer scores \UnphasedConstant\ rather than \PropPool.

\begin{table}[htbp]
\caption{\textbf{The leaderboard on the comparisons the main tables set aside.}  The 938 comparisons whose trial records no phase, which the registry leaves blank for interventional trials running no phased drug program (473 behavioral, 275 device, 125 other, 65 in smaller categories).  They are a different population from the scored cohort, 46.5\% positive against 40.0\%, which is why they are reported here rather than pooled into Table~\ref{tab:main_results}.  Same metric, same trial-clustered interval, same models.}
\label{tab:unphased_leaderboard}
\centering\small
\begin{tabular}{@{}lccccc@{}}
\toprule
Model & macro-$F_1$ & 95\% CI & Acc. & MCC & Say-yes \\
\midrule
Claude Opus 4.8 & 0.727 & [0.675, 0.775] & 0.727 & 0.457 & 0.514 \\
Claude Opus 5 & 0.718 & [0.667, 0.770] & 0.722 & 0.439 & 0.421 \\
Claude Opus 4.6 & 0.717 & [0.664, 0.763] & 0.725 & 0.448 & 0.371 \\
GPT-5.5 & 0.694 & [0.636, 0.754] & 0.710 & 0.426 & 0.309 \\
Gemini 3.8 Flash & 0.690 & [0.632, 0.750] & 0.699 & 0.396 & 0.360 \\
Claude Sonnet 5 & 0.688 & [0.632, 0.747] & 0.698 & 0.394 & 0.353 \\
GPT-5 & 0.666 & [0.613, 0.715] & 0.679 & 0.356 & 0.334 \\
Claude Sonnet 4.6 & 0.665 & [0.604, 0.724] & 0.667 & 0.363 & 0.620 \\
Qwen3-4B$\dagger$ & 0.653 & [0.603, 0.701] & 0.675 & 0.355 & 0.283 \\
Grok 4.5 & 0.653 & [0.596, 0.706] & 0.671 & 0.341 & 0.308 \\
o3 & 0.651 & [0.602, 0.697] & 0.662 & 0.318 & 0.355 \\
Gemini 3.1 Pro & 0.650 & [0.594, 0.703] & 0.651 & 0.321 & 0.587 \\
Grok 4.6 & 0.628 & [0.576, 0.674] & 0.659 & 0.328 & 0.245 \\
Kimi K2 Thinking & 0.627 & [0.563, 0.676] & 0.657 & 0.322 & 0.252 \\
Qwen3-8B$\dagger$ & 0.614 & [0.522, 0.704] & 0.650 & 0.313 & 0.228 \\
Kimi K2.5 & 0.612 & [0.558, 0.655] & 0.645 & 0.297 & 0.242 \\
GPT-5 Mini & 0.605 & [0.548, 0.662] & 0.644 & 0.300 & 0.222 \\
GPT-5.2 & 0.578 & [0.516, 0.646] & 0.627 & 0.266 & 0.196 \\
o4-mini & 0.569 & [0.510, 0.630] & 0.625 & 0.268 & 0.177 \\
LFM2.5-2.6B$\dagger$ & 0.568 & [0.486, 0.657] & 0.611 & 0.221 & 0.221 \\
LFM2.5-1.2B$\dagger$ & 0.556 & [0.460, 0.652] & 0.607 & 0.215 & 0.197 \\
Qwen3-1.7B$\dagger$ & 0.551 & [0.457, 0.649] & 0.607 & 0.219 & 0.182 \\
Qwen3-0.6B$\dagger$ & 0.541 & [0.456, 0.624] & 0.582 & 0.150 & 0.235 \\
DeepSeek V3.2 & 0.521 & [0.466, 0.580] & 0.527 & 0.077 & 0.646 \\
GPT-4.1 Mini & 0.513 & [0.445, 0.585] & 0.528 & 0.037 & 0.359 \\
\midrule
Constant ``not significant'' & --- & --- & 0.535 & 0.000 & 0.000 \\
\bottomrule
\end{tabular}

\smallskip
{\footnotesize $\dagger$ fine-tuned locally.}
\end{table}

The reason to keep the two apart is that they do not rank the models the same way.  The Spearman correlation between the two orderings is \UnphasedSpearman\ across the \NModels\ models, positive but far from the near-identity one would need to treat either as a stand-in for the other.  \UnphasedClimber\ places \UnphasedClimberPhased\ on the phased cohort and \UnphasedClimberHere\ here, \UnphasedClimberMoveArt\ \UnphasedClimberMove-place move.  \UnphasedFaller\ places \UnphasedFallerPhased\ and \UnphasedFallerHere, \UnphasedFallerMove\ places the other way.  The leader changes too, since \PhasedLeader\ leads the phased cohort and \UnphasedLeader\ leads this one.

A benchmark drawn from the same registry on the same day, differing only in whether it admits trials without a phase code, would publish a different ordering from the same predictions, which is Equation~\eqref{eq:mixture} with both populations in view.

\section{Per-Phase and Pooled Leaderboards}
\label{app:per_phase}

Figure~\ref{fig:phase_performance} shows four models against four phases.  Table~\ref{tab:per_phase_leaderboard} below gives the whole field.

\begin{table}[htbp]
\caption{\textbf{Macro-$F_1$ within each development phase, every model.}  The four phases of Figure~\ref{fig:phase_performance}, with \texttt{EARLY\_PHASE1} folded into Phase~1 and each seamless combination assigned the later of its two stages.  Each phase carries its own majority baseline, given in the last row; those run from 0.664 to 0.812, so a column is comparable within itself and not across.  The four columns partition the scored cohort: the collapse resolves every registry code, so their supports sum to it and the final column repeats Table~\ref{tab:main_results}.}
\label{tab:per_phase_leaderboard}
\centering\footnotesize\setlength{\tabcolsep}{3pt}
\begin{tabular}{@{}lccccc@{}}
\toprule
Model & Phase 1 ($n{=}69$) & Phase 2 ($n{=}440$) & Phase 3 ($n{=}399$) & Phase 4 ($n{=}239$) & Scored \\
\midrule
Claude Opus 5 & 0.776 & 0.821 & 0.841 & 0.723 & 0.844 \\
Gemini 3.8 Flash & 0.649 & 0.794 & 0.848 & 0.740 & 0.829 \\
Grok 4.6 & 0.597 & 0.772 & 0.846 & 0.740 & 0.824 \\
GPT-5.5 & 0.675 & 0.811 & 0.843 & 0.633 & 0.815 \\
GPT-5.2 & 0.597 & 0.683 & 0.812 & 0.706 & 0.790 \\
Grok 4.5 & 0.617 & 0.704 & 0.823 & 0.665 & 0.785 \\
GPT-5 & 0.585 & 0.702 & 0.761 & 0.735 & 0.775 \\
GPT-5 Mini & 0.760 & 0.617 & 0.817 & 0.680 & 0.775 \\
o3 & 0.731 & 0.704 & 0.767 & 0.670 & 0.769 \\
LFM2.5-2.6B$\dagger$ & 0.544 & 0.683 & 0.748 & 0.685 & 0.761 \\
Qwen3-4B$\dagger$ & 0.629 & 0.719 & 0.743 & 0.631 & 0.759 \\
o4-mini & 0.612 & 0.659 & 0.756 & 0.667 & 0.754 \\
Qwen3-8B$\dagger$ & 0.668 & 0.713 & 0.756 & 0.594 & 0.753 \\
Claude Sonnet 5 & 0.678 & 0.761 & 0.787 & 0.565 & 0.752 \\
Claude Opus 4.8 & 0.673 & 0.784 & 0.800 & 0.486 & 0.747 \\
Gemini 3.1 Pro & 0.606 & 0.778 & 0.823 & 0.484 & 0.743 \\
Qwen3-1.7B$\dagger$ & 0.575 & 0.636 & 0.744 & 0.673 & 0.741 \\
Kimi K2 Thinking & 0.726 & 0.702 & 0.733 & 0.570 & 0.738 \\
Kimi K2.5 & 0.692 & 0.664 & 0.756 & 0.569 & 0.732 \\
Claude Sonnet 4.6 & 0.686 & 0.736 & 0.746 & 0.552 & 0.729 \\
Claude Opus 4.6 & 0.660 & 0.742 & 0.735 & 0.543 & 0.719 \\
LFM2.5-1.2B$\dagger$ & 0.358 & 0.663 & 0.710 & 0.680 & 0.712 \\
GPT-4.1 Mini & 0.692 & 0.603 & 0.653 & 0.662 & 0.704 \\
DeepSeek V3.2 & 0.603 & 0.678 & 0.695 & 0.398 & 0.658 \\
Qwen3-0.6B$\dagger$ & 0.404 & 0.686 & 0.732 & 0.330 & 0.649 \\
\midrule
Constant (majority), macro-$F_1$ & 0.405 & 0.416 & 0.399 & 0.448 & --- \\
\quad its accuracy & 0.681 & 0.711 & 0.664 & 0.812 & --- \\
\bottomrule
\end{tabular}

\smallskip
{\footnotesize $\dagger$ fine-tuned locally.  The model rows and the first constant row are macro-$F_1$; the second is the constant predictor's accuracy, which is the majority-class rate.}
\end{table}

The two rows at the foot of the table give the constant predictor twice, because the two metrics disagree sharply about it.  On macro-$F_1$, the metric the model rows report, the constant is weak everywhere and almost every model clears it, at 23 of \NModels\ in Phase~1, all \NModels\ in Phases~2 and~3, and 23 in Phase~4.  On accuracy the ordering inverts, because a constant answer collects the majority class.  Against the majority rates in the last row of the table, 25 of \NModels\ clear Phase~3, 24 clear Phase~2, 16 clear Phase~1 and only 6 clear Phase~4, where a post-approval trial rarely reports a significant primary result.  The same predictions rank four ways depending on what the constant is measured with, which says at least as much about how lopsided each phase is as about the stages of drug development.

Table~\ref{tab:full_leaderboard} scores the same models on the union of both cohorts, for readers comparing against benchmarks that draw no phase distinction.

\begin{table}[htbp]
\caption{\textbf{The leaderboard on the whole labeled test set.}  All 2{,}085 labeled comparisons, phased and unphased pooled.  We report this for comparability with benchmarks that draw no phase distinction, and not as the headline: it is a mixture of two populations with different positive rates (0.429 overall), so by Equation~\eqref{eq:mixture} it describes the mixture as much as the models.  Table~\ref{tab:main_results} and Table~\ref{tab:unphased_leaderboard} give the two halves.  Macro-$F_1$, its interval and the accuracy all score an abstention as wrong over every row, as Table~\ref{tab:main_results} does.  Say-yes is the share of all comparisons the model answered significant, so an abstention counts there as not-yes.}
\label{tab:full_leaderboard}
\centering\small
\begin{tabular}{@{}lcccc@{}}
\toprule
Model & macro-$F_1$ & 95\% CI & Acc. & Say-yes \\
\midrule
Claude Opus 5 & 0.787 & [0.751, 0.818] & 0.794 & 0.387 \\
Gemini 3.8 Flash & 0.766 & [0.723, 0.800] & 0.777 & 0.352 \\
GPT-5.5 & 0.761 & [0.722, 0.799] & 0.772 & 0.359 \\
Claude Opus 4.8 & 0.738 & [0.682, 0.784] & 0.739 & 0.519 \\
Grok 4.6 & 0.736 & [0.698, 0.772] & 0.757 & 0.290 \\
Grok 4.5 & 0.725 & [0.687, 0.761] & 0.741 & 0.335 \\
GPT-5 & 0.725 & [0.687, 0.759] & 0.742 & 0.319 \\
Claude Sonnet 5 & 0.724 & [0.675, 0.769] & 0.730 & 0.413 \\
Claude Opus 4.6 & 0.718 & [0.670, 0.760] & 0.726 & 0.400 \\
o3 & 0.715 & [0.680, 0.747] & 0.726 & 0.381 \\
Qwen3-4B$\dagger$ & 0.711 & [0.676, 0.744] & 0.728 & 0.334 \\
Claude Sonnet 4.6 & 0.703 & [0.660, 0.741] & 0.703 & 0.558 \\
Gemini 3.1 Pro & 0.703 & [0.642, 0.752] & 0.703 & 0.554 \\
GPT-5 Mini & 0.699 & [0.654, 0.742] & 0.727 & 0.268 \\
GPT-5.2 & 0.696 & [0.644, 0.742] & 0.728 & 0.249 \\
Qwen3-8B$\dagger$ & 0.693 & [0.635, 0.741] & 0.714 & 0.306 \\
Kimi K2 Thinking & 0.690 & [0.652, 0.723] & 0.707 & 0.328 \\
Kimi K2.5 & 0.679 & [0.643, 0.714] & 0.700 & 0.310 \\
LFM2.5-2.6B$\dagger$ & 0.679 & [0.619, 0.729] & 0.698 & 0.324 \\
o4-mini & 0.674 & [0.629, 0.714] & 0.706 & 0.253 \\
Qwen3-1.7B$\dagger$ & 0.661 & [0.600, 0.711] & 0.686 & 0.299 \\
LFM2.5-1.2B$\dagger$ & 0.643 & [0.578, 0.696] & 0.678 & 0.256 \\
GPT-4.1 Mini & 0.619 & [0.564, 0.668] & 0.627 & 0.429 \\
Qwen3-0.6B$\dagger$ & 0.607 & [0.519, 0.685] & 0.621 & 0.385 \\
DeepSeek V3.2 & 0.598 & [0.543, 0.648] & 0.599 & 0.625 \\
\midrule
Constant ``not significant'' & --- & --- & 0.571 & 0.000 \\
\bottomrule
\end{tabular}

\smallskip
{\footnotesize $\dagger$ fine-tuned locally.}
\end{table}

We do not read it as a headline, because it pools the two populations above and describes the mixture as much as the models.

\paragraph{Phase composition, and how much of it is label provenance.} The label tiers are distributed unevenly across phases.  Phase~3 draws 48.6\% of its labels from the bounded-$p$ tier against 7.9\% in Phase~4, and Phase~4 is 90.0\% exact-$p$.  The bounded-$p$ tier is 96.4\% positive and the exact-$p$ tier 22.2\%, so tier composition alone predicts 0.583 for Phase~3 and 0.281 for Phase~4, against the 0.664 and 0.188 observed.  That accounts for 0.302 of the 0.476 gap between the two phases, roughly two thirds of it, from how their results were written up rather than from what happened in them.  The apparent difficulty ordering across phases in Table~\ref{tab:per_phase_leaderboard} should be read with that in mind.

\section{Supplementary Figures}
\label{app:supp_figures}

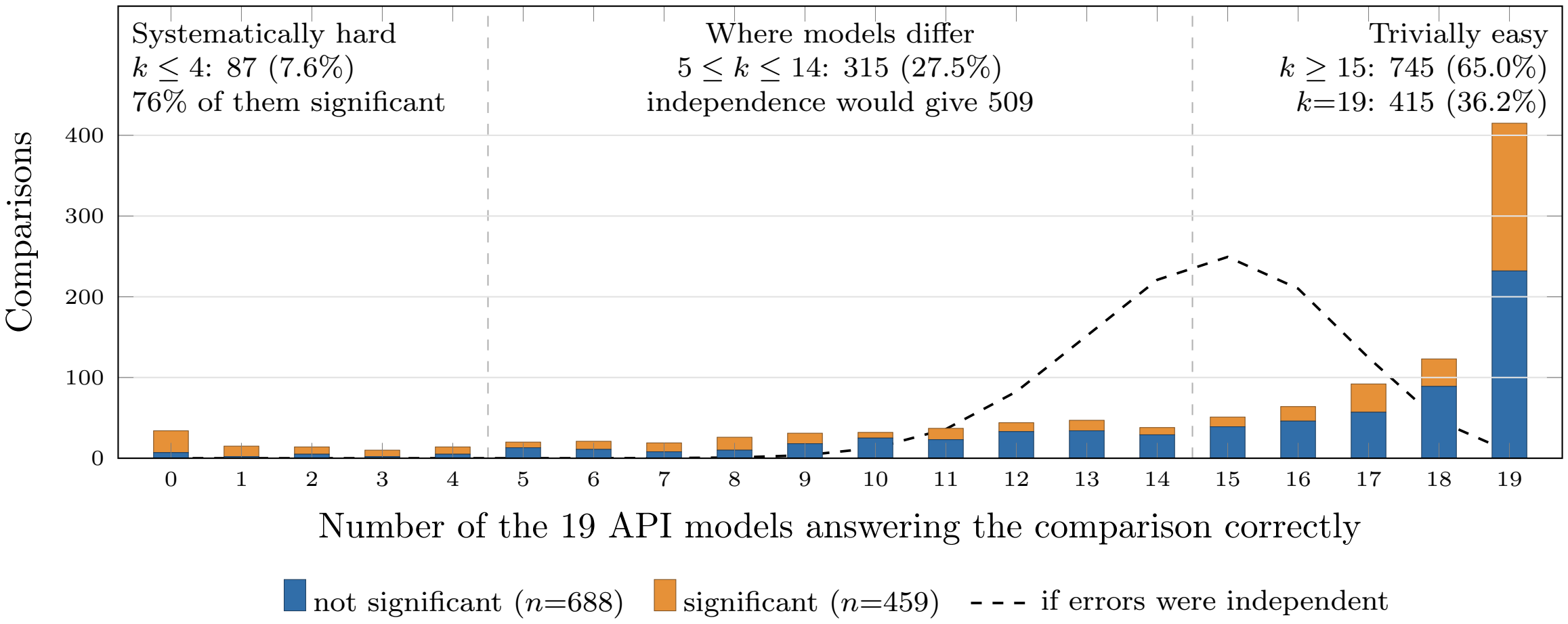
\begin{figure}[htbp]
\centering
\adjustbox{max width=\linewidth}{% figs/main/agreement.tex -- AUTO-GENERATED by agreement_gen.py from
% out/preds_cmp_test.parquet + out/cmp_test.parquet
% k = how many of the 19 API models in Table 1 answered a given test comparison
% correctly. Stacked by ground-truth label over the 1,147 test comparisons.
% Unanswered calls (44 of 19 x 1,147 = 21,793 calls, 0.20%) count as incorrect.
% Reference curve: Poisson-binomial over the 19 observed per-model accuracies.
%%   k         0     1     2     3     4     5     6     7     8     9    10    11    12    13    14    15    16    17    18    19
%%   total    34    15    14    10    14    20    21    19    26    31    32    37    44    47    38    51    64    92   123   415
%%   pos      27    13     9     8     9     7    10    11    16    13     7    14    11    13     9    12    18    35    34   183
%%   neg       7     2     5     2     5    13    11     8    10    18    25    23    33    34    29    39    46    57    89   232
%%   indep   0.0   0.0   0.0   0.0   0.0   0.0   0.0   0.2   0.9   3.7  12.8  36.1  82.5 151.7 221.0 249.3 210.1 124.5  46.2   8.1
\begin{tikzpicture}
\definecolor{negcol}{RGB}{49,110,169}
\definecolor{poscol}{RGB}{230,145,56}
\begin{axis}[
    width=0.95\columnwidth, height=6.0cm,
    ybar stacked, bar width=0.34cm,
    xlabel={Number of the 19 API models answering the comparison correctly},
    ylabel={Comparisons},
    xlabel style={font=\small}, ylabel style={font=\small},
    xmin=-0.75, xmax=19.75, ymin=0, ymax=560,
    xtick={0,1,2,3,4,5,6,7,8,9,10,11,12,13,14,15,16,17,18,19},
    ytick={0,100,200,300,400},
    tick label style={font=\tiny},
    ymajorgrids=true, grid style={gray!22},
    axis on top,
    legend style={at={(0.5,-0.25)}, anchor=north, font=\scriptsize,
                  legend columns=3, draw=none, fill=none,
                  /tikz/every even column/.append style={column sep=6pt}},
    legend cell align=left]

\addplot[fill=negcol, draw=negcol!55!black, line width=0.2pt] coordinates {
 (0,7) (1,2) (2,5) (3,2) (4,5) (5,13) (6,11) (7,8) (8,10)
 (9,18) (10,25) (11,23) (12,33) (13,34) (14,29) (15,39) (16,46) (17,57)
 (18,89) (19,232)};
\addlegendentry{not significant ($n{=}688$)}

\addplot[fill=poscol, draw=poscol!55!black, line width=0.2pt] coordinates {
 (0,27) (1,13) (2,9) (3,8) (4,9) (5,7) (6,10) (7,11) (8,16)
 (9,13) (10,7) (11,14) (12,11) (13,13) (14,9) (15,12) (16,18) (17,35)
 (18,34) (19,183)};
\addlegendentry{significant ($n{=}459$)}

%% Reference curve: opt out of the stacking and of the bar plot handler.
\addplot[black, dashed, line width=0.7pt, stack plots=false, sharp plot,
         mark=none, line legend] coordinates {
 (0,0.00) (1,0.00) (2,0.00) (3,0.00) (4,0.00) (5,0.00) (6,0.03)
 (7,0.17) (8,0.87) (9,3.70) (10,12.81) (11,36.09) (12,82.49) (13,151.65)
 (14,220.96) (15,249.34) (16,210.12) (17,124.46) (18,46.21) (19,8.09)};
\addlegendentry{if errors were independent}

%% --- region dividers and annotations -------------------------------------------
\draw[gray!60, dashed, line width=0.4pt] (axis cs:4.5,0) -- (axis cs:4.5,560);
\draw[gray!60, dashed, line width=0.4pt] (axis cs:14.5,0) -- (axis cs:14.5,560);

\node[anchor=north west, font=\scriptsize, align=left, inner sep=1pt]
  at (axis cs:-0.62,545)
  {Systematically hard\\ $k\leq4$: 87 (7.6\%)\\ 76\% of them significant};

\node[anchor=north, font=\scriptsize, align=center, inner sep=1pt]
  at (axis cs:9.5,545)
  {Where models differ\\ $5\leq k\leq 14$: 315 (27.5\%)\\ independence would give 509};

\node[anchor=north east, font=\scriptsize, align=right, inner sep=1pt]
  at (axis cs:19.62,545)
  {Trivially easy\\ $k\geq15$: 745 (65.0\%)\\ $k{=}19$: 415 (36.2\%)};
\end{axis}
\end{tikzpicture}}
\caption{\textbf{Model errors are correlated.}  Distribution of $k$, the number of the \NApi\ API models answering a given test comparison correctly, stacked by ground-truth label.  The dashed curve is the Poisson-binomial distribution of $k$ that the same per-model accuracies would give if errors were independent.}
\label{fig:agreement}
\end{figure}

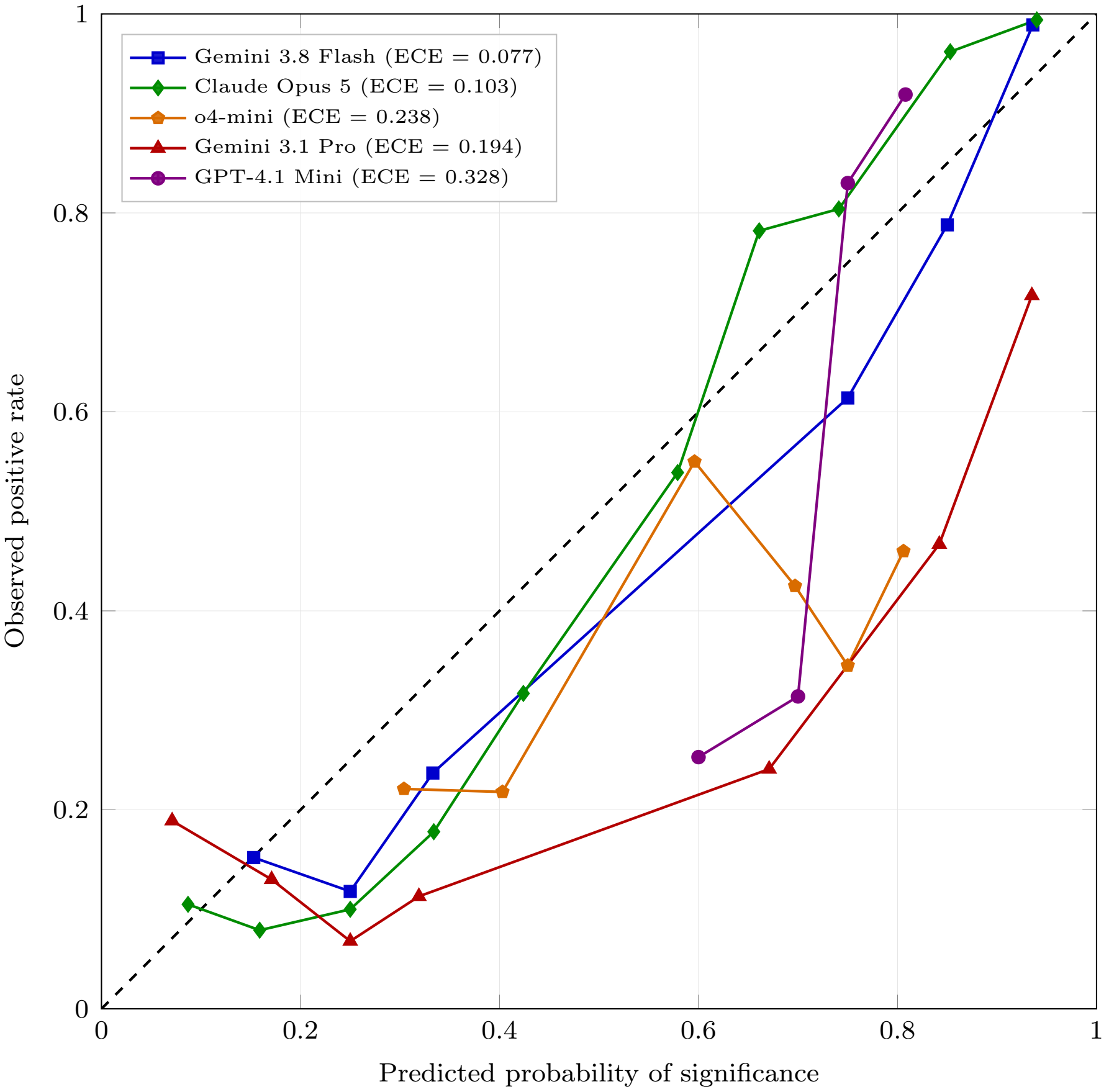
\begin{figure}[htbp]
\centering
\adjustbox{max width=\linewidth}{% figs/main/calibration.tex -- AUTO-GENERATED by calibration_gen.py from
% out/preds_cmp_test.parquet.  Reliability diagram over the self-reported
% confidence field.  x = mean predicted probability of the positive class
%   (p_hat = c if the answer is yes, else 1-c) within each of 10 equal-width
%   bins; y = observed positive rate in that bin.  Bins with fewer than 25
%   comparisons are not plotted but do count toward ECE.
% The six local fine-tuned checkpoints emit no confidence score and so cannot
% appear here.
% Plotted models (n = answered with a confidence, of 1,147):
%   gemini-3.8-flash  n=1147  acc=0.8405  mean conf=0.7985  signed=-0.0420  ECE=0.0773
%   claude-opus-5     n=1147  acc=0.8535  mean conf=0.7576  signed=-0.0959  ECE=0.1029
%   o4-mini           n=1146  acc=0.7740  mean conf=0.4777  signed=-0.2963  ECE=0.2377
%   gemini-3.1-pro    n=1147  acc=0.7446  mean conf=0.8518  signed=+0.1073  ECE=0.1937
%   gpt-4.1-mini      n=1146  acc=0.7086  mean conf=0.5327  signed=-0.1758  ECE=0.3284
\begin{tikzpicture}
\begin{axis}[
    width=10.6cm, height=10.6cm,
    scale only axis=true,
    xlabel={Predicted probability of significance},
    ylabel={Observed positive rate},
    xlabel style={font=\scriptsize}, ylabel style={font=\scriptsize},
    tick label style={font=\scriptsize},
    xmin=0, xmax=1, ymin=0, ymax=1,
    xtick={0,0.2,0.4,0.6,0.8,1}, ytick={0,0.2,0.4,0.6,0.8,1},
    legend style={at={(0.02,0.98)}, anchor=north west, font=\tiny,
                  draw=gray!50, fill=white, fill opacity=0.9, text opacity=1,
                  row sep=-1pt, inner sep=2pt},
    legend cell align=left,
    grid=major, grid style={gray!20, very thin}]

% perfect calibration
\addplot[black, dashed, thick, forget plot, domain=0:1, samples=2] {x};

% gemini-3.8-flash -- signed -0.042, ECE 0.077
\addplot[blue!80!black, thick, mark=square*, mark size=1.6pt] coordinates {(0.153,0.152) (0.250,0.118) (0.333,0.237) (0.750,0.614) (0.850,0.788) (0.936,0.989)};
\addlegendentry{Gemini 3.8 Flash (ECE $=$ 0.077)}
% claude-opus-5 -- signed -0.096, ECE 0.103
\addplot[green!55!black, thick, mark=diamond*, mark size=2.0pt] coordinates {(0.087,0.105) (0.159,0.079) (0.250,0.100) (0.334,0.178) (0.424,0.317) (0.579,0.539) (0.661,0.782) (0.741,0.804) (0.853,0.962) (0.940,0.994)};
\addlegendentry{Claude Opus 5 (ECE $=$ 0.103)}
% o4-mini -- signed -0.296, ECE 0.238
\addplot[orange!85!black, thick, mark=pentagon*, mark size=1.8pt] coordinates {(0.304,0.221) (0.403,0.218) (0.596,0.550) (0.697,0.425) (0.750,0.345) (0.806,0.460)};
\addlegendentry{o4-mini (ECE $=$ 0.238)}
% gemini-3.1-pro -- signed +0.107, ECE 0.194
\addplot[red!70!black, thick, mark=triangle*, mark size=2.0pt] coordinates {(0.071,0.189) (0.171,0.130) (0.250,0.068) (0.319,0.113) (0.671,0.241) (0.842,0.467) (0.935,0.717)};
\addlegendentry{Gemini 3.1 Pro (ECE $=$ 0.194)}
% gpt-4.1-mini -- signed -0.176, ECE 0.328
\addplot[violet, thick, mark=oplus*, mark size=1.8pt] coordinates {(0.600,0.253) (0.700,0.314) (0.750,0.830) (0.808,0.919)};
\addlegendentry{GPT-4.1 Mini (ECE $=$ 0.328)}

\end{axis}
\end{tikzpicture}}
\caption{\textbf{Reliability diagrams for five of the \NApi\ API models}, chosen to span the calibration range.  $x$ bins the predicted probability of significance, $\hat{p} = c$ for a \emph{yes} answer and $1-c$ for a \emph{no} at stated confidence $c$, and $y$ is the observed positive rate in the bin.  Bins under 25 comparisons are not drawn but still count toward ECE.}
\label{fig:calibration}
\end{figure}

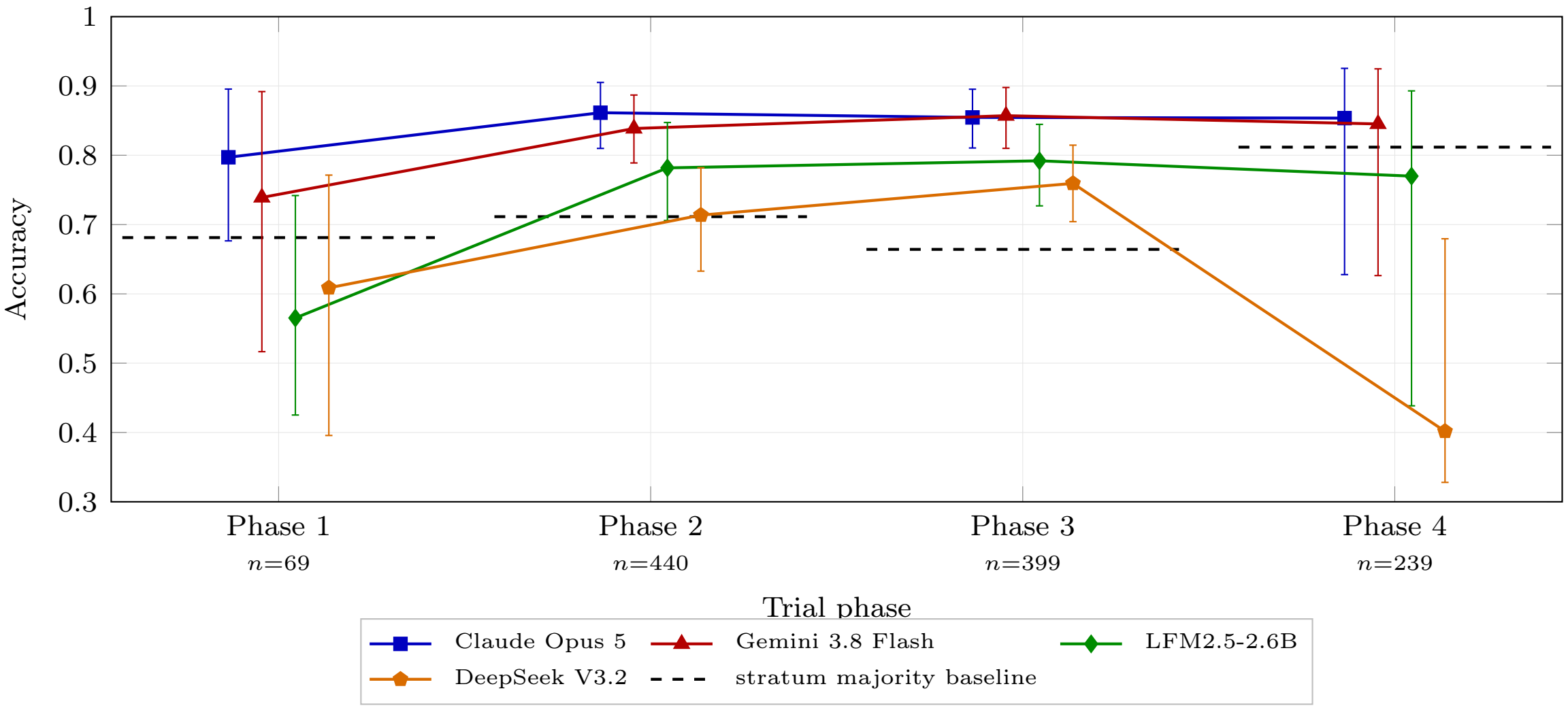
\begin{figure}[htbp]
\centering
\adjustbox{max width=\linewidth}{% figs/main/phase_performance.tex -- AUTO-GENERATED by phase_performance_gen.py
% Source: out/cmp_test.parquet (raw `phase` field, the same stratification as
%   tables/main/target_dist.tex), out/preds_cmp_test.parquet, out/preds_sft_on_cmptest.parquet.
% Accuracy over all 1,147 comparisons; abstentions count as wrong.  Error bars are
% percentile 95% CIs from a 2000-resample bootstrap clustered on trial.
% Stratum support and majority baseline:
%   Phase 1    n=  69   18 trials  positive rate 0.319  baseline 0.6812
%   Phase 2    n= 440  151 trials  positive rate 0.289  baseline 0.7114
%   Phase 3    n= 399  180 trials  positive rate 0.664  baseline 0.6642
%   Phase 4    n= 239   34 trials  positive rate 0.188  baseline 0.8117
\begin{tikzpicture}
\begin{axis}[
    width=0.95\columnwidth, height=6.3cm,
    xlabel={Trial phase},
    ylabel={Accuracy},
    xlabel style={font=\scriptsize}, ylabel style={font=\scriptsize},
    xmin=0.55, xmax=4.45, ymin=0.30, ymax=1.00,
    xtick={1,2,3,4},
    xticklabels={{Phase 1\\{\tiny $n{=}69$}},{Phase 2\\{\tiny $n{=}440$}},{Phase 3\\{\tiny $n{=}399$}},{Phase 4\\{\tiny $n{=}239$}}},
    xticklabel style={font=\scriptsize, align=center},
    ytick={0.3,0.4,0.5,0.6,0.7,0.8,0.9,1.0},
    yticklabel style={font=\scriptsize},
    legend style={at={(0.5,-0.24)}, anchor=north, legend columns=3,
                  font=\tiny, draw=gray!50, column sep=4pt, inner sep=2pt},
    legend cell align=left,
    grid=major, grid style={gray!20, very thin},
    clip mode=individual]

% --- stratum majority-class baselines (drawn first, behind) ---
\addplot[black, dashed, thick, forget plot, domain=0.58:1.42, samples=2] {0.6812};
\addplot[black, dashed, thick, forget plot, domain=1.58:2.42, samples=2] {0.7114};
\addplot[black, dashed, thick, forget plot, domain=2.58:3.42, samples=2] {0.6642};
\addplot[black, dashed, thick, forget plot, domain=3.58:4.42, samples=2] {0.8117};

% claude-opus-5
\addplot[blue!75!black, thick, mark=square*, mark size=1.6pt,
         error bars/.cd, y dir=both, y explicit,
         error bar style={line width=0.4pt}, error mark options={rotate=90, mark size=1pt}]
  coordinates {(0.865,0.7971) -= (0,0.1206) += (0,0.0984) (1.865,0.8614) -= (0,0.0515) += (0,0.0437) (2.865,0.8546) -= (0,0.0441) += (0,0.0407) (3.865,0.8536) -= (0,0.2258) += (0,0.0718)};
\addlegendentry{Claude Opus 5}
% gemini-3.8-flash
\addplot[red!70!black, thick, mark=triangle*, mark size=2.0pt,
         error bars/.cd, y dir=both, y explicit,
         error bar style={line width=0.4pt}, error mark options={rotate=90, mark size=1pt}]
  coordinates {(0.955,0.7391) -= (0,0.2225) += (0,0.1528) (1.955,0.8386) -= (0,0.0497) += (0,0.0483) (2.955,0.8571) -= (0,0.0471) += (0,0.0407) (3.955,0.8452) -= (0,0.2188) += (0,0.0795)};
\addlegendentry{Gemini 3.8 Flash}
% lfm2.5-2.6b-sft
\addplot[green!55!black, thick, mark=diamond*, mark size=2.0pt,
         error bars/.cd, y dir=both, y explicit,
         error bar style={line width=0.4pt}, error mark options={rotate=90, mark size=1pt}]
  coordinates {(1.045,0.5652) -= (0,0.1400) += (0,0.1767) (2.045,0.7818) -= (0,0.0759) += (0,0.0655) (3.045,0.7920) -= (0,0.0650) += (0,0.0526) (4.045,0.7699) -= (0,0.3314) += (0,0.1230)};
\addlegendentry{LFM2.5-2.6B}
% deepseek-v3.2
\addplot[orange!85!black, thick, mark=pentagon*, mark size=1.8pt,
         error bars/.cd, y dir=both, y explicit,
         error bar style={line width=0.4pt}, error mark options={rotate=90, mark size=1pt}]
  coordinates {(1.135,0.6087) -= (0,0.2130) += (0,0.1627) (2.135,0.7136) -= (0,0.0808) += (0,0.0683) (3.135,0.7594) -= (0,0.0552) += (0,0.0552) (4.135,0.4017) -= (0,0.0737) += (0,0.2778)};
\addlegendentry{DeepSeek V3.2}

% legend proxy for the baseline rule
\addplot[black, dashed, thick] coordinates {(0,0)};
\addlegendentry{stratum majority baseline}

\end{axis}
\end{tikzpicture}}
\caption{\textbf{Accuracy by trial phase, against each phase's own baseline.} Four models spanning the field, abstentions counted wrong.  The dashed rule in a column is that phase's majority-class accuracy, so columns are not comparable.  Error bars are percentile 95\% intervals from a 2,000-resample bootstrap clustered on trial.}
\label{fig:phase_performance}
\end{figure}

\section{Full Context-Stratum Results}
\label{app:context_strata}

The nine context strata behind Section~\ref{sec:context_strata}, with each stratum's own majority baseline beside the margins over it.

\begin{table}[htbp]
\caption{\textbf{Accuracy margin by trial context.}
  $N$ is comparisons in the stratum and \emph{Base} its majority-class
  accuracy.  Each cell is the model\textquotesingle s accuracy minus that,
  with negative margins in \textcolor{red}{red}.  Five models spanning the
  field are shown, and Figure~\ref{fig:context_heatmap} gives all 25.
  Strata with fewer than 80 comparisons are omitted.}
\label{tab:strata_context}
\centering\footnotesize\setlength{\tabcolsep}{2.5pt}
\begin{tabular}{@{}lrrccccc@{}}
\toprule
Stratum & $N$ & Base & Claude Opus 5 & Gemini 3.8 Fl. & GPT-5.5 & LFM2.5-2.6B & DeepSeek V3.2 \\
\midrule
\multicolumn{8}{@{}l}{\textit{Sponsor class}} \\
Industry & 641 & 0.549 & $+$0.318 & $+$0.295 & $+$0.300 & $+$0.239 & $+$0.206 \\
Other / academic & 321 & 0.729 & $+$0.065 & $+$0.069 & $+$0.084 & \textcolor{red}{$-$0.050} & \textcolor{red}{$-$0.090} \\
NIH & 163 & 0.896 & $+$0.018 & $+$0.012 & \textcolor{red}{$-$0.160} & $+$0.012 & \textcolor{red}{$-$0.583} \\
\midrule
\multicolumn{8}{@{}l}{\textit{Intervention type}} \\
Drug & 977 & 0.607 & $+$0.258 & $+$0.242 & $+$0.217 & $+$0.151 & $+$0.048 \\
Biological & 123 & 0.512 & $+$0.309 & $+$0.309 & $+$0.325 & $+$0.341 & $+$0.220 \\
\midrule
\multicolumn{8}{@{}l}{\textit{Drug class}} \\
Small molecule & 362 & 0.790 & $+$0.099 & $+$0.080 & $+$0.022 & $+$0.008 & \textcolor{red}{$-$0.229} \\
Unmapped & 213 & 0.516 & $+$0.357 & $+$0.352 & $+$0.329 & $+$0.239 & $+$0.211 \\
Monoclonal antibody & 140 & 0.507 & $+$0.357 & $+$0.314 & $+$0.343 & $+$0.286 & $+$0.207 \\
Named agent{,} unclassified & 133 & 0.571 & $+$0.293 & $+$0.256 & $+$0.248 & $+$0.203 & $+$0.180 \\
\bottomrule
\end{tabular}
\end{table}

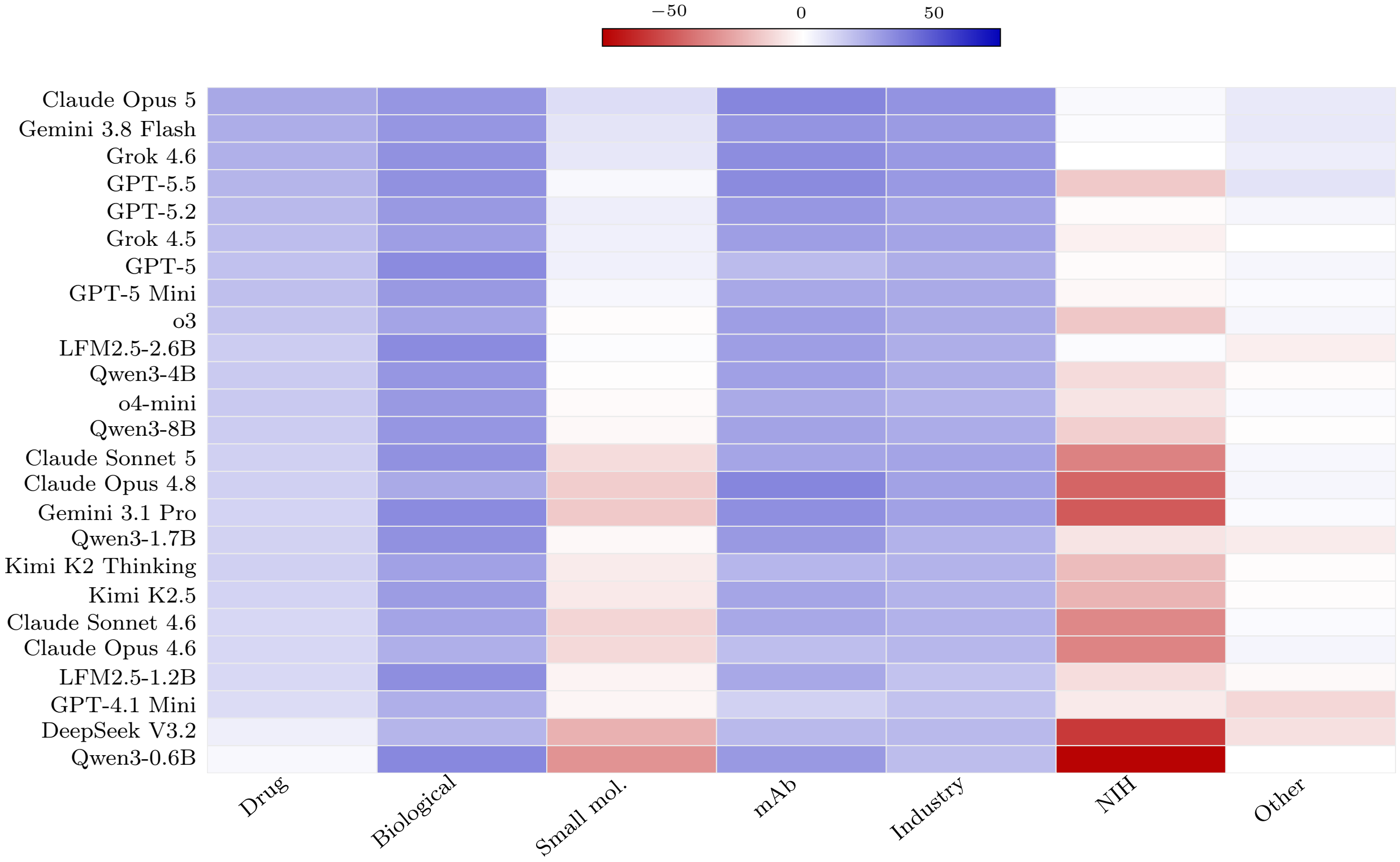
\begin{figure}[htbp]
\centering
\adjustbox{max width=\linewidth}{% figs/main/context_heatmap.tex -- AUTO-GENERATED by context_heatmap_gen.py
% 25 models x 7 context strata, each with n >= 80.
% Cell = accuracy minus that stratum's majority baseline, in points.
% Range -74.2 to +35.7; colour axis clipped symmetrically at +-75.
% Rows ordered by overall macro-F1, matching Table 1.
\begin{tikzpicture}
\begin{axis}[
  width=\linewidth, height=10.2cm,
  colormap={div}{color=(red!72!black) color=(white) color=(blue!72!black)},
  point meta min=-75, point meta max=75,
  colorbar horizontal,
  colorbar style={at={(0.5,1.06)}, anchor=south, width=5cm,
                  height=0.22cm, xticklabel style={font=\tiny},
                  xticklabel pos=upper},
  y dir=reverse,
  xtick={0,1,2,3,4,5,6},
  ytick={0,1,2,3,4,5,6,7,8,9,10,11,12,13,14,15,16,17,18,19,20,21,22,23,24},
  xticklabels={{Drug},{Biological},{Small mol.},{mAb},{Industry},{NIH},{Other}},
  yticklabels={{Claude Opus 5},{Gemini 3.8 Flash},{Grok 4.6},{GPT-5.5},{GPT-5.2},{Grok 4.5},{GPT-5},{GPT-5 Mini},{o3},{LFM2.5-2.6B},{Qwen3-4B},{o4-mini},{Qwen3-8B},{Claude Sonnet 5},{Claude Opus 4.8},{Gemini 3.1 Pro},{Qwen3-1.7B},{Kimi K2 Thinking},{Kimi K2.5},{Claude Sonnet 4.6},{Claude Opus 4.6},{LFM2.5-1.2B},{GPT-4.1 Mini},{DeepSeek V3.2},{Qwen3-0.6B}},
  xticklabel style={font=\scriptsize, rotate=40, anchor=east},
  yticklabel style={font=\scriptsize},
  tick style={draw=none}, axis line style={draw=none},
  xmin=-0.5, xmax=6.5, ymin=-0.5, ymax=24.5,
]
\addplot[matrix plot*, point meta=explicit, mesh/cols=7, draw=black!8] coordinates {
  (0,0) [25.79]
  (1,0) [30.89]
  (2,0) [9.94]
  (3,0) [35.71]
  (4,0) [31.83]
  (5,0) [1.84]
  (6,0) [6.54]

  (0,1) [24.16]
  (1,1) [30.89]
  (2,1) [8.01]
  (3,1) [31.43]
  (4,1) [29.49]
  (5,1) [1.23]
  (6,1) [6.85]

  (0,2) [23.23]
  (1,2) [32.52]
  (2,2) [7.18]
  (3,2) [33.57]
  (4,2) [29.95]
  (5,2) [0.00]
  (6,2) [5.30]

  (0,3) [21.70]
  (1,3) [32.52]
  (2,3) [2.21]
  (3,3) [34.29]
  (4,3) [29.95]
  (5,3) [-15.95]
  (6,3) [8.41]

  (0,4) [20.68]
  (1,4) [30.08]
  (2,4) [4.97]
  (3,4) [30.71]
  (4,4) [26.68]
  (5,4) [-1.23]
  (6,4) [2.80]

  (0,5) [19.45]
  (1,5) [28.46]
  (2,5) [4.42]
  (3,5) [28.57]
  (4,5) [26.68]
  (5,5) [-4.29]
  (6,5) [-0.00]

  (0,6) [18.22]
  (1,6) [34.15]
  (2,6) [4.42]
  (3,6) [20.00]
  (4,6) [24.02]
  (5,6) [-1.23]
  (6,6) [2.80]

  (0,7) [18.73]
  (1,7) [30.08]
  (2,7) [2.49]
  (3,7) [25.71]
  (4,7) [25.12]
  (5,7) [-2.45]
  (6,7) [1.56]

  (0,8) [17.50]
  (1,8) [26.83]
  (2,8) [-0.83]
  (3,8) [28.57]
  (4,8) [24.80]
  (5,8) [-16.56]
  (6,8) [2.80]

  (0,9) [15.15]
  (1,9) [34.15]
  (2,9) [0.83]
  (3,9) [28.57]
  (4,9) [23.87]
  (5,9) [1.23]
  (6,9) [-4.98]

  (0,10) [15.76]
  (1,10) [30.89]
  (2,10) [-0.55]
  (3,10) [27.86]
  (4,10) [24.02]
  (5,10) [-10.43]
  (6,10) [-1.25]

  (0,11) [15.97]
  (1,11) [30.08]
  (2,11) [-1.38]
  (3,11) [25.00]
  (4,11) [22.46]
  (5,11) [-7.98]
  (6,11) [1.56]

  (0,12) [15.15]
  (1,12) [30.89]
  (2,12) [-1.93]
  (3,12) [27.14]
  (4,12) [24.34]
  (5,12) [-14.11]
  (6,12) [-0.62]

  (0,13) [14.02]
  (1,13) [32.52]
  (2,13) [-10.22]
  (3,13) [26.43]
  (4,13) [26.83]
  (5,13) [-36.81]
  (6,13) [2.49]

  (0,14) [14.02]
  (1,14) [25.20]
  (2,14) [-14.64]
  (3,14) [35.71]
  (4,14) [27.46]
  (5,14) [-45.40]
  (6,14) [2.80]

  (0,15) [12.90]
  (1,15) [34.15]
  (2,15) [-15.75]
  (3,15) [32.86]
  (4,15) [27.61]
  (5,15) [-48.47]
  (6,15) [1.56]

  (0,16) [13.20]
  (1,16) [32.52]
  (2,16) [-1.93]
  (3,16) [30.00]
  (4,16) [22.62]
  (5,16) [-7.98]
  (6,16) [-5.92]

  (0,17) [13.92]
  (1,17) [27.64]
  (2,17) [-5.80]
  (3,17) [21.43]
  (4,17) [22.46]
  (5,17) [-19.63]
  (6,17) [-0.93]

  (0,18) [13.00]
  (1,18) [29.27]
  (2,18) [-6.35]
  (3,18) [26.43]
  (4,18) [22.46]
  (5,18) [-22.09]
  (6,18) [-0.93]

  (0,19) [11.87]
  (1,19) [26.83]
  (2,19) [-12.43]
  (3,19) [25.71]
  (4,19) [22.62]
  (5,19) [-34.97]
  (6,19) [1.56]

  (0,20) [11.77]
  (1,20) [23.58]
  (2,20) [-11.05]
  (3,20) [19.29]
  (4,20) [21.22]
  (5,20) [-36.20]
  (6,20) [3.12]

  (0,21) [11.57]
  (1,21) [33.33]
  (2,21) [-3.59]
  (3,21) [25.71]
  (4,21) [18.10]
  (5,21) [-9.82]
  (6,21) [-1.87]

  (0,22) [10.44]
  (1,22) [23.58]
  (2,22) [-3.04]
  (3,22) [13.57]
  (4,22) [17.94]
  (5,22) [-6.13]
  (6,22) [-11.84]

  (0,23) [4.81]
  (1,23) [21.95]
  (2,23) [-22.93]
  (3,23) [20.71]
  (4,23) [20.59]
  (5,23) [-58.28]
  (6,23) [-9.03]

  (0,24) [2.05]
  (1,24) [34.96]
  (2,24) [-31.77]
  (3,24) [30.00]
  (4,24) [19.50]
  (5,24) [-74.23]
  (6,24) [-0.00]

};
\end{axis}
\end{tikzpicture}}
\caption{\textbf{The whole field, every context.}  Accuracy minus that stratum's own majority-class baseline, in points, for all \NModels\ models against seven of the nine strata in Table~\ref{tab:strata_context}.  Rows run in order of overall macro-$F_1$, which interleaves the API models and the fine-tuned checkpoints Table~\ref{tab:main_results} keeps apart.}
\label{fig:context_heatmap}
\end{figure}

\paragraph{Where the margins are largest.} All \NModels\ models are above baseline on monoclonal-antibody comparisons ($n=140$), on biological interventions ($n=123$, from $+0.220$ to $+0.341$) and on the largest stratum, drug ($n=977$, baseline 0.607, from $+0.038$ to $+0.258$).  Industry-sponsored comparisons are the only other stratum in which every model clears its baseline.  These margins track the height of each stratum's own baseline, the relation Section~\ref{sec:context_strata} measures. Figure~\ref{fig:context_heatmap} draws the whole field against seven of them. Two rows of Figure~\ref{fig:context_heatmap} are uniformly blue, Claude~Opus~5's and Gemini~3.8~Flash's, which are the only models above baseline in all seven contexts it draws.

\paragraph{Behavioral and device trials, measured where they are.} The two strata are 79\% of the \NUnphased\ comparisons Section~\ref{sec:experiments} sets aside, which is where the question about them has to be asked.  Behavioral trials there carry a baseline of 0.662 on $n=473$ and device trials 0.669 on $n=275$, and only 8 of the \NModels\ models clear the device baseline at all.  The spread is visible within a single model, since DeepSeek~V3.2 scores $+0.207$ on monoclonal antibodies and $-0.169$ on behavioral trials.  The two strata differ in baseline by 0.155, which is under half of that 0.376 swing, and the remaining 0.221 is a fall in the model's own accuracy, from 0.714 on monoclonal antibodies to 0.493 on behavioral trials.

\paragraph{Sponsor class separates the field, NIH against industry.} The three models that clear the NIH baseline clear it by very little, Claude~Opus~5 by $+0.018$ and LFM2.5-2.6B and Gemini~3.8~Flash by $+0.012$ each, while DeepSeek~V3.2 falls $0.583$ short and Qwen3-0.6B $0.742$ short.  On industry-sponsored comparisons the margins run from $+0.179$ to $+0.318$.  The two strata differ by 0.35 in baseline, so the contrast is as much about what a constant answer achieves in each as about the models.

\section{Agreement Among the Aggregate Metrics}
\label{app:agg_agreement}

Section~\ref{sec:rankings} notes that macro-$F_1$, MCC and accuracy rank the field almost identically here, no model moving more than \MaxRankGapAcc\ places between any pair; the widest is \AccGapModel, \AccGapByFOne\ by macro-$F_1$ and \AccGapByAcc\ by accuracy.  That agreement is a coincidence of operating points.  The median model answers \emph{yes} on 0.39 of the comparisons against a positive rate of \TestPositive, and a predictor whose say-yes rate matches the prevalence is exactly where the three metrics stop disagreeing.  A model placed elsewhere would separate them, and the per-class recalls of Table~\ref{tab:main_results} show the field is not homogeneous in that respect.

\paragraph{Rankings are decided on a minority of items, because errors are shared.} Figure~\ref{fig:agreement} counts, for each test comparison, how many of the 19 API models answered it correctly.  745 comparisons are answered correctly by at least 15 of the 19 and 415 by all 19, while 87 are missed by 15 or more.  Those 87 are not the \NHard\ hard comparisons of Section~\ref{sec:failure_modes}: that set is defined over all \NModels\ models and this one over the \NApi\ API models alone, and the two share 77 comparisons. Independent errors at the models' observed accuracies would put 8 comparisons in the unanimous-correct cell, essentially none in the unanimous-wrong one, and 509 rather than 315 in the contested band ($5 \leq k \leq 14$).  Errors are therefore heavily shared.  The contested band holds 27.5\% of the test set, and it is where most of the separation between these models occurs, though not all of it, since models also disagree outside the band's edges.  This histogram covers the \NApi\ API models and not the \NSft\ fine-tuned checkpoints. The comparisons almost every model misses are skewed by label: 76\% of the $k \leq 4$ comparisons carry a \emph{significant} label.  Section~\ref{sec:failure_modes} measures how that lean varies with the rung that produced the label.

\section{Additional Temporal Diagnostics}
\label{app:temporal}

Table~\ref{tab:analysis_count} carries the counts behind the topline probe of Section~\ref{sec:knowledge_cutoff}.  The median comparison there comes from a trial registering \LeakMedianAnalyses\ primary analyses, and a topline carries one of them at best, which is why a model reading toplines should gain most on the trials that registered exactly one.

\begin{table}[htbp]
\centering\small
\caption{\textbf{How many analyses the trial registered, against what the models gain.}  A trial's public topline covers at most one registered analysis, so a model reading toplines should gain most in the first row, where our label and the trial's headline are the same statement.  Raw margins do fall across the table, but they fall with baseline height, at a correlation of \LeakCorr.  The last column is the residual from that line: the single-analysis bucket sits \LeakSingleRes\ below it, and the largest residual anywhere is \LeakMaxRes.  Margins are the median model's accuracy minus the bucket's own majority-class rate.}
\label{tab:analysis_count}
\begin{tabular}{@{}lccccc@{}}
\toprule
Analyses & $n$ & Baseline & Median margin & Range over models & Residual \\
\midrule
1 & 184 & 0.543 & $+0.179$ & $[+0.120, +0.283]$ & $-0.028$ \\
2 & 186 & 0.532 & $+0.253$ & $[+0.172, +0.333]$ & $+0.036$ \\
3--4 & 229 & 0.555 & $+0.188$ & $[+0.109, +0.284]$ & $-0.011$ \\
5--8 & 128 & 0.727 & $+0.062$ & $[-0.086, +0.172]$ & $+0.006$ \\
9+ & 420 & 0.729 & $+0.052$ & $[-0.145, +0.145]$ & $-0.003$ \\
\bottomrule
\end{tabular}
\end{table}

\paragraph{Trials that finished long before they were posted.} Every row in our window was posted in 2026 whatever year its trial ran, and a trial that completed years earlier may already have been written up while the registry entry waited.  The quantity that separates those rows is the lag from trial start to results posting, which here runs from \AgeLagMin\ to \AgeLagMax\ years with a median of \AgeLagMedian.  We split the cohort at that median and compare the API models' margin over the stratified constant rather than their accuracy, because the two halves have different stratum mixtures and Equation~\eqref{eq:mixture} says a raw comparison would read that composition as an age effect.  The long-lag half gives \AgeMarginOld\ and the short-lag half \AgeMarginNew, and the models sit below the stratified constant in both. As with the cutoff test, the interval Section~\ref{sec:knowledge_cutoff} reports bounds an effect rather than excluding one, and \AgeNOld\ and \AgeNNew\ comparisons leave room for a small one.

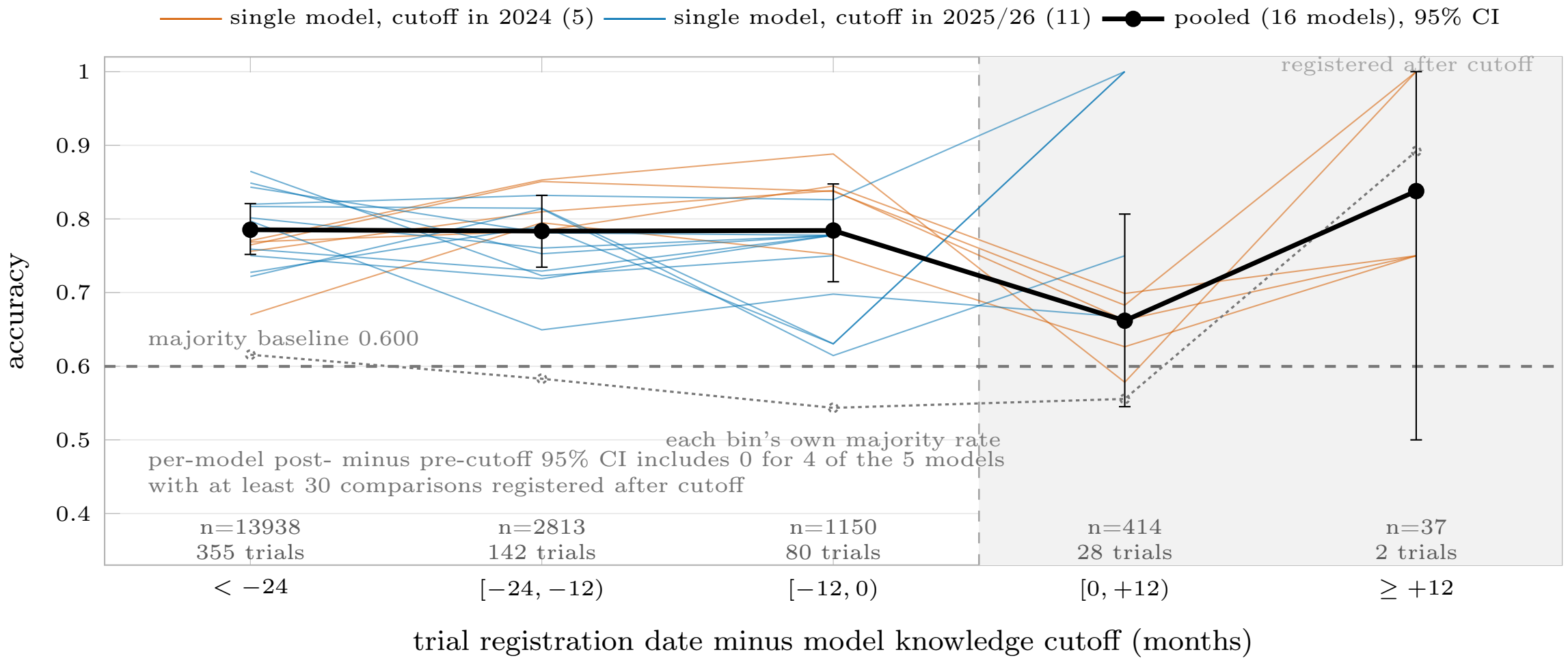
\begin{figure}[htbp]
\centering
\adjustbox{max width=\linewidth}{% figs/main/knowledge_cutoff.tex -- AUTO-GENERATED by knowledge_cutoff_gen.py
% Sources: out/cmp_test.parquet, out/preds_cmp_test.parquet,
%   out/kc_trial_dates.parquet, out/model_knowledge_cutoffs.json.
% x = (study_first_posted_date - model cutoff) / 30.4375 days, bucketed [lo,hi).
% 16 of the 19 API models carry a provider-PUBLISHED cutoff and are pooled here.
% Excluded, vendor publishes none (release-date proxy only): deepseek-v3.2, kimi-k2-thinking, kimi-k2.5.
% An unanswered call is counted as the wrong answer and stays in the denominator,
%   the same rule as Table 2 and every other figure.
% Pooled CIs: 2000-resample bootstrap clustered on the 383 test trials.
% Per-bin support (comparison-model pairs, distinct trials) and class balance:
%   <-24m      n= 13938  355 trials  positive rate 0.384  own majority 0.616
%   -24..-12m  n=  2813  142 trials  positive rate 0.417  own majority 0.583
%   -12..0m    n=  1150   80 trials  positive rate 0.543  own majority 0.543
%   0..+12m    n=   414   28 trials  positive rate 0.444  own majority 0.556
%   >+12m      n=    37    2 trials  positive rate 0.108  own majority 0.892
\begin{tikzpicture}
\definecolor{kcold}{RGB}{213,94,0}
\definecolor{kcnew}{RGB}{0,114,178}
\definecolor{kcgrey}{RGB}{120,120,120}
\begin{axis}[
  width=0.95\columnwidth, height=6.5cm,
  xmin=0.5, xmax=5.5, ymin=0.33, ymax=1.02,
  xtick={1,2,3,4,5},
  xticklabels={{$<-24$},{$[-24,-12)$},{$[-12,0)$},{$[0,+12)$},{$\geq+12$}},
  xticklabel style={font=\tiny},
  ytick={0.4,0.5,0.6,0.7,0.8,0.9,1.0},
  yticklabel style={font=\tiny},
  ymajorgrids, grid style={gray!20, line width=0.3pt},
  xlabel={trial registration date minus model knowledge cutoff (months)},
  ylabel={accuracy},
  label style={font=\scriptsize},
  axis line style={gray!60, line width=0.4pt},
  tick style={gray!60},
  legend style={font=\tiny, at={(0.5,1.03)}, anchor=south, legend columns=-1,
                draw=none, fill=none, row sep=-1.5pt, inner sep=1pt},
  legend cell align={left},
  clip=false,
]

% ---- region registered AFTER the cutoff --------------------
\fill[gray!10] (axis cs:3.5,0.33) rectangle (axis cs:5.5,1.02);
\draw[gray!70, dashed, line width=0.5pt] (axis cs:3.5,0.33) -- (axis cs:3.5,1.02);
\node[font=\tiny, text=gray!70, anchor=east] at (axis cs:5.45,1.008)
  {registered after cutoff};

% ---- legend proxies -----------------------------------------
\addlegendimage{kcold, line width=0.5pt}
\addlegendentry{single model, cutoff in 2024 (5)}
\addlegendimage{kcnew, line width=0.5pt}
\addlegendentry{single model, cutoff in 2025/26 (11)}
\addlegendimage{black, line width=1.3pt, mark=*, mark size=1.6pt}
\addlegendentry{pooled (16 models), 95\% CI}

% ---- cutoff in 2024 ----
% gpt-5-mini (2024-05-31)
\addplot[kcold, line width=0.4pt, opacity=0.55, forget plot]
  coordinates {(1,0.7705)(2,0.8529)(3,0.8882)(4,0.5783)(5,1.0000)};
% gpt-4.1-mini (2024-06-01)
\addplot[kcold, line width=0.4pt, opacity=0.55, forget plot]
  coordinates {(1,0.6699)(2,0.7948)(3,0.7516)(4,0.6265)(5,0.7500)};
% o3 (2024-06-01)
\addplot[kcold, line width=0.4pt, opacity=0.55, forget plot]
  coordinates {(1,0.7687)(2,0.7836)(3,0.8447)(4,0.6988)(5,0.7500)};
% o4-mini (2024-06-01)
\addplot[kcold, line width=0.4pt, opacity=0.55, forget plot]
  coordinates {(1,0.7560)(2,0.8097)(3,0.8385)(4,0.6627)(5,0.7500)};
% gpt-5 (2024-09-30)
\addplot[kcold, line width=0.4pt, opacity=0.55, forget plot]
  coordinates {(1,0.7647)(2,0.8508)(3,0.8374)(4,0.6829)(5,1.0000)};
% ---- cutoff in 2025 or 2026 ----
% gemini-3.1-pro (2025-01-31)
\addplot[kcnew, line width=0.4pt, opacity=0.55, forget plot]
  coordinates {(1,0.7972)(2,0.6494)(3,0.6979)(4,0.6667)};
% claude-opus-4-6 (2025-05-31)
\addplot[kcnew, line width=0.4pt, opacity=0.55, forget plot]
  coordinates {(1,0.7218)(2,0.8137)(3,0.6145)(4,0.7500)};
% claude-sonnet-4-6 (2025-08-31)
\addplot[kcnew, line width=0.4pt, opacity=0.55, forget plot]
  coordinates {(1,0.7274)(2,0.7903)(3,0.6304)(4,1.0000)};
% gpt-5.2 (2025-08-31)
\addplot[kcnew, line width=0.4pt, opacity=0.55, forget plot]
  coordinates {(1,0.8169)(2,0.8145)(3,0.6304)(4,1.0000)};
% gpt-5.5 (2025-12-01)
\addplot[kcnew, line width=0.4pt, opacity=0.55, forget plot]
  coordinates {(1,0.8199)(2,0.8320)(3,0.8261)(4,1.0000)};
% claude-opus-4-8 (2026-01-31)
\addplot[kcnew, line width=0.4pt, opacity=0.55, forget plot]
  coordinates {(1,0.7502)(2,0.7188)(3,0.7778)};
% claude-sonnet-5 (2026-01-31)
\addplot[kcnew, line width=0.4pt, opacity=0.55, forget plot]
  coordinates {(1,0.7590)(2,0.7292)(3,0.7778)};
% grok-4.5 (2026-01-31)
\addplot[kcnew, line width=0.4pt, opacity=0.55, forget plot]
  coordinates {(1,0.8015)(2,0.7604)(3,0.7778)};
% grok-4.6 (2026-02-01)
\addplot[kcnew, line width=0.4pt, opacity=0.55, forget plot]
  coordinates {(1,0.8432)(2,0.7812)(3,0.7778)};
% gemini-3.8-flash (2026-03-31)
\addplot[kcnew, line width=0.4pt, opacity=0.55, forget plot]
  coordinates {(1,0.8488)(2,0.7527)(3,0.7778)};
% claude-opus-5 (2026-05-31)
\addplot[kcnew, line width=0.4pt, opacity=0.55, forget plot]
  coordinates {(1,0.8646)(2,0.7229)(3,0.7500)};

% ---- majority-class baseline on the full test set -----------
\addplot[kcgrey, dashed, line width=0.8pt, forget plot, domain=0.5:5.5,
         samples=2] {0.5998};
\node[font=\tiny, text=kcgrey, anchor=south west] at (axis cs:0.60,0.604)
  {majority baseline 0.600};

% ---- each bin's OWN majority-class rate ---------------------
% Positive rate across the five bins: 0.38, 0.42, 0.54, 0.44, 0.11.
\addplot[kcgrey, line width=0.6pt, dash pattern=on 1pt off 1pt, mark=o, mark size=1.2pt, forget plot]
  coordinates {(1,0.6156)(2,0.5830)(3,0.5435)(4,0.5556)(5,0.8919)};
\node[font=\tiny, text=kcgrey, anchor=north] at (axis cs:3,0.531)
  {each bin's own majority rate};

% ---- per-model evidence, annotated on the plot --------------
% Of the 5 models with at least 30 post-cutoff comparisons, the trial-clustered
% 95% CI on (post minus pre) accuracy contains 0 for 4.
\node[font=\tiny, text=black!55, anchor=west, align=left] at (axis cs:0.60,0.455)
  {per-model post- minus pre-cutoff 95\% CI includes 0 for 4 of the 5 models\\
   with at least 30 comparisons registered after cutoff};

% ---- pooled, trial-clustered bootstrap 95\% CI -------------
\addplot[black, line width=1.3pt, mark=*, mark size=1.6pt, forget plot,
         error bars/.cd, y dir=both, y explicit]
  coordinates {
    (1,0.7853) -= (0,0.0335) += (0,0.0355)
    (2,0.7835) -= (0,0.0490) += (0,0.0485)
    (3,0.7843) -= (0,0.0696) += (0,0.0632)
    (4,0.6618) -= (0,0.1167) += (0,0.1448)
    (5,0.8378) -= (0,0.3378) += (0,0.1622)
  };

% ---- per-bin support ---------------------------------------
\node[font=\tiny, text=black!65, align=center] at (axis cs:1,0.365)
  {n=13938\\355 trials};
\node[font=\tiny, text=black!65, align=center] at (axis cs:2,0.365)
  {n=2813\\142 trials};
\node[font=\tiny, text=black!65, align=center] at (axis cs:3,0.365)
  {n=1150\\80 trials};
\node[font=\tiny, text=black!65, align=center] at (axis cs:4,0.365)
  {n=414\\28 trials};
\node[font=\tiny, text=black!65, align=center] at (axis cs:5,0.365)
  {n=37\\2 trials};

\end{axis}
\end{tikzpicture}}
\caption{\textbf{Accuracy against the gap between a trial's registration and a model's cutoff.}  Pooled over the 16 API models whose provider publishes a cutoff.  The dashed gray line is each bin's own majority-class rate, which the bins do not share, so accuracy is not comparable across bins.}
\label{fig:knowledge_cutoff}
\end{figure}

The third probe asks the same question of the gap between a trial's registration and a model's cutoff, rather than of the trial's age. Figure~\ref{fig:knowledge_cutoff} plots it, pooled over the 16 models whose provider publishes a cutoff.  The three for which we substitute a release date are excluded, since the x-axis would then mix two kinds of date.  Pooled accuracy is flat across the three pre-cutoff bins and dips only in $[0,+12)$, where support falls to 414 comparisons on 28 trials, and the margin over each bin's own majority rate runs $+0.17$, $+0.20$, $+0.24$, $+0.11$, $-0.05$, so the curve mixes exposure with composition and support.  The note inside the panel counts only the models holding at least 30 comparisons registered after their own cutoff.  Those are not the \DiDExposedN\ exposed models of Section~\ref{sec:knowledge_cutoff}, whose contrast splits on when a trial's results were submitted rather than on when the trial was registered, and the two sets do not overlap.

\paragraph{By quarter.}
Table~\ref{tab:quarterly} splits the window into the quarters in which trials reported.  Nineteen of the \NModels\ models score higher in the third quarter than in the first, but this does not mean the models improved, for two reasons.

The first reason is size.  On the phased cohort the third quarter is 54 comparisons across 26 trials, so a model's score there moves by 1.9~points per comparison and the quarter-to-quarter differences in Table~\ref{tab:quarterly} are inside the noise of that denominator.  Nothing in this paragraph should be read as an effect, and the column is reported because it would otherwise look like one.

The second is composition, and it is the reason the noise leans the way it does.  The third quarter is the part of the window the registry has not finished publishing, because results appear only after a quality review taking a median of 57~days, so what is visible is the easier fast-review subset Appendix~\ref{app:test_set_details} describes.  The subset the registry has finished posting draws 38.9\% of its labels from the bounded-$p$ stratum against 23.1\% for the rest of the window.  A rule that ignores the trial entirely and answers each stratum's majority scores 0.833 within the third quarter against \PropStrat\ over the full test set.  That rule is not a forecaster, since the stratum is known only after the result is written up, but it measures how much of the quarter's score its composition already supplies.

\begin{table}[htbp]
\caption{\textbf{Results by the quarter in which the trial reported.}
  macro-$F_1$ within each quarter of the 2026 test window.  The window
  closes on 12~August, so the third quarter holds only 54 comparisons, and
  per-model intervals for it are in the released
  \texttt{12\_q3\_2026.csv}.  Predictions were made once over the whole
  test set, so the split reflects when each trial reported and not when
  the model was asked.}
\label{tab:quarterly}
\centering\small
\begin{tabular}{@{}lcccc@{}}
\toprule
Model & 2026Q1 ($n{=}664$) & 2026Q2 ($n{=}429$) & 2026Q3 ($n{=}54$) & Overall \\
\midrule
Claude Opus 5 & 0.857 & 0.817 & 0.889 & 0.844 \\
Gemini 3.8 Flash & 0.844 & 0.793 & 0.906 & 0.829 \\
Grok 4.6 & 0.818 & 0.820 & 0.888 & 0.824 \\
GPT-5.5 & 0.807 & 0.807 & 0.944 & 0.815 \\
GPT-5.2 & 0.792 & 0.778 & 0.833 & 0.790 \\
Grok 4.5 & 0.780 & 0.782 & 0.811 & 0.785 \\
GPT-5 & 0.790 & 0.754 & 0.757 & 0.775 \\
GPT-5 Mini & 0.798 & 0.736 & 0.796 & 0.775 \\
o3 & 0.763 & 0.774 & 0.778 & 0.769 \\
LFM2.5-2.6B & 0.760 & 0.745 & 0.852 & 0.761 \\
Qwen3-4B & 0.774 & 0.738 & 0.722 & 0.759 \\
o4-mini & 0.759 & 0.737 & 0.796 & 0.754 \\
Qwen3-8B & 0.750 & 0.751 & 0.796 & 0.753 \\
Claude Sonnet 5 & 0.739 & 0.761 & 0.830 & 0.752 \\
Claude Opus 4.8 & 0.715 & 0.779 & 0.865 & 0.747 \\
Gemini 3.1 Pro & 0.722 & 0.764 & 0.826 & 0.743 \\
Qwen3-1.7B & 0.731 & 0.755 & 0.702 & 0.741 \\
Kimi K2 Thinking & 0.728 & 0.743 & 0.773 & 0.738 \\
Kimi K2.5 & 0.721 & 0.737 & 0.777 & 0.732 \\
Claude Sonnet 4.6 & 0.716 & 0.737 & 0.811 & 0.729 \\
Claude Opus 4.6 & 0.719 & 0.722 & 0.684 & 0.719 \\
LFM2.5-1.2B & 0.708 & 0.714 & 0.704 & 0.712 \\
GPT-4.1 Mini & 0.731 & 0.650 & 0.752 & 0.704 \\
DeepSeek V3.2 & 0.637 & 0.683 & 0.705 & 0.658 \\
Qwen3-0.6B & 0.591 & 0.735 & 0.659 & 0.649 \\
\bottomrule
\end{tabular}
\end{table}

\section{Confidence Calibration}
\label{app:calibration}

All frontier models return a self-assessed confidence with the structured output (Section~\ref{sec:eval_protocol}).  These are verbalized confidences and not token probabilities, and the two need not agree \citep{kadavath2022language, tian2023just}.  They may also carry instruction-following effects.  One limitation applies to everything below.  Our prompt asks for a confidence without defining it as the probability that the chosen answer is correct, so reading it as that probability is an assumption we impose afterwards and not a semantics the model was given.  We report the signed calibration error as mean predicted confidence minus empirical accuracy, so that \emph{positive} values indicate overconfidence.  Only the \NApi\ API models report a confidence.

The dominant pattern is underconfidence.  Sixteen of the 19 state a mean confidence below their realized accuracy, o4-mini most extremely at $-$0.296.  That is the opposite of the direction reported for deep classifiers, which are generally overconfident \citep{guo2017calibration}.

Figure~\ref{fig:calibration} draws five of the nineteen reliability curves. o4-mini is the extreme case of that underconfidence, stating a mean confidence of 0.478 while answering 0.774 of comparisons correctly.

Only three models are overconfident, Gemini~3.1~Pro ($+$0.107), Claude~Opus~4.6 ($+$0.015) and DeepSeek~V3.2 ($+$0.003).  Gemini~3.1~Pro is the clearest case, since its mean stated confidence of 0.852 is the highest of any model, yet its accuracy is 0.745.  DeepSeek~V3.2 combines modest confidence (0.661) with the lowest accuracy of any API model (\ApiAccLo), so even a restrained confidence overstates its reliability.

Signed error can cancel across bins, so we also report expected calibration error (ECE) \citep{naeini2015obtaining} over ten equal-width bins of the predicted positive probability.  That probability is $\hat{p} = c$ if the model answers \emph{yes} and $1-c$ otherwise, where $c$ is the stated confidence. ECE spans 0.077 (Gemini~3.8~Flash) to 0.328 (GPT-4.1~Mini). The ordering differs from the signed measure in one instructive case, because DeepSeek~V3.2 has the smallest \emph{signed} error of any model ($+$0.003) and the second-worst ECE (0.273), its over- and under-confident bins offsetting almost exactly.

Across the 19 models expected calibration error falls as accuracy rises, at a Pearson correlation of $-0.434$.  On 19 points that is not separated from zero at the conventional level, so what follows describes this sample and establishes no relation.  Three of the four most accurate models (Claude~Opus~5, Gemini~3.8~Flash and GPT-5.5, at ECE 0.103, 0.077 and 0.154) sit in the better-calibrated half, while Grok~4.6 is third on accuracy and sixteenth on ECE at 0.255.  At the other end GPT-4.1~Mini and DeepSeek~V3.2, the two least accurate API models, carry the two worst ECE values.  The pattern is loose, and we do not treat accuracy as a proxy for usable confidence.

\section{Roll-Up Operators Against HINT/TOP}
\label{app:operators}

Table~\ref{tab:top_agreement} gives the three aggregation operators of Section~\ref{sec:top_agreement} side by side, each rolling our comparison labels up to one label per trial by requiring any primary endpoint to be significant, a majority of them, or all of them.  A trial-level benchmark has to fix that choice, and fixing it differently produces a different dataset.

\begin{table}[htbp]
\caption{\textbf{A trial-level label is not a coarser comparison-level label.}
  Our comparison labels aggregated to one label per trial under three candidate
  operators, against the published labels of HINT/TOP \citep{fu2022hint}, on the
  2{,}901 trials both cover.  TOP calls 71.8\% of them successes.  The operator alone
  moves our rate by 5.3 points.  The last two columns count trials
  where the two labels differ (Section~\ref{sec:granularity}).}
\label{tab:top_agreement}
\centering\small\setlength{\tabcolsep}{3pt}
\begin{tabular}{@{}lccccc@{}}
\toprule
Aggregation operator $g$ & Our pos.\ rate & Agreement & $\kappa$ & \multicolumn{2}{c}{Disagreements} \\
\cmidrule(l){5-6}
 & & & & ours~1 / TOP~0 & ours~0 / TOP~1 \\
\midrule
\textsc{any} primary endpoint significant & 0.657 & 0.843 & 0.635 & 141 & 316 \\
\textsc{majority} of endpoints significant & 0.615 & 0.825 & 0.610 & 106 & 403 \\
\textsc{all} endpoints significant & 0.604 & 0.816 & 0.594 & 103 & 432 \\
\midrule
TOP's own label & 0.718 & --- & --- & --- & --- \\
\bottomrule
\end{tabular}
\end{table}

The disagreement is one-sided.  Under \emph{any}, 316 trials are successes to TOP and failures to us, against 141 in the other direction.  Of those 316, 295 are recorded by TOP as completed, trials a curator judged successful whose posted primary-endpoint statistics do not reach significance.  The reverse class is differently composed, since 31 of the 141 are trials TOP marks terminated that nonetheless posted a significant primary outcome.  On the 202 terminated trials TOP assigns a positive label to 7.4\%, our labels to 20.8\%.

\section{Model Size Under Matched Training}
\label{app:size}

Table~\ref{tab:size_comparison} gives the paired differences within the Qwen3 family, drawn on the same trials for both members of each pair.

\begin{table}[htbp]
\centering
\caption{\textbf{Effect of model size under matched training conditions.}
  Qwen3-Base with LoRA $r{=}32$, identical data, schedule and seed at every
  scale, scored on the same 1{,}147 comparisons as every other model in
  Table~\ref{tab:main_results}.
  Intervals are a trial-clustered bootstrap, and the pairwise differences
  below are \emph{paired}, drawing the same trials for both models.
  \emph{Say-yes} is the share of comparisons predicted significant.}
\label{tab:size_comparison}
\setlength{\tabcolsep}{5pt}\small
\begin{tabular}{@{}lccccccc@{}}
\toprule
Model & Params (B) & macro-$F_1$ & 95\% CI & Acc. & Prec. & Rec. & Say-yes \\
\midrule
Qwen3-0.6B & 0.6 & 0.649 & [0.508, 0.762] & 0.652 & 0.552 & 0.699 & 0.507 \\
Qwen3-1.7B & 1.7 & 0.741 & [0.692, 0.781] & 0.752 & 0.692 & 0.682 & 0.394 \\
Qwen3-4B & 4 & 0.759 & [0.713, 0.797] & 0.771 & 0.727 & 0.684 & 0.377 \\
Qwen3-8B & 8 & 0.753 & [0.707, 0.795] & 0.766 & 0.725 & 0.671 & 0.371 \\
\midrule
\multicolumn{8}{@{}l}{\textit{Paired differences in macro-$F_1$, larger minus smaller}} \\[2pt]
\quad 0.6\,B vs 1.7\,B & & $+0.091$ & $[-0.035, +0.237]$ & \multicolumn{4}{l}{contains zero} \\
\quad 0.6\,B vs 4\,B & & $+0.110$ & $[+0.003, +0.243]$ & \multicolumn{4}{l}{\textbf{excludes zero}} \\
\quad 0.6\,B vs 8\,B & & $+0.104$ & $[+0.005, +0.222]$ & \multicolumn{4}{l}{\textbf{excludes zero}} \\
\quad 1.7\,B vs 4\,B & & $+0.018$ & $[-0.017, +0.060]$ & \multicolumn{4}{l}{contains zero} \\
\quad 1.7\,B vs 8\,B & & $+0.013$ & $[-0.026, +0.060]$ & \multicolumn{4}{l}{contains zero} \\
\quad 4\,B vs 8\,B & & $-0.005$ & $[-0.028, +0.020]$ & \multicolumn{4}{l}{contains zero} \\
\bottomrule
\end{tabular}
\end{table}

\section{The Agent-Built Label Set in Detail}
\label{app:vbt}

Section~\ref{sec:top_agreement} compares our labels against those of
TheVirtualBiotech \citep{virtualbiotech2026}, the one external set in this
paper produced by a language-model pipeline rather than by curators. This
section gives the splits behind that comparison and states what the overlap
can and cannot support.

\paragraph{Scope.} Their file carries one verdict on the primary endpoint per
trial and leaves \VbtNoLabelPct\% of its \VbtRows\ trials without one. The
binary verdicts exist for phase~2 and phase~3 only: all \VbtPhaseOneRows\
phase~1 records, all \VbtPhaseFourRows\ phase~4 records and all
\VbtPhaseHalfRows\ records filed under phase~0.5 are unlabelled, and none of
them enters the overlap. Every number here is therefore a statement about
phase~2 and~3 trials with posted results. Our pool shares
\VbtTrialIntersect\ trials with their file; dropping the \VbtDroppedEmpty\
whose verdict field is empty and the \VbtDroppedUnknownTrials\ that read
\texttt{UNKNOWN} leaves the \VbtOverlapTrials\ we use, of which
\VbtTrainTrials\ fall in our training split. Of the \NTrials\ trials in our
scored test set, \VbtTestSeen\ appear in their file at all and only
\VbtTestUsable\ carry a verdict, covering \VbtTestRows\ of the \NTest\ scored
comparisons, so these labels cannot rescore any model in
Table~\ref{tab:main_results}.

\begin{table}[htbp]
\centering\small
\caption{\textbf{Trial-level agreement with TheVirtualBiotech, split three
  ways.}  Rolled up under the any-significant operator.  \emph{Constant} is
  the accuracy of always answering with their majority class in that row,
  given only where it is close enough to the agreement to matter.  Neither
  the phase nor the stratum rows partition the overlap:
  \VbtPhaseUnassigned\ trials carry a combined or missing phase in our own
  field and appear in no phase row, and \VbtStratumOverlapTrials\ trials
  carry analyses labelled by more than one rung and so appear in two stratum
  rows, each of which rolls up only that rung's analyses.}
\label{tab:vbt_splits}
\begin{tabular}{@{}lrccc@{}}
\toprule
Overlapping trials & $n$ & Agreement & $\kappa$ & Constant \\
\midrule
\multicolumn{5}{@{}l}{\emph{by trial phase}} \\
\quad phase 2 & 2,500 & 0.848 & 0.695 & --- \\
\quad phase 3 & 3,816 & 0.906 & 0.772 & --- \\
\multicolumn{5}{@{}l}{\emph{by analyses per trial}} \\
\quad one analysis & 3,294 & 0.893 & 0.782 & --- \\
\quad two or three & 2,103 & 0.881 & 0.730 & --- \\
\quad four or more & 1,134 & 0.859 & 0.581 & --- \\
\multicolumn{5}{@{}l}{\emph{by our label stratum}} \\
\quad S1 exact $p$ & 4,501 & 0.843 & 0.687 & 0.535 \\
\quad S2 censored $p$ & 2,377 & 0.959 & 0.362 & 0.953 \\
\quad S3 from a CI & 529 & 0.690 & 0.403 & 0.652 \\
\bottomrule
\end{tabular}

\end{table}

\paragraph{Multiplicity, not provenance.} Agreement tracks how many analyses a
trial registers. It is highest where the mapping is unambiguous, one analysis
to one verdict, and falls as the trial registers more. Splitting instead on
what their pipeline reported reading moves $\kappa$ by
\VbtSourceDelta\ against the literature-sourced side, on an interval of
$[\VbtSourceLo, \VbtSourceHi]$ over 2{,}000 trial-clustered resamples.
The tempting reading, that they label from published conclusions while we read
the posted statistics, is not what the data shows. Their
\texttt{results\_source} field is free text with thousands of distinct
spellings, so the split here calls a trial registry-sourced when the field
names the registry and no publication, literature-sourced in the reverse case,
and neither otherwise. It records a claim about provenance rather than
provenance, and the split should be read with that in mind.

\paragraph{Where our own rule is weakest.} The stratum split is a check on us,
not on them. S2 agrees on \VbtStratumTwoAgree\ of trials but against a
constant that scores \VbtStratumTwoConst: the stratum is almost entirely
positive on their side and $\kappa$ is the only honest figure for it. S3, our
confidence-interval rung, has the lowest raw agreement at
\VbtStratumThreeAgree. On $\kappa$ the two non-exact-$p$ rungs are not
separable from each other, \VbtStratumThreeKappa\ against
\VbtStratumTwoKappa, a difference of \VbtStratumGapDelta\
$[\VbtStratumGapLo, \VbtStratumGapHi]$, so the finding is that both are weak rather than that S3
alone is. That is consistent with Section~\ref{sec:stratum_failure} and with
the caveat in Section~\ref{sec:label_meaning}: an interval is equivalent to
$p < 0.05$ only when it is two-sided and 95\%, and the registry stores 60
distinct confidence levels.

\paragraph{What the residual is not.} After the any-significant roll-up,
\VbtResidualTheirs\ trials remain where they report a positive primary
endpoint and none of our analyses clears $\alpha$, against
\VbtResidualOurs\ the other way. Most are not near misses. A residual trial
fails only when every one of its primary analyses fails, so the quantity to
look at is the smallest $p$ the trial posts, and its median across the
\VbtResidualWithP\ that post one at all is \VbtResidualMinP. But
\VbtResidualNear\ of the
\VbtResidualTheirs\ do post one under $0.10$, and \VbtResidualNoP\ post no
$p$-value at all. We have no column that explains the rest and we do not claim
one. Neither label set is ground truth here. Theirs is an agent extraction
that abstains on half its file, and ours reads a met non-inferiority margin as
a failure, which the registry's own hypothesis field makes visible but which
our rule does not act on.

\paragraph{A note on their released file.} The file we used carries
\VbtRows\ rows, while the paper it accompanies reports 55{,}984 annotated
trials. The difference is the \VbtPhaseHalfRows\ records filed under
phase~0.5, which the paper does not describe. They contribute nothing to this
comparison, since none of them carries a binary verdict.

\end{document}